%% file: main.tex
\documentclass[10pt,letterpaper]{novel2film}
\input{preamble}

\title{Film World Model:\\Films as Observations of Executable Worlds}

\author[1,7]{Jialong Zuo}
\author[1]{Haotong Zuo}
\author[1]{Yongtai Deng}
\author[2,7]{Akide Liu}
\author[3,7]{Ziyun Dai}
\author[1]{Chen Li}
\author[4,7]{\\Yujie Wei}
\author[4,7]{Quanhao Li}
\author[5,7]{Yuchen Zhong}
\author[6,7]{Jiyuan Xia}
\author[1]{Nong Sang}
\author[7]{\\Chenwei Xie}
\author[7]{Chaojie Mao}
\author[7]{Xiang Wang}
\author[7]{Shiwei Zhang}
\author[1]{Changxin Gao}

\affiliation[1]{Huazhong University of Science and Technology}
\affiliation[2]{Monash University}
\affiliationbreak
\affiliation[3]{Shanghai University}
\affiliation[4]{Fudan University}
\affiliation[5]{Cornell University}
\affiliationbreak
\affiliation[6]{University of Science and Technology of China}
\affiliation[7]{HappyWan Team, Alibaba Token Hub}

\abstract{\input{sec/main/00_abstract}}
\metadata[Project Page]{\href{https://filmworldmodel.github.io}{https://filmworldmodel.github.io}}

\hypersetup{
  pdftitle={Film World Model: Films as Observations of Executable Worlds},
  pdfauthor={Jialong Zuo, Haotong Zuo, Yongtai Deng, Akide Liu, Ziyun Dai, Chen Li, Yujie Wei, Quanhao Li, Yuchen Zhong, Jiyuan Xia, Nong Sang, Chenwei Xie, Chaojie Mao, Xiang Wang, Shiwei Zhang, Changxin Gao},
  pdfsubject={Film World Model; SceneWorldBench; novel-to-film generation},
  pdfkeywords={world modeling, film generation, world simulation, video generation}
}

\begin{document}
\maketitle

\begin{figure}[tp]
  \centering
  \includegraphics[width=\linewidth]{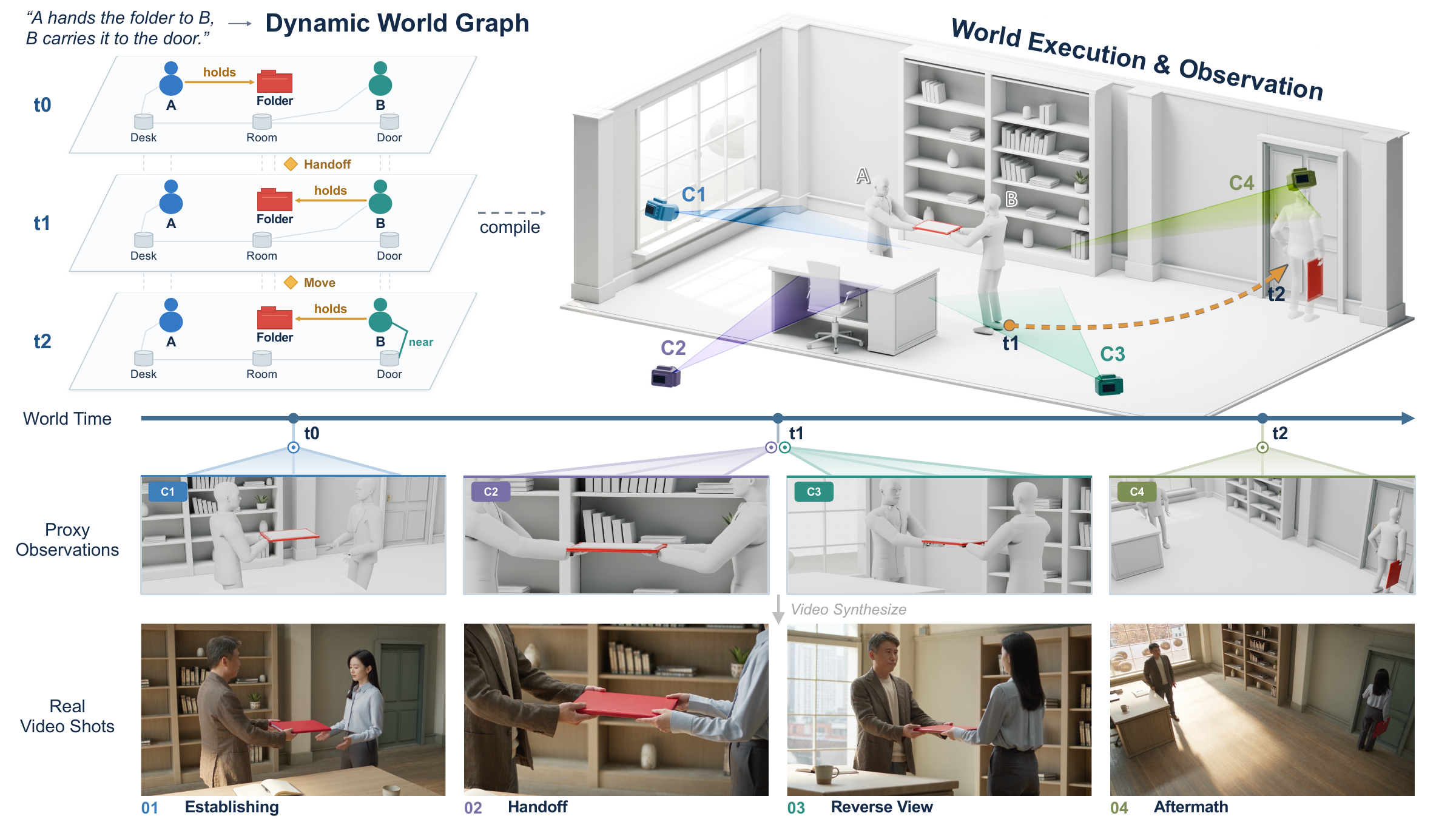}
  \caption{\textbf{Overview of Film World Model.} Our framework parses narrative text into a \textit{Dynamic World Graph} to track evolving entity states and compiles them into a persistent 3D space for \textit{World Execution}. Along a unified world time axis, scheduled cameras observe this shared world to render aligned \textit{Proxy Observations} that guide coherent real video shot synthesis (detailed meshes shown for clarity).}
  \label{fig:teaser}
\end{figure}

\input{sec/main/01_introduction}
\input{sec/main/02_related_work}

\input{sec/main/03_method}
\input{sec/main/04_benchmark}

\input{sec/main/05_experiments}

\FloatBarrier
\input{sec/main/06_conclusion}

\phantomsection
\pdfbookmark[0]{References}{references}
\bibliographystyle{assets/plainnat}
\bibliography{main}

\clearpage
\phantomsection
\pdfbookmark[0]{Appendix}{appendix}
\beginappendix
\startcontents[appendix]
\printcontents[appendix]{}{1}{\setcounter{tocdepth}{2}}
\clearpage
\input{sec/appendix/index}

\end{document}

%% file: preamble.tex
\usepackage[utf8]{inputenc}
\usepackage{amsmath,amssymb,amsfonts}
\usepackage{xspace}
\usepackage{enumitem}
\usepackage{colortbl}
\usepackage{makecell}
\usepackage{multicol}
\usepackage{pifont}
\usepackage{float}
\usepackage{flafter} % Do not move top floats ahead of their source section.
\usepackage{tikz}
\usetikzlibrary{arrows.meta,positioning,calc,fit,backgrounds,decorations.pathreplacing}
\usepackage{tabularx}
\usepackage{longtable}
\usepackage{CJKutf8}
\usepackage{listings}
\usepackage{titletoc}

\definecolor{niceblue}{RGB}{0,82,155}
\definecolor{ForestGreen}{RGB}{34,139,34}
\definecolor{lightblue}{rgb}{0.21,0.49,0.74}
\definecolor{headercolor}{RGB}{230,230,230}
\definecolor{easycolor}{RGB}{223,240,216}
\definecolor{medcolor}{RGB}{255,242,204}
\definecolor{hardcolor}{RGB}{248,215,218}
\definecolor{storybg}{RGB}{250,248,242}
\definecolor{tieravg}{HTML}{EDF1F7}
\definecolor{grandavg}{HTML}{D9E2EF}
\definecolor{grey}{rgb}{0.5,0.5,0.5}

\hypersetup{colorlinks=true,linkcolor=niceblue,citecolor=niceblue,urlcolor=niceblue}

\newtcolorbox{storyquote}{
  colback=storybg,colframe=storybg,boxrule=0pt,sharp corners,breakable,
  left=10pt,right=10pt,top=8pt,bottom=8pt,fontupper=\itshape
}

\makeatletter
\def\blfootnote{\xdef\@thefnmark{}\@footnotetext}
\DeclareRobustCommand\onedot{\futurelet\@let@token\@onedot}
\def\@onedot{\ifx\@let@token.\else.\null\fi\xspace}

\makeatother

\titlecontents{section}[2em]{\vspace{0.6em}}
  {\thecontentslabel\quad}{}{\titlerule*[0.5pc]{.}\contentspage}
\titlecontents{subsection}[4em]{\vspace{0.3em}}
  {\thecontentslabel\quad}{}{\titlerule*[0.5pc]{.}\contentspage}

\newsavebox{\arxivtablebox}
\newenvironment{fittable}{\begin{lrbox}{\arxivtablebox}}{%
  \end{lrbox}%
  \ifdim\wd\arxivtablebox>\linewidth
    \resizebox{\linewidth}{!}{\usebox{\arxivtablebox}}%
  \else
    \usebox{\arxivtablebox}%
  \fi
}

%% file: sec/main/00_abstract.tex
Existing novel-to-film generation methods coordinate per-shot synthesis via descriptions and references. Lacking an explicit shared world, they reconstruct rather than inherit scene states across cuts.
We instead reformulate this task as coupled \textit{world execution and observation}, evolving a persistent story world and deriving every shot as a camera observation. 
To realize this paradigm, we propose \textbf{Film World Model}, which grounds film generation in explicit world simulation. From the input novel, our model constructs a dynamic world graph of evolving entity states and relations, and compiles it into global visual designs and scene-level execution-observation schedules. A 3D world simulator then executes these scheduled events along a unified timeline to render camera-specific proxy observations. These proxies govern spatial geometry, motion, and state outcomes, while reference images and text prompts supply appearance and performance cues, anchoring every synthesized shot in the persistent world.
To systematically evaluate this capability, we further construct \textbf{SceneWorldBench}, a diagnostic benchmark probing world persistence across six dimensions in continuous multi-shot scenes.
Extensive experiments demonstrate that our model substantially outperforms existing methods in maintaining spatiotemporal coherence from single-scene to full-novel adaptation.

%% file: sec/main/01_introduction.tex
\section{Introduction}
\label{sec:introduction}

Adapting a novel into a film is among the most labor-intensive workflows in media production, requiring sustained creative and technical effort from production teams~\cite{huang2025filmaster}. A novel encodes a narrative in language, whereas a film must render it in concrete audiovisual form that remains coherent throughout. Automating this translation would change how stories reach the screen, yet it remains an open problem spanning narrative understanding, visual synthesis, and long-range consistency~\cite{elmoghany2025survey,zhou2024storydiffusion}.

Existing video generation approaches mainly fall into three groups. Short-clip generators produce convincing videos of a few seconds~\cite{yang2024cogvideox,wan2025wan,kong2024hunyuanvideo}, but each clip remains self-contained in isolation~\cite{elmoghany2025survey}. Long-video generators extend the temporal horizon~\cite{qiu2024freenoise,kim2024fifodiffusion} through autoregression~\cite{chen2025skyreelsv2}, memory~\cite{zhang2025storymem}, or hierarchical synthesis, yet spatiotemporal coherence degrades as the sequence lengthens~\cite{elmoghany2025survey,zhou2026videomemory,henschel2025streamingt2v,huang2025selfforcing,zhao2025moviedreamer}. Agentic pipelines introduce upfront planning~\cite{lin2024videodirectorgpt,hu2024storyagent,xu2025mmstoryagent}: a narrative is decomposed into shots, and each shot is conditioned on a shot-level plan and retrieved context~\cite{wu2025movieagent,huang2026vimax,zuo2026filmworld,long2024videostudio}. However, their coordination relies on descriptions and references rather than on an explicit shared world. The state of each shot is reconstructed rather than inherited, and the resulting stochastic variation degrades consistency across shots.

We argue that the essence of novel-to-film generation lies in constructing an executable story world and deriving every shot as an observation of its evolution. Execution takes place in a stateful environment where entities occupy a common space, events progress along a unified timeline, and actions leave persistent effects. Observation then specifies each shot by a camera trajectory and a temporal window over this execution. Under this formulation, every shot is a spatiotemporal projection of a single persistent world, where continuity emerges naturally as an intrinsic invariant. This reframing shifts long-form generation from per-shot synthesis to coupled \textit{world execution and observation}.

To realize this paradigm, we introduce \textbf{Film World Model} (Fig.~\ref{fig:teaser}), a framework that unifies the narrative reasoning of language models, the geometric rigor of 3D simulation, and the generative priors of video models. First, a Dynamic World Graph Constructor parses the novel into a queryable dynamic world graph, capturing characters, locations, and props alongside their evolving states and inter-entity relations across events. Next, a Cinematic Compiler translates this dynamic graph and user requirements into two-level production plans, establishing global presentation strategies and entity appearance specifications alongside scene-level execution and observation schedules. Finally, a Proxy-Guided World Simulator executes scene events within shared 3D environments along a unified timeline and observes them from scheduled camera views to render proxy observations. During final video synthesis, these proxies govern spatial structure, global motion, and state outcomes, while reference images maintain visual identity and text prompts drive fine-grained performance. Together, these components anchor every synthesized shot in a persistent world to produce globally coherent films.

Evaluating this paradigm requires fine-grained diagnosis of world persistence, yet existing benchmarks either focus on short-range clip quality~\cite{zhuang2026vistorybench,yang2026evalverse} or entangle multiple narrative factors in full-novel adaptation~\cite{zuo2026filmworld}. 
To bridge this gap, we introduce \textbf{SceneWorldBench}, a benchmark of controlled, spatiotemporally continuous scenes that probes four targeted diagnostic dimensions, including entity state evolution, interaction dynamics, spatial maneuvering, and cinematographic observation, alongside two global foundations of narrative fidelity and entity consistency. 
By isolating these mechanisms, our benchmark verifies whether a generated sequence reflects a persistent world unfolding over time rather than a collection of independent clips.

We conduct extensive evaluations on both SceneWorldBench for fine-grained scene diagnosis and FilmEval~\cite{zuo2026filmworld} for end-to-end novel adaptation. 
Across both benchmarks, our Film World Model consistently outperforms existing methods by a substantial margin, demonstrating superior spatiotemporal coherence and world persistence while confirming the necessity of each core module through comprehensive ablations. 
Our main contributions are as follows:
\begin{itemize}
    \item We reformulate novel-to-film generation as coupled \textit{world execution and observation}, shifting from isolated per-shot synthesis to evolving a persistent world and rendering each shot as a camera observation.

    \item We propose Film World Model, a framework that bridges unstructured novel understanding and coherent film generation by grounding multi-shot synthesis in a dynamic world graph and proxy-guided 3D world simulation.
    
    \item We introduce SceneWorldBench to diagnose world persistence in continuous multi-shot scenes across six dimensions, and extensively validate our model's superiority from single-scene to full-novel adaptation.

\end{itemize}

%% file: sec/main/02_related_work.tex
\section{Related Work}
\label{sec:related_work}

\noindent\textbf{Long Video Generation.}
This direction explores streaming synthesis and multi-shot modeling. Early work generates variable-length sequences from discrete video tokens and changing text prompts~\cite{villegas2023phenaki}. Streaming methods extend videos autoregressively through temporal attention and appearance memory~\cite{henschel2025streamingt2v}. Training strategies support autoregressive diffusion through independent per-frame noise levels~\cite{chen2024diffusionforcing} and self-generated context conditioning~\cite{huang2025selfforcing}. For longer narratives, hierarchical approaches combine autoregressive modeling with diffusion rendering~\cite{zhao2025moviedreamer}, while multi-shot methods learn cross-shot dependencies~\cite{kara2025shotadapter,chen2026cinedance} and storyboard anchors for cinematic transitions~\cite{zhang2026stage}.

\noindent\textbf{Agentic Video Generation.}
Agentic frameworks decompose filmmaking into narrative planning, asset creation, and shot synthesis across specialized agents sharing structured plans or retrieved context~\cite{wu2025movieagent,huang2026vimax,wang2026mavis}. Recent methods encode cinematic constraints into structured specifications~\cite{chen2026cinecrew}, maintain reusable entity memories~\cite{zhou2026videomemory}, and iteratively refine outputs via multimodal feedback and tool use~\cite{song2026codirector,huang2026dramaagent,li2026videogenagent}. Benchmarks also assess narrative visualization and cinematic quality~\cite{zhuang2026vistorybench,yang2026evalverse}. FilmWorld and StoryEngine further propagate story-driven entity states across shots via explicit persistent state tracking~\cite{zuo2026filmworld,wang2026storyengine}.

\noindent\textbf{Generative Rendering.}
Generative rendering combines structured scene representations with learned visual priors~\cite{liang2025diffusionrenderer}. Work on virtual production automates character blocking, scene layout, and cinematography in editable 3D environments~\cite{xu2025filmagent,li2026storyblender,gamemind2026cutsceneagent}, while studies of code-driven video generation examine agents that program audiovisual outputs~\cite{diao2026vibevideobench}. Code World Model and Programmable World Model connect executable state evolution to video synthesis through proxy videos and spatial conditioning~\cite{chen2026codeworldmodel,huang2026programmableworldmodel}. Such structured representations provide geometry, motion, and occlusion cues that condition a learned video model~\cite{zhang2025recapture}.

%% file: sec/main/03_method.tex
\section{Method}
\label{sec:method}

\subsection{Overview}
\label{sec:method_overview}

\begin{figure}[tp]
  \centering
  \includegraphics[width=\linewidth]{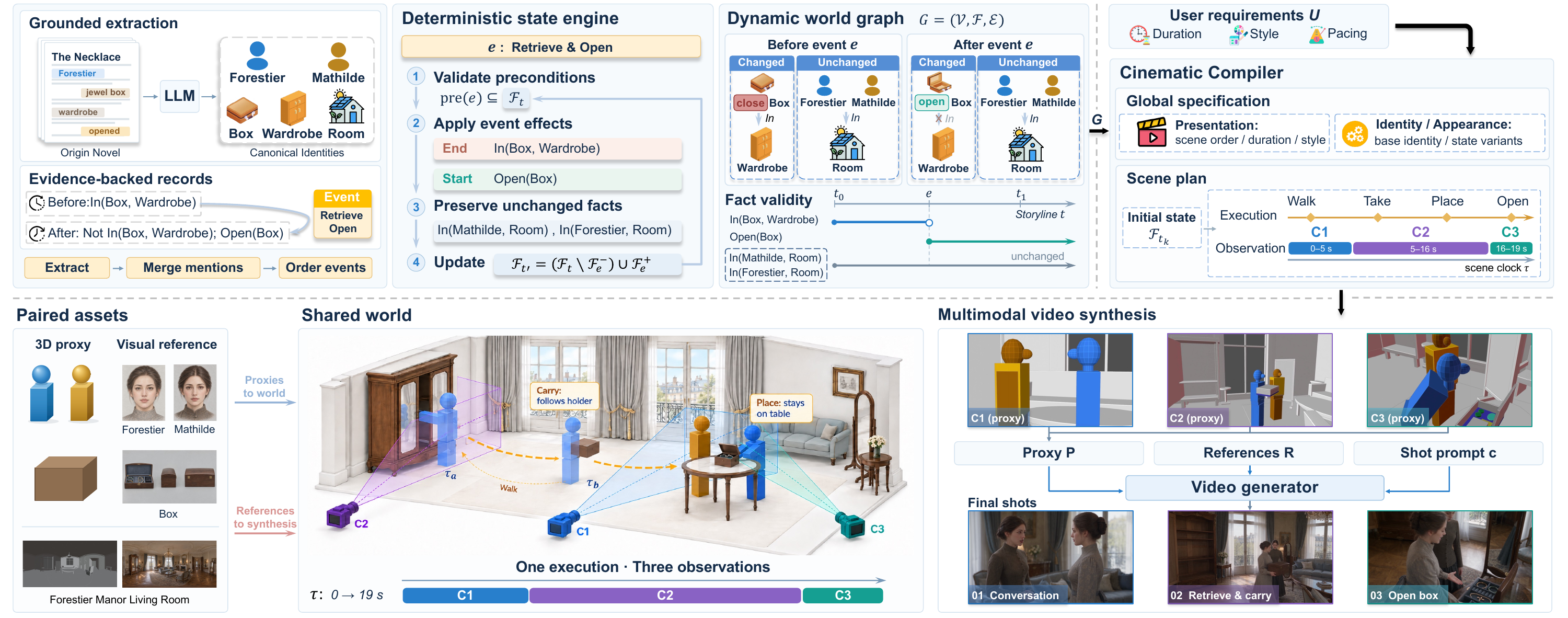}
  \caption{\textbf{Pipeline of Film World Model.} An LLM extractor and deterministic state engine first build a dynamic world graph $G$ to track evolving states $\mathcal{F}_t$. A compiler then translates $G $ and user requirements $U$ into global specs and scene schedules over scene clock $\tau$, guiding a 3D simulator to render multi-camera proxies $P$ that condition video synthesis alongside visual references $R$ and shot prompts $c$.}
  \label{fig:framework}
\end{figure}

Given a novel $N$ and user requirements $U$, Film World Model constructs an executable story world and derives every shot as an observation of its evolution (Fig.~\ref{fig:framework}). A Dynamic World Graph Constructor first parses $N$ into a dynamic world graph $G$, whose state $\mathcal{F}_t$ at storyline step $t$ evolves with narrative events. A Cinematic Compiler then translates $G$ and $U$ into two-level production plans: a global specification fixes presentation strategy and entity appearances, while each scene plan $S_k$ pairs execution and observation schedules over scene clock $\tau \in [0, T_k]$. Finally, a Proxy-Guided World Simulator instantiates each scene as a 3D world $\mathcal{W}_k(\tau)$ executing scheduled events along $\tau$, and projects $\mathcal{W}_k(\tau)$ over each shot's window $[\tau_{\mathrm{start}}, \tau_{\mathrm{end}}]$ and camera trajectory $\mathbf{C}_{k,j}(\tau)$ to render a proxy observation:
\begin{equation}
\label{eq:overview_render}
P_{k,j} = \big\{\Pi\big(\mathcal{W}_k(\tau),\, \mathbf{C}_{k,j}(\tau)\big)\big\}_{\tau \in [\tau_{\mathrm{start}}, \tau_{\mathrm{end}}]}.
\end{equation}
A video generator then synthesizes each final shot $V_{k,j}$ from its proxy $P_{k,j}$, visual references $\mathcal{R}_{k,j}$, and shot prompt $c_{k,j}$.

This formulation tightly couples world execution and observation: a shot reduces to a camera trajectory and a temporal window over one shared execution. Shots observing overlapping windows of the same scene read the same evolving world $\mathcal{W}_k(\tau)$, so scene states are naturally inherited rather than reconstructed per shot.

% Keep the pipeline beside its overview, before the module-specific discussion.
\FloatBarrier

\subsection{Dynamic World Graph Construction}
\label{sec:world_graph}
This stage parses the input novel into a queryable graph $G$ built upon a core invariant: entity identities persist, whereas their states and relations evolve along the storyline.

\noindent\textbf{Graph definition.}
We define $G = (\mathcal{V}, \mathcal{F}, \mathcal{E})$ over entities, time-varying facts, and events.
An entity $v \in \mathcal{V}$ represents a character, location, or prop with a single canonical identity across all mentions.
Rather than relying on a fixed schema, facts $\mathcal{F}$ capture open-ended entity states and inter-entity relations inferred from the narrative.
Each fact $f \in \mathcal{F}$ carries a validity interval $I_f$ over the storyline and source-text evidence $\varepsilon_f$ marked as explicit or inferred.
An event $e \in \mathcal{E}$ records its participating entities, action, preconditions $\mathrm{pre}(e)$, and effects $\mathrm{eff}(e)$~\cite{fikes1971strips}.

\noindent\textbf{Temporal semantics.}
At any step $t$ along the storyline, the world state is given by the set of active facts $\mathcal{F}_t = \{f \in \mathcal{F} \mid t \in I_f\}$ whose validity intervals cover $t$.
When an event $e$ satisfies its preconditions, $\mathrm{pre}(e) \subseteq \mathcal{F}_t$, it updates the world state at the next step $t'$ via:
\begin{equation}
\label{eq:state_update}
\mathcal{F}_{t'} = \mathrm{Update}(\mathcal{F}_t, e) = \big(\mathcal{F}_t \setminus \mathcal{F}^-_e\big) \cup \mathcal{F}^+_e,
\end{equation}
where $\mathrm{eff}(e) = (\mathcal{F}^-_e, \mathcal{F}^+_e)$ closes invalidated facts $\mathcal{F}^-_e$ and opens new facts $\mathcal{F}^+_e$, while unaffected facts persist by inertia.
For instance, placing a box on a table closes the character's \textit{holding} relation and opens an \textit{on-table} relation that persists until a later event moves it.

\noindent\textbf{Construction.}
We construct $G$ by coupling LLM-based extraction with a deterministic state engine.
First, the novel is divided into segments, from which an LLM builds a global catalog of canonical entities $\mathcal{V}$ and extracts segment-level candidate events and facts with textual evidence.
A cross-segment pass then merges duplicate records, separates actual occurrences from recollections, and orders all events chronologically along the storyline $\mathcal{E}$.
Finally, the deterministic engine executes the ordered events via Eq.~\eqref{eq:state_update}, verifying preconditions and updating fact intervals at each transition to materialize a globally consistent graph $G$.

\subsection{Cinematic Compilation}
\label{sec:cinematic_compilation}
Given the world graph $G$ and user requirements (e.g., target duration, style, and pacing), the Cinematic Compiler translates narrative facts into structured two-level production plans without altering story truth.
Specifically, an LLM generates the cinematic plans while rule-based checks verify their consistency with $G$ and the target duration.

\noindent\textbf{Global-level specification.}
The global level establishes film-wide narrative structure and visual identity.
For \textit{presentation strategy}, the compiler selects salient events from $\mathcal{E}$ with their causal precursors, organizes them into scenes $\{S_k\}$ with duration budgets, and translates style and pacing into staging guidelines.
Screen order is separated from the storyline so flashbacks reorder scenes without mutating storyline steps $t$ or states $\mathcal{F}_t$.
For \textit{entity appearance}, the compiler builds a canonical catalog over $\mathcal{V}$ specifying each entity's stable \textit{base appearance} and discrete \textit{appearance variants} for visible state changes in $\mathcal{F}$, serving as a shared reference across scenes to preserve visual identity.

\noindent\textbf{Scene-level scheduling.}
Conditioned on the global plan, the scene level details each scene $S_k$ through coupled execution and observation schedules.
The \textit{execution schedule} queries $\mathcal{F}_{t_k}$ at the scene's storyline step $t_k$ to initialize participating entities, active appearance variants, and initial states.
It then expands scene events into a single semantic action timeline over $\tau \in [0, T_k]$, elaborating intermediate performance and dialogue while preserving all preconditions and effects in $G$.
The \textit{observation schedule} then defines a sequence of shots over this shared execution, each specifying a temporal window $[\tau_{\mathrm{start}}, \tau_{\mathrm{end}}] \subseteq [0, T_k]$, target subjects, framing, and camera motion.

\subsection{Proxy-Guided World Simulation}
\label{sec:world_simulation}
Given the compiled plans, the Proxy-Guided World Simulator grounds world execution and observation in shared 3D environments without complex rigging or skeletal animation.
It factorizes synthesis into coarse geometric simulation and fine-grained generative rendering~\cite{chen2026codeworldmodel,huang2026programmableworldmodel}: lightweight 3D primitives enforce spatial structure, global motion, and state outcomes, while visual references and text prompts drive realistic appearance and performance.

\noindent\textbf{Asset and space instantiation.}
Following the global appearance catalog, the simulator instantiates a paired 3D geometric proxy and 2D visual reference $(M_v, R_v)$ for each entity $v \in \mathcal{V}$.
For each character or prop, $M_v$ is a lightweight 3D primitive encoding canonical scale and orientation, while $R_v$ comprises multi-view reference sheets synthesized from a shared base identity across its state variants.
For each location $l$, $M_l$ is a reusable 3D architectural blockout whose canonical renders condition environment references $R_l$, aligning 2D appearance with 3D geometry.

\noindent\textbf{Stateful 3D execution.}
For each scene $S_k$ at location $l$, let $\mathcal{W}_k(\tau) = \big\{M_l,\, \{\mathbf{T}_v(\tau) \circ M_v\}_{v \in \mathcal{V}_k}\big\}$ denote the continuous 3D world state over scene clock $\tau \in [0, T_k]$, where $\mathbf{T}_v(\tau) \in \mathrm{SE}(3)$ tracks the 3D pose of entity $v$.
Initialized at $\tau = 0$ from story state $\mathcal{F}_{t_k}$ to preserve prior placements, $\mathcal{W}_k(\tau)$ evolves causally under scheduled scene events $\mathcal{E}_k$:
\begin{equation}
\label{eq:world_dynamics}
\mathcal{W}_k(\tau) = \Phi\big(\mathcal{W}_k(0),\, \mathcal{E}_k|_{[0, \tau]}\big), \quad \mathcal{W}_k(0) \sim \mathcal{F}_{t_k},
\end{equation}
where the execution operator $\Phi$ grounds semantic actions into navigable 3D paths, timed translations, and orientation updates.
Concurrently, inter-entity interactions enforce kinematic coupling, locking a carried prop $p$ to its holder $h$ via $\mathbf{T}_p(\tau) = \mathbf{T}_h(\tau)\mathbf{T}_{h \to p}$ until a scheduled transfer or release anchors $\mathbf{T}_p(\tau)$ to its new location.
Directly integrating these updates over $\tau$ ensures that all event outcomes persist deterministically as subsequent actions unfold.

\noindent\textbf{Multi-camera proxy observation.}
Once the scene execution is established, scheduled shots $\{O_{k,j}\}$ are formulated as multi-perspective observations of this evolving 3D world $\mathcal{W}_k(\tau)$.
For each shot, the simulator computes an unobstructed virtual camera trajectory $\mathbf{C}_{k,j}(\tau)$ matching the planned framing and motion, and projects $\mathcal{W}_k(\tau)$ over $[\tau_{\mathrm{start}}, \tau_{\mathrm{end}}] \subseteq [0, T_k]$ via Eq.~\eqref{eq:overview_render} to render the geometric proxy sequence $P_{k,j}$.
Across the shot sequence, these virtual cameras observe the same underlying trajectory $\mathcal{W}_k(\tau)$ from distinct viewpoints and time windows, ensuring that all proxy videos $\{P_{k,j}\}$ remain strictly aligned in spatial geometry, mutual occlusions, and physical state outcomes.

\noindent\textbf{Multimodal video synthesis.}
Finally, each proxy video $P_{k,j}$ is rendered into a photorealistic cinematic shot $V_{k,j}$ through a multimodal conditional video generator:
\begin{equation}
\label{eq:video_synthesis}
V_{k,j} = \mathcal{G}_{\mathrm{video}}\big(P_{k,j},\, \mathcal{R}_{k,j},\, c_{k,j}\big).
\end{equation}
Here, the proxy sequence $P_{k,j}$ anchors spatial layout, camera trajectory, entity motion, and terminal prop placements; the active reference subset $\mathcal{R}_{k,j} \subset \{R_v\}_{v \in \mathcal{V}_k} \cup \{R_l\}$ enforces consistent character, prop, and environment appearance matched to the current state; and the shot prompt $c_{k,j}$ guides fine-grained action dynamics and expressive performance beyond coarse geometry.
Coupling explicit 3D world observations with multimodal generative priors enables our framework to synthesize visually rich films that improve spatial and causal coherence across cuts.

%% file: sec/main/04_benchmark.tex
\section{SceneWorldBench}
\label{sec:benchmark}
Prior benchmarks assess isolated clips~\cite{huang2024vbench,zheng2025vbench2,sun2025t2vcompbench} or evaluate end-to-end adaptation with entangled narrative factors~\cite{zuo2026filmworld}, obscuring why world execution fails across cuts.
To diagnose world persistence, we introduce \textbf{SceneWorldBench}, a scene-level benchmark with 20 spatiotemporally continuous multi-shot scripts and 400 evaluation items.

\noindent\textbf{Benchmark taxonomy.}
SceneWorldBench partitions the 20 scenes evenly into four targeted diagnostic categories (5 scenes each) and evaluates them alongside two global cinematic foundations.
Specifically, the four diagnostic dimensions probe both underlying world dynamics (\texttt{S}, \texttt{I}, \texttt{M}) and partial camera observability (\texttt{O}) across cuts:
\emph{Entity State Evolution} (\texttt{S}) tests whether prescribed attribute changes persist across shots while preserving underlying identity;
\emph{Interaction Dynamics} (\texttt{I}) evaluates physical contact, object handoffs, and post-release state retention;
\emph{Spatial Maneuvering} (\texttt{M}) examines trajectory continuity, obstacle avoidance, and re-emergence across occlusions; and
\emph{Cinematographic Observation} (\texttt{O}) assesses off-screen world persistence, viewpoint constraints, and reveal timing under partial observability.
Complementing these targeted diagnostics, two foundational dimensions evaluate holistic execution across all 20 scenes:
\emph{Narrative Fidelity} (\texttt{F}) verifies the faithful realization of prescribed plot events, while
\emph{Entity Consistency} (\texttt{C}) measures cross-shot stability of characters, props, and environments.

\noindent\textbf{Evaluation protocol.}
Each scene is paired with 20 binary-keyed diagnostic questions (10 targeting its focal diagnostic mechanism, 5 for \texttt{F}, and 5 for \texttt{C}), yielding 50 specialty questions per category and 100 global questions each for \texttt{F} and \texttt{C} across the benchmark.
To reduce text-prior bias in multimodal judges, our protocol decouples script-blind video observation from deterministic scoring.
Given only the synthesized video and the questions, the judge outputs a four-way verdict (\emph{Yes}, \emph{No}, \emph{Content Missing}, or \emph{Uncertain}) grounded in explicit video timestamp intervals across visual, auditory, and indirect evidence.
Finally, a deterministic verifier matches these timestamped verdicts against the ground-truth keys, penalizing \emph{Content Missing} and \emph{Uncertain} as incorrect.
All six dimensions (\texttt{S}, \texttt{I}, \texttt{M}, \texttt{O}, \texttt{F}, and \texttt{C}) are normalized to a 100-point scale and averaged with equal weights over \textit{five independent runs} to mitigate evaluator stochasticity, yielding the overall average (\textit{Avg}).

%% file: sec/main/05_experiments.tex
\section{Experiments}
\label{sec:exp}

\begin{table}[tp]
\centering
\caption{\textbf{Quantitative comparisons on SceneWorldBench.} We report scores (out of 100) across four diagnostic dimensions (\texttt{S}, \texttt{I}, \texttt{M}, \texttt{O}) and two global foundations (\textit{Narrative Fidelity} \texttt{F} and \textit{Entity Consistency} \texttt{C}), alongside the six-dimension equal-weighted average (\textit{Avg}) across 5 runs. The best and second-best results are highlighted in \textbf{bold} and \underline{underlined}, respectively.}
\label{tab:sceneworldbench}
\footnotesize
\setlength{\tabcolsep}{8.0pt}
\renewcommand{\arraystretch}{1.08}
\begin{fittable}
\begin{tabular}{l l cccc cc c}
\toprule
\multirow{2.2}{*}{\textbf{Method}} & \multirow{2.2}{*}{\textbf{Backbone LLM}} & \multicolumn{4}{c}{\textbf{World-Modeling Capabilities}} & \multicolumn{2}{c}{\textbf{Global Foundations}} & \multirow{2.2}{*}{\textbf{Avg} $\uparrow$} \\
\cmidrule(lr){3-6} \cmidrule(lr){7-8}
 & & \texttt{S} $\uparrow$ & \texttt{I} $\uparrow$ & \texttt{M} $\uparrow$ & \texttt{O} $\uparrow$ & \texttt{F} $\uparrow$ & \texttt{C} $\uparrow$ & \\
\midrule
\multicolumn{9}{l}{\textit{\textcolor{gray}{General-Purpose Coding Agents}}} \\
DeepSeekHarness & \textit{deepseek-v4.1-flash} & 62.40 & 78.40 & 50.80 & 78.40 & 76.20 & 73.20 & 69.90 \\
Kimi Code & \textit{kimi-k3.1-pro} & 73.20 & 69.20 & 66.40 & 75.60 & 74.80 & 61.40 & 70.10 \\
Codex & \textit{gpt-6-astra} & \underline{78.80} & \underline{84.80} & 54.80 & 68.40 & \underline{79.60} & 80.00 & 74.40 \\
\midrule
\multicolumn{9}{l}{\textit{\textcolor{gray}{Specialized Video Generation Agents}}} \\
VideoClaw~\cite{videoclaw2026} & \textit{deepseek-v4.1-flash} & 69.20 & 74.80 & 52.00 & 79.60 & 78.80 & 45.00 & 66.57 \\
VGoT~\cite{zheng2025vgot} & \textit{deepseek-v4.1-flash} & 74.40 & 70.40 & \underline{71.20} & 75.60 & 66.60 & 50.00 & 68.03 \\
MovieAgent~\cite{wu2025movieagent} & \textit{deepseek-v4.1-flash} & 69.60 & 76.80 & 59.20 & 79.20 & 78.00 & 78.60 & 73.57 \\
FilmWorld~\cite{zuo2026filmworld} & \textit{deepseek-v4.1-flash} & 72.00 & 77.60 & 60.40 & \underline{82.80} & 76.60 & \underline{85.60} & \underline{75.83} \\
\midrule
\rowcolor{lightblue!20}
\textbf{Film World Model (Ours)} & \textit{deepseek-v4.1-flash} & \textbf{80.00} & \textbf{90.40} & \textbf{94.00} & \textbf{88.00} & \textbf{85.40} & \textbf{93.40} & \textbf{88.53} \\
\bottomrule
\end{tabular}
\end{fittable}
% Add breathing room before the scene-level distribution figure.
\par\vspace{10pt}
\end{table}

\begin{figure}[tp]
    \centering
    \includegraphics[width=\textwidth]{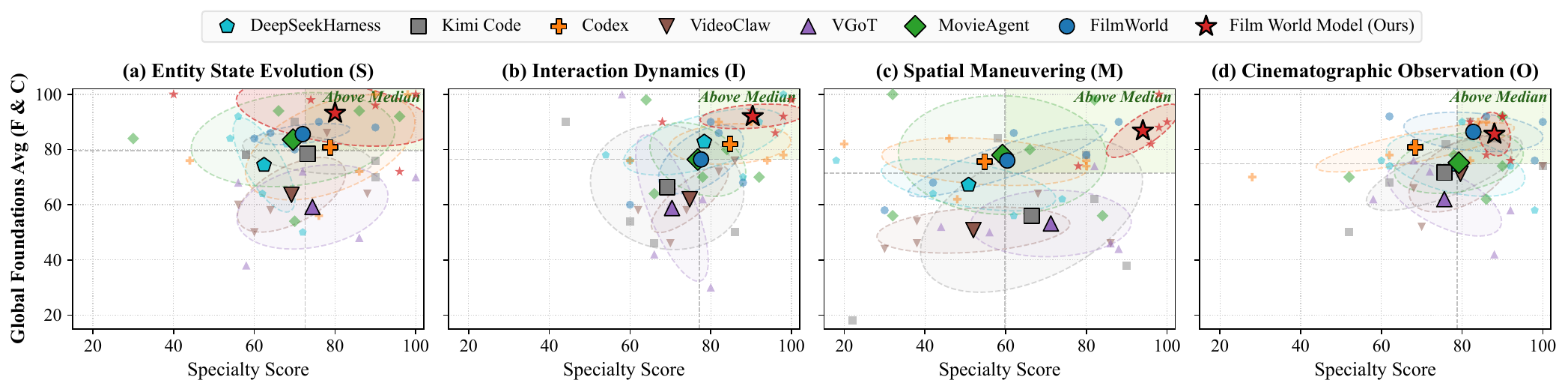}
    \caption{\textbf{Scene-level distribution of World-Modeling Capabilities vs.\ Global Foundations on SceneWorldBench.} Across panels (a) \texttt{S}, (b) \texttt{I}, (c) \texttt{M}, and (d) \texttt{O}, small markers show scene scores averaged over five evaluations of each fixed video; large bordered markers and shaded ellipses denote method centroids and $1\sigma$ covariance ellipses. The green \textit{Above Median} zone is bounded by coordinate-wise medians of method centroids. Our method's centroid lies within this zone and on the Pareto frontier in every panel.}
    \label{fig:sceneworld_scatter}
    \par\vspace{10pt} % Separate the stacked figures from the running text.
\end{figure}

\subsection{Experimental Settings}

\noindent\textbf{Benchmarks and metrics.}
We conduct evaluations on SceneWorldBench for controlled scene-level diagnosis, reporting scores across the four diagnostic dimensions (\texttt{S}, \texttt{I}, \texttt{M}, \texttt{O}), two global foundations (\texttt{F}, \texttt{C}), and their overall average (\textit{Avg}).
For novel adaptation, we adopt the most challenging \textit{Hard} split of FilmEval~\cite{zuo2026filmworld} comprising five narrative-dense novels, and report its official metrics: \textit{Cinematic Presentation} ($\mathcal{CP}$), \textit{Film Consistency} ($\mathcal{FC}$), \textit{Novel Fidelity} ($\mathcal{NF}$), and their overall average (\textit{Avg}).
Across both benchmarks, we employ \textit{gemini-4-argon} as the evaluator.

\noindent\textbf{Baselines.}
We compare against three general-purpose coding agents (Kimi Code, DeepSeekHarness, and Codex) and four specialized video generation agents (VideoClaw~\cite{videoclaw2026}, VGoT~\cite{zheng2025vgot}, MovieAgent~\cite{wu2025movieagent}, and FilmWorld~\cite{zuo2026filmworld}).
For fair comparison, all video agents share the same foundation models: \textit{deepseek-v4.1-flash-1017} as the LLM, \textit{gpt-image-2.5-sunburst} for image synthesis, and \textit{seedance-2.5} for 1080p audio-synced video generation.
Meanwhile, the coding agents are driven by their native backbones (\textit{kimi-k3.1-pro}, \textit{deepseek-v4.1-flash-1017}, and \textit{gpt-6-astra}, respectively) alongside the same visual synthesis tools.

\noindent \textbf{Implementation details.}
Our framework adopts the same foundation models as the video agent baselines, with the 3D proxy simulation and rendering pipeline implemented in Blender.
Across all evaluated methods, user requirements are standardized to moderate pacing and realistic cinematic style, with target durations set to 1 minute per scene on SceneWorldBench and 10--16 minutes per novel on FilmEval depending on narrative complexity.
To ensure fair comparison, we disable post-hoc asset verification and regeneration across all methods, evaluating all outputs under single-pass synthesis.
More details can be found in Appendix~\ref{sec:impl_details}.

\begin{table}[tp]
\centering
\caption{\textbf{Quantitative comparisons on FilmEval-Hard.} We evaluate generated videos across three primary dimensions: \textit{Novel Fidelity} (NHR, LR, SR), \textit{Film Consistency} (CC, SC, OC), and \textit{Cinematic Presentation} (VP, NEP, AVP), alongside the overall average (\textit{Avg}). The best and second-best results are highlighted in \textbf{bold} and \underline{underlined}, respectively.}
\label{tab:filmeval}
\footnotesize
\setlength{\tabcolsep}{5.0pt}
\renewcommand{\arraystretch}{1.08}
\begin{fittable}
\begin{tabular}{l l ccc ccc ccc c}
\toprule
\multirow{2.2}{*}{\textbf{Method}} & \multirow{2.2}{*}{\textbf{Backbone LLM}} & \multicolumn{3}{c}{\textbf{Novel Fidelity}} & \multicolumn{3}{c}{\textbf{Film Consistency}} & \multicolumn{3}{c}{\textbf{Cinematic Presentation}} & \multirow{2.2}{*}{\textbf{Avg} $\uparrow$} \\
\cmidrule(lr){3-5} \cmidrule(lr){6-8} \cmidrule(lr){9-11}
 & & NHR $\uparrow$ & LR $\uparrow$ & SR $\uparrow$ & CC $\uparrow$ & SC $\uparrow$ & OC $\uparrow$ & VP $\uparrow$ & NEP $\uparrow$ & AVP $\uparrow$ & \\
\midrule
\multicolumn{12}{l}{\textit{\textcolor{gray}{General-Purpose Coding Agents}}} \\
DeepSeekHarness & \textit{deepseek-v4.1-flash} & 91.22 & 96.20 & \underline{90.00} & 72.14 & \underline{91.21} & 94.06 & 73.20 & 77.40 & 79.00 & 84.94 \\
Kimi Code & \textit{kimi-k3.1-pro} & 91.36 & 96.40 & 89.40 & 76.18 & 90.36 & 94.69 & 73.40 & 76.60 & 77.60 & 85.11 \\
Codex & \textit{gpt-6-astra} & 91.33 & 96.00 & 89.80 & 77.85 & 90.96 & 93.63 & 73.20 & \underline{77.80} & \underline{79.40} & 85.55 \\
\midrule
\multicolumn{12}{l}{\textit{\textcolor{gray}{Specialized Video Generation Agents}}} \\
VideoClaw~\cite{videoclaw2026} & \textit{deepseek-v4.1-flash} & 89.65 & 95.80 & 89.40 & 66.23 & 91.04 & 93.76 & 72.00 & 75.40 & 78.20 & 83.50 \\
VGoT~\cite{zheng2025vgot} & \textit{deepseek-v4.1-flash} & 79.78 & 95.60 & 85.40 & 76.60 & 89.95 & 92.99 & 72.60 & 73.40 & 73.40 & 82.19 \\
MovieAgent~\cite{wu2025movieagent} & \textit{deepseek-v4.1-flash} & 89.04 & 96.20 & 86.40 & 81.04 & 89.59 & 90.65 & 73.00 & 74.00 & 72.60 & 83.61 \\
FilmWorld~\cite{zuo2026filmworld} & \textit{deepseek-v4.1-flash} & \underline{93.99} & \underline{96.60} & 88.60 & \underline{85.09} & 89.89 & \underline{95.30} & \underline{73.60} & 76.40 & 77.80 & \underline{86.36} \\
\midrule
\rowcolor{lightblue!20}
\textbf{Film World Model (Ours)} & \textit{deepseek-v4.1-flash} & \textbf{95.36} & \textbf{98.20} & \textbf{92.60} & \textbf{94.38} & \textbf{93.53} & \textbf{97.20} & \textbf{74.00} & \textbf{78.00} & \textbf{80.60} & \textbf{89.32} \\
\bottomrule
\end{tabular}
\end{fittable}
\end{table}

\begin{figure}[tp]
    \centering
    % Equal-height image areas align the two independent figure captions.
    \begin{minipage}[t]{0.485\linewidth}
        \vspace{0pt}
        \begin{minipage}[c][0.57\linewidth][c]{\linewidth}
            \centering
            \includegraphics[width=\linewidth]{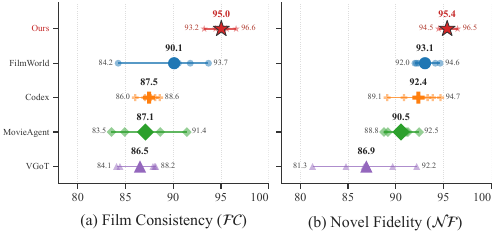}
        \end{minipage}
        \caption{\textbf{Performance stability across novels on FilmEval-Hard.} Across the five novels, baselines fluctuate markedly in both (a) $\mathcal{FC}$ and (b) $\mathcal{NF}$, whereas our Film World Model attains the highest mean score with a consistently narrow spread.}
        \label{fig:filmeval_stability}
    \end{minipage}\hfill
    \begin{minipage}[t]{0.485\linewidth}
        \vspace{0pt}
        \begin{minipage}[c][0.57\linewidth][c]{\linewidth}
            \centering
            \includegraphics[width=\linewidth]{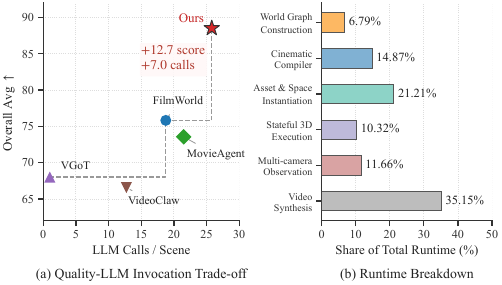}
        \end{minipage}
        \caption{\textbf{Invocation efficiency and runtime diagnosis.} (a) Quality--LLM invocation trade-off: our framework advances the Pareto frontier, achieving a $+12.7$ score leap over FilmWorld~\cite{zuo2026filmworld} with only $+7.0$ additional LLM calls per scene. (b) Fine-grained runtime breakdown across pipeline components.}
        \label{fig:efficiency_runtime}
    \end{minipage}
\end{figure}

\subsection{Quantitative Analysis}

\noindent\textbf{Comparisons on SceneWorldBench.}
As shown in Tab.~\ref{tab:sceneworldbench}, Film World Model achieves a state-of-the-art average (\textit{Avg}) of 88.53, ranking first across all six dimensions and outperforming the leading video agent FilmWorld~\cite{zuo2026filmworld} (75.83) by +12.70 points, and top coding agents Codex (74.40) and Kimi Code (70.10) by +14.13 and +18.43 points.
General-purpose coding agents lack 3D grounding: despite a stronger \textit{gpt-6-astra} backbone, Codex is competitive in \texttt{I} (84.80) and \texttt{F} (79.60) but drops to 54.80 in \textit{Spatial Maneuvering} (\texttt{M}).
Meanwhile, specialized video agents excel in \textit{Cinematographic Observation} (\texttt{O}, up to 82.80), yet remain constrained in 3D trajectory continuity (\texttt{M} $\le$ 71.20) without spatial simulation.
Grounding camera scheduling in 3D proxy execution advances both \texttt{M} (94.00) and \texttt{O} (88.00) to the top.
Furthermore, baselines struggle to jointly optimize \textit{Entity State Evolution} (\texttt{S}) and \textit{Entity Consistency} (\texttt{C}): VGoT~\cite{zheng2025vgot} reaches 74.40 in \texttt{S} but drops to 50.00 in \texttt{C}, whereas MovieAgent~\cite{wu2025movieagent} maintains 78.60 in \texttt{C} with 69.60 in \texttt{S}.
Decoupling invariant identity anchors from mutable states in our world graph resolves this tension, elevating both \texttt{S} (80.00) and \texttt{C} (93.40).
Consequently, while most baseline centroids fall outside the \textit{Above Median} zone in Fig.~\ref{fig:sceneworld_scatter}, ours consistently lies squarely within this zone and remains on the Pareto frontier across all four panels.

% Keep the run-in heading with at least two lines of its paragraph.
\begingroup
\clubpenalties 1 10000\relax
\noindent \textbf{Comparisons on FilmEval-Hard.} 
Moving to end-to-end novel adaptation in Tab.~\ref{tab:filmeval}, Film World Model achieves a leading overall average (Avg) of 89.32, ranking first across all nine sub-metrics and outperforming the runner-up FilmWorld~\cite{zuo2026filmworld} (86.36) by +2.96 points and top coding agent Codex (85.55) by +3.77 points. While existing methods maintain reasonable local scene/object consistency (SC, OC), they suffer from severe character drift over 10--16 minute horizons (CC $\le$ 85.09). By pairing canonical appearance catalogs with discrete state variants, our framework elevates CC to 94.38 (+9.29 over FilmWorld) while anchoring spatial-object persistence via 3D proxy simulation (93.53 SC, 97.20 OC). Furthermore, our dynamic world graph preserves long-range causal chains, driving clear gains in Novel Fidelity (95.36 NHR, 98.20 LR, 92.60 SR), while coupled execution-observation scheduling sharpens Cinematic Presentation (80.60 AVP). As shown in Fig.~\ref{fig:filmeval_stability}, whereas baselines fluctuate markedly across novels (e.g., FilmWorld spans 84.2--93.7 in $\mathcal{FC}$), our model achieves the highest mean scores (95.0 $\mathcal{FC}$, 95.4 $\mathcal{NF}$) with a remarkably tight spread (93.2--96.6 $\mathcal{FC}$, 94.5--96.5 $\mathcal{NF}$), confirming robust scalability to long-form narratives.

\par\endgroup

\begin{table}[tp]
\centering
\caption{\textbf{Ablation study of core components on SceneWorldBench.} We evaluate key design choices across all three core modules of Film World Model. Best scores are in \textbf{bold}, and the most severe performance drop per column is marked in \textcolor{red!75!black}{\textbf{red}}.}
\label{tab:ablation}
\footnotesize
\setlength{\tabcolsep}{4.0pt} 
\renewcommand{\arraystretch}{1.08}
\begin{fittable}
\begin{tabular}{l cccc cc c}
\toprule
\textbf{Method Variant} & \texttt{S}\,$\uparrow$ & \texttt{I}\,$\uparrow$ & \texttt{M}\,$\uparrow$ & \texttt{O}\,$\uparrow$ & \texttt{F}\,$\uparrow$ & \texttt{C}\,$\uparrow$ & \textbf{Avg}\,$\uparrow$ \\
\midrule
\multicolumn{8}{l}{\textit{\textcolor{gray}{Dynamic World Graph Construction}}} \\
\hspace{4pt}w/o Dynamic World Graph & 74.4 & 87.2 & 93.2 & 86.4 & \textcolor{red!75!black}{\textbf{80.4}} & 91.8 & 85.57 \\
\midrule
\multicolumn{8}{l}{\textit{\textcolor{gray}{Cinematic Compilation}}} \\
\hspace{4pt}w/o Appearance Variants & \textcolor{red!75!black}{\textbf{71.6}} & 90.0 & 94.0 & 88.0 & 84.8 & 93.0 & 86.90 \\
\hspace{4pt}w/o Coupled Scheduling & 79.2 & 88.4 & 91.6 & 83.6 & 84.6 & 93.2 & 86.77 \\
\midrule
\multicolumn{8}{l}{\textit{\textcolor{gray}{Proxy-Guided World Simulation}}} \\
\hspace{4pt}w/o Kinematic Coupling & 79.6 & 80.8 & 94.0 & 88.0 & 84.8 & 93.2 & 86.73 \\
\hspace{4pt}w/o 3D Proxy Guidance & 77.6 & \textcolor{red!75!black}{\textbf{74.4}} & \textcolor{red!75!black}{\textbf{64.8}} & \textcolor{red!75!black}{\textbf{80.4}} & 83.2 & \textcolor{red!75!black}{\textbf{86.4}} & \textcolor{red!75!black}{\textbf{77.80}} \\
\midrule
\rowcolor{lightblue!20}
\textbf{Film World Model (Full)} & \textbf{80.0} & \textbf{90.4} & \textbf{94.0} & \textbf{88.0} & \textbf{85.4} & \textbf{93.4} & \textbf{88.53} \\
\bottomrule
\end{tabular}
\end{fittable}
\par\vspace{14pt} % Separate the two diagnostic tables.
\end{table}

\begin{table}[tp]
\centering
\caption{\textbf{Backbone LLM robustness on SceneWorldBench.} Evaluating Ours across three backbones against baselines with identical LLMs, we consistently achieve substantial gains (\textcolor{teal!80!black}{$\Delta$}).}
\label{tab:backbone_robustness}
\footnotesize
\setlength{\tabcolsep}{2.5pt}
\renewcommand{\arraystretch}{1.08}
\begin{fittable}
\begin{tabular}{l cccc cc c c}
\toprule
\textbf{Framework} & \texttt{S}\,$\uparrow$ & \texttt{I}\,$\uparrow$ & \texttt{M}\,$\uparrow$ & \texttt{O}\,$\uparrow$ & \texttt{F}\,$\uparrow$ & \texttt{C}\,$\uparrow$ & \textbf{Avg}\,$\uparrow$ & \textcolor{teal!80!black}{\textbf{$\Delta$}} \\
\midrule

\multicolumn{9}{l}{\textit{\textcolor{gray}{Backbone: deepseek-v4.1-flash}}} \\
\hspace{4pt}DeepSeekHarness& 62.4 & 78.4 & 50.8 & 78.4 & 76.2 & 73.2 & 69.90 &-- \\
\rowcolor{lightblue!20}
\hspace{4pt}\textbf{Film World Model (Ours)} &  \textbf{80.0} & \textbf{90.4} & \textbf{94.0} & \textbf{88.0} & \textbf{85.4} & \textbf{93.4} & \textbf{88.53} & \textcolor{teal!80!black}{\textbf{+18.63}} \\

\midrule

\multicolumn{9}{l}{\textit{\textcolor{gray}{Backbone: kimi-k3.1-pro}}} \\
\hspace{4pt}Kimi Code & 73.2 & 69.2 & 66.4 & 75.6 & 74.8 & 61.4 & 70.10 & -- \\
\rowcolor{lightblue!20}
\hspace{4pt}\textbf{Film World Model (Ours)} & \textbf{81.2} & \textbf{90.0} & \textbf{93.6} & \textbf{88.8} & \textbf{86.6} & \textbf{93.0} & \textbf{88.87} & \textcolor{teal!80!black}{\textbf{+18.77}} \\

\midrule

\multicolumn{9}{l}{\textit{\textcolor{gray}{Backbone: gpt-6-astra}}} \\
\hspace{4pt}Codex & 78.8 & 84.8 & 54.8 & 68.4 & 79.6 & 80.0 & 74.40 & -- \\
\rowcolor{lightblue!20}
\hspace{4pt}\textbf{Film World Model (Ours)} & \textbf{82.8} & \textbf{90.8} & \textbf{93.6} & \textbf{90.0} & \textbf{88.6} & \textbf{93.8} & \textbf{89.93} & \textcolor{teal!80!black}{\textbf{+15.53}} \\

\bottomrule
\end{tabular}
\end{fittable}
\par\vspace{14pt} % Balance the gap between the diagnostic tables and text.
\end{table}

\subsection{Ablation and Diagnostic Studies}

\noindent \textbf{Component-wise Ablations.} 
Tab.~\ref{tab:ablation} reveals a clear functional division across our three core modules, where each component governs distinct world-modeling dimensions.
First, replacing the Dynamic World Graph with direct text prompting weakens causal state tracking, causing the steepest drop in narrative fidelity (\texttt{F}, $-5.0$) alongside degraded state evolution (\texttt{S}, $-5.6$).
Second, within Cinematic Compilation, ablating discrete appearance variants fails to visually anchor state transitions and triggers the sharpest decline in \texttt{S} ($-8.4$), whereas decoupling execution and observation schedules breaks off-screen temporal alignment, selectively impairing cinematographic observation (\texttt{O}, $-4.4$).
Finally, in Proxy-Guided World Simulation, disabling kinematic coupling disrupts object handoffs (\texttt{I}, $-9.6$), while removing 3D proxy guidance altogether forfeits spatial grounding, severely collapsing spatial maneuvering (\texttt{M}, $-29.2$) alongside \texttt{I}, \texttt{O}, and entity consistency (\texttt{C}, $-7.0$).

\noindent \textbf{Invocation Efficiency and Runtime Diagnosis.}
Estimating nominal single-pass LLM invocations per scene in Fig.~\ref{fig:efficiency_runtime}(a), we observe that while existing baselines either suffer from low-invocation degradation or plateau despite intensive querying, our framework achieves a substantial $+12.7$ performance leap with only $+7.0$ additional calls over FilmWorld~\cite{zuo2026filmworld}, establishing a clear quality--cost Pareto frontier.
In Fig.~\ref{fig:efficiency_runtime}(b), we further decompose Proxy-Guided World Simulation into four sub-steps alongside World Graph Construction and Cinematic Compiler to evaluate normalized runtime shares under standardized token throughput.
The breakdown confirms that end-to-end latency is primarily dominated by foundation visual generation in Video Synthesis ($35.15\%$) and Asset \& Space Instantiation ($21.21\%$), whereas our core symbolic graph construction ($6.79\%$) and 3D proxy execution ($10.32\%$) modules introduce only minor computational overhead.

\noindent \textbf{Backbone LLM Robustness.}
To disentangle architectural gains from foundation model capacity, we evaluate our framework across three distinct LLM backbones against coding agents driven by identical models (Tab.~\ref{tab:backbone_robustness}).
Across all pairings, our method delivers substantial improvements across every dimension ($\Delta$ of $+15.53$ to $+18.77$ in \textit{Avg}), with the most pronounced leaps in spatial maneuvering (\texttt{M}, $+27.2$ to $+43.2$), entity consistency (\texttt{C}, $+13.8$ to $+31.6$), and cinematographic observation (\texttt{O}).
Moreover, whereas baseline scores fluctuate noticeably across underlying models ($69.90$ to $74.40$), our overall performance remains tightly bounded at a high plateau ($88.53$ to $89.93$), confirming that explicit world modeling and 3D proxy grounding are largely invariant to LLM backbone variations.

\begin{figure}[tp]
    \centering
    \includegraphics[width=\textwidth]{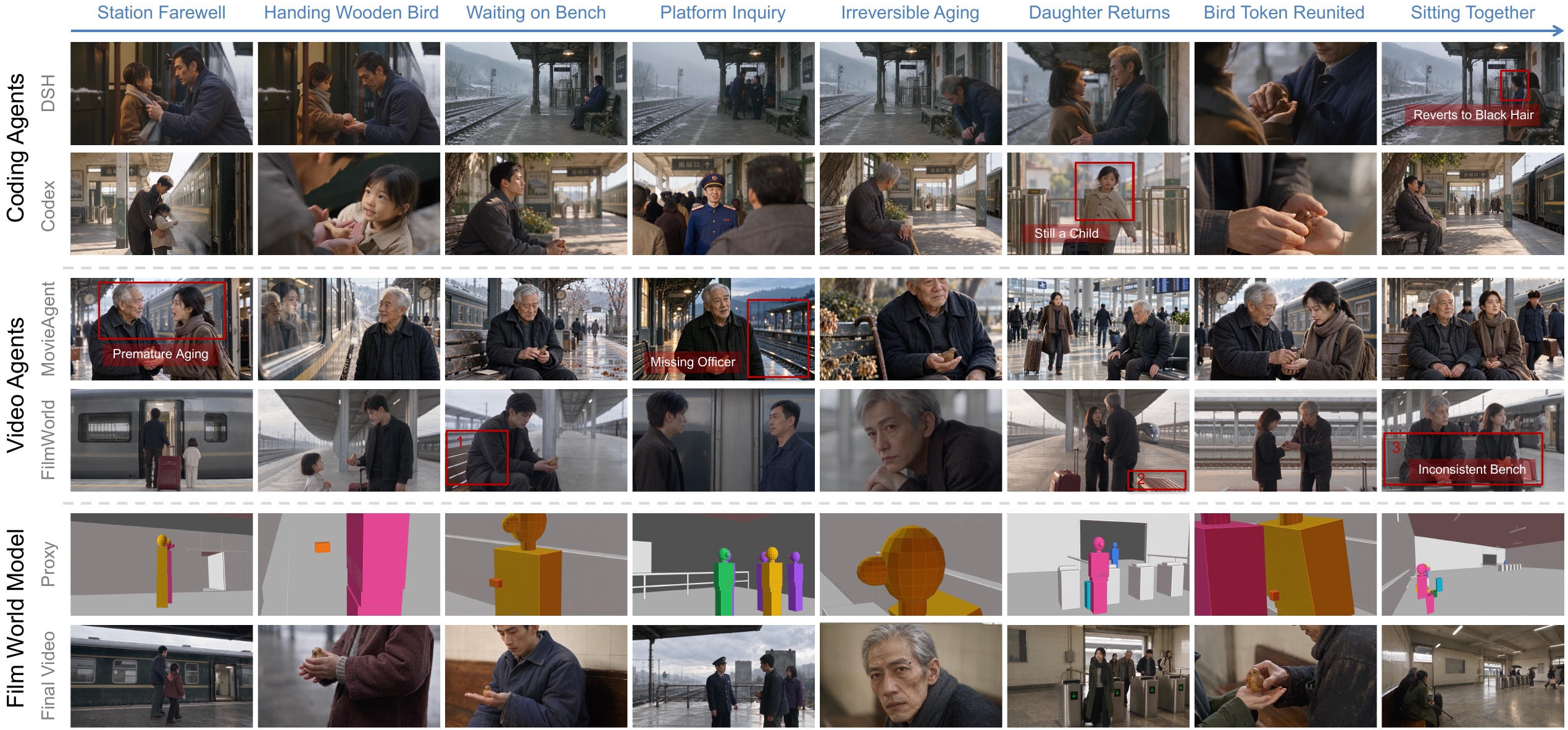}
        \caption{\textbf{Qualitative comparison on a representative scene.} Coding agents, including DeepSeekHarness (DSH) and Codex, and video agents, including MovieAgent~\cite{wu2025movieagent} and FilmWorld~\cite{zuo2026filmworld}, suffer from state rollback, unupdated character ages, missing entities, and drifting 3D geometry across cuts (\textcolor{red!80!black}{red boxes}). Guided by explicit state tracking and lightweight 3D geometric proxies (Row~5), Film World Model (Ours) (Row~6) preserves irreversible aging, accurate prop handovers, and view-consistent 3D staging throughout the sequence.}
    \label{fig:qualitative}
\end{figure}

\subsection{Qualitative Analysis}
Fig.~\ref{fig:qualitative} qualitatively compares our framework against two representative coding agents, DeepSeekHarness (DSH) and Codex, and two video agents, MovieAgent~\cite{wu2025movieagent} and FilmWorld~\cite{zuo2026filmworld}, on a multi-shot station reunion scene.

\noindent \textbf{State Persistence and Entity Interaction (\texttt{S} \& \texttt{I}).}
Across the transition from childhood farewell (Cols.~1--2) to the father's aging (Col.~5) and adult reunion (Cols.~6--8), most baselines fail to maintain state coherence (\textcolor{red!80!black}{red boxes}).
Specifically, DSH exhibits state rollback in Col.~8 by reverting the elderly father to black hair, while Codex leaves the returning daughter as a young child in Col.~6.
Meanwhile, MovieAgent prematurely renders both characters as aged/adult from Col.~1 and omits the station officer in Col.~4.
In contrast, our deterministic state engine updates the dynamic world graph $\mathcal{G}$ at each milestone and binds each shot to its corresponding age-variant visual anchor and prop state, ensuring coherent progression.

\noindent \textbf{3D Spatial Continuity Across Camera Cuts (\texttt{M} \& \texttt{O}).}
Lacking a persistent 3D environment, baselines reconstruct scene geometry from scratch at each cut, leading to disjointed spatial layouts.
Most notably, FilmWorld suffers from severe structural drift, where the platform bench repeatedly mutates in style and orientation across Cols.~3, 6, and~8.
By projecting every shot from a single continuous 3D execution via lightweight geometric primitives (Row~5), our framework provides explicit depth, occlusion, and framing priors, faithfully aligning final video synthesis (Row~6) with the intended 3D staging across all cuts.

%% file: sec/main/06_conclusion.tex
\section{Conclusion}
\label{sec:conclusion}

We reformulate novel-to-film generation as coupled \textit{world execution and observation}, shifting from isolated per-shot synthesis to evolving a persistent world and deriving each shot as a camera observation.
We realize this paradigm with Film World Model, which constructs a dynamic world graph, compiles two-level production plans, and executes scene events in a 3D simulator to render proxy observations that anchor final video synthesis.
Coupled with our diagnostic benchmark SceneWorldBench, extensive evaluations from single-scene to full-novel adaptation verify that grounding synthesis in an executable world yields superior spatiotemporal coherence and world persistence.

%% file: sec/appendix/index.tex
% =========================================================================
\begingroup
% Match the compact figure spacing used in the experimental sections.
\setlength{\intextsep}{7pt}
\setlength{\textfloatsep}{10pt}
\clubpenalty=10000
\widowpenalty=10000
\section{Implementation Details of Film World Model}
\label{sec:impl_details}

This section follows the pipeline from narrative evidence to cinematic observations. The running example is the opening of the fourth scene of \textit{The Necklace}: Mathilde explains her distress, and Forestier retrieves and opens a jewel box. The world graph establishes the story conditions. Cinematic compilation turns them into coordinated schedules; world simulation then makes their consequences visible.

\input{sec/appendix/implementation_details}
\clearpage
\subsection{Baseline Configurations and Fair Comparison Setup}
\label{subsec:baseline_setup}
\input{sec/appendix/baseline_setup}

% =========================================================================
\clearpage
\input{sec/appendix/benchmark_details}

\clearpage
\endgroup
\section{Additional Experimental Results}
\label{sec:add_exp}

\subsection{Per-Scene Results and Evaluation Variability}
\label{subsec:per_scene_results}
\input{sec/appendix/results/per_scene}

\clearpage
\subsection{Per-Novel Breakdown on FilmEval-Hard}
\label{subsec:per_novel_results}
\input{sec/appendix/results/per_novel}

\clearpage
\subsection{From Narrative Events to Cinematic Observations}
\label{subsec:walkthrough}
\input{sec/appendix/results/necklace_walkthrough}

\clearpage
\subsection{Analysis of 3D Proxy Granularity}
\label{subsec:proxy_granularity}
\input{sec/appendix/results/proxy_granularity}

\clearpage
\subsection{Additional Qualitative Comparisons}
\label{subsec:more_qualitative}
\input{sec/appendix/results/qualitative_comparisons}

% =========================================================================
\section{Human Evaluation and Automatic--Human Alignment}
\label{sec:human_eval}

\input{sec/appendix/human_evaluation}

% =========================================================================
\clearpage
\section{Limitations, Future Directions, and Broader Impact}
\label{sec:limitations}

\subsection{Limitations and Failure Case Analysis}
\label{subsec:failure_cases}
\input{sec/appendix/discussion/limitations}

\clearpage
\subsection{Future Directions}
\label{subsec:future_directions}
\input{sec/appendix/discussion/future_directions}

\subsection{Ethical Considerations and Broader Impact}
\label{subsec:broader_impact}
\input{sec/appendix/discussion/ethics}

%% file: sec/appendix/implementation_details.tex
\definecolor{implink}{HTML}{203747}
\definecolor{implteal}{HTML}{28776E}
\lstdefinestyle{implrecord}{
  basicstyle=\fontfamily{cmtt}\fontsize{7.8}{9.5}\selectfont,
  columns=fullflexible,keepspaces=true,showstringspaces=false,
  breaklines=true,breakatwhitespace=false,breakindent=8pt,
  frame=none,backgroundcolor=\color{white},
  xleftmargin=0pt,xrightmargin=0pt,aboveskip=3pt,belowskip=0pt,
  numbers=none,
}
\newcounter{implalgorithm}
\newenvironment{implsteps}{%
  \small
  \begin{enumerate}[label=\textcolor{gray}{\scriptsize\arabic*},
    leftmargin=19pt,labelsep=7pt,itemsep=1pt,parsep=0pt,topsep=5pt]
}{\end{enumerate}}

\subsection{Dynamic World Graph Construction}
\label{subsec:world_graph_impl}

Given a novel $N$, we construct a dynamic world graph $G=(\mathcal{V},\mathcal{F},\mathcal{E})$ of entities, facts, and events (Algorithm~\ref{alg:world_graph_impl}). Each fact $f$ has a validity interval $I_f$ in story time. At narrative boundary $t$, the world state is \mbox{$\mathcal{F}_t=\{f\in\mathcal{F}\mid t\in I_f\}$}. Cinematic compilation follows these states and the changes induced by events.

Identity comes first. We normalize entity mentions across the narrative: an LLM uses textual evidence to associate names, aliases, and contextual references with canonical characters, locations, and props. Changes described in different passages can then accumulate around the same story participant. In the running example, Madame Forestier and Mathilde's friend refer to one character throughout the interaction.

With canonical entities established, we extract events, state propositions, and temporal relations. Each event links its participants to prerequisites and resulting changes. Precedence, simultaneity, and overlap establish a partial order $\prec$ over event boundaries. This order places occurrences in story time, including those introduced through recollection. Beliefs and reported claims retain their narrative perspective. A character's knowledge remains distinct from the world state.

Source passages anchor every extracted event and fact. Surrounding context disambiguates repeated wording; an event's evidence also supports the state changes it directly expresses. Each proposition thus keeps its narrative context, giving the system evidence to revisit when interpretations conflict.

\refstepcounter{implalgorithm}\label{alg:world_graph_impl}
\begin{tcolorbox}[enhanced,colback=white,colframe=implink!35,
  boxrule=.5pt,arc=1pt,left=9pt,right=9pt,top=5pt,bottom=6pt,
  title={Algorithm \theimplalgorithm\quad Evidence-grounded world graph construction},
  colbacktitle=tieravg,coltitle=implink,fonttitle=\small\sffamily\bfseries]
{\small\textbf{Input:} novel $N$.\quad
\textbf{Output:} graph $G$ and evidence-supported world states $\mathcal{F}_t$.}
\begin{implsteps}
\item $\mathcal{V}\leftarrow$ normalize entity mentions using their narrative context.
\item $(\widehat{\mathcal{E}},\widehat{\mathcal{F}},\mathcal{R}_{\mathrm{time}})\leftarrow$ extract events, facts, and temporal relations conditioned on $\mathcal{V}$.
\item \textbf{For each} candidate event or fact $r$:
\item \hspace*{10pt}$\varepsilon_r\leftarrow$ locate its supporting passage and resolve contextual ambiguity.
\item \textbf{End for}
\item $(\mathcal{E},\mathcal{F})\leftarrow$ ground candidate events and facts in $\mathcal{V}$ and $\{\varepsilon_r\}$.
\item Establish the partial order $\prec$ over event boundaries from $\mathcal{R}_{\mathrm{time}}$.
\item Anchor observations and event effects to the corresponding story boundaries.
\item Derive each $I_f$ from event effects, the boundary order $\prec$, and persistence scopes.
\item \textbf{For each} event $e$:
\item \hspace*{10pt}Evaluate $\mathrm{pre}(e)$ against the evidence-supported state before $e$.
\item \textbf{End for}
\item Refine inconsistent interpretations using $\{\varepsilon_r\}$ and recompute affected states.
\item \textbf{Return} $G=(\mathcal{V},\mathcal{F},\mathcal{E})$ with states $\mathcal{F}_t=\{f\in\mathcal{F}\mid t\in I_f\}$.
\end{implsteps}
\end{tcolorbox}

Deterministic state propagation integrates the grounded propositions into evolving world states. Observations establish conditions at narrative boundaries; event effects update them after their preconditions have been checked against the preceding state. Unaffected facts persist within a specified \emph{persistence scope}, recorded in the \texttt{persistence} field. A fact may remain valid across episodes, within one episode, or at a single boundary. Together with subsequent state changes, this scope determines $I_f$. Unresolved temporal relations retain uncertainty, while incompatible evidence prompts source-guided refinement.

The graph now supplies evidence-supported states at the story boundaries selected for filming. For \textit{The Necklace}, the pipeline yields 126 entities, 59 events, and 101 facts.

Forestier's retrieval and opening of the jewel box show how a passage enters the graph. The box starts inside the wardrobe. The text then establishes two effects: removal from the wardrobe and opening of the box.

\begin{tcolorbox}[enhanced,colback=storybg,colframe=storybg,boxrule=0pt,
  arc=1pt,left=9pt,right=9pt,top=7pt,bottom=7pt,fontupper=\small]
\textbf{Source evidence for retrieval and opening}\\[3pt]
\textit{Madame Forestier brought out a large jewel box from a mirrored wardrobe and opened it before her. \textquotedblleft Choose, my dear,\textquotedblright\ she said.}
\end{tcolorbox}

The recorded event \texttt{e\_open\_jewel\_box} combines retrieval and opening. The excerpts follow its retrieval effect from a change in containment to a grounded fact with canonical participants, a temporal anchor, and source evidence. Here, \texttt{episode} confines the fact's validity to the borrowing episode.

\noindent
\begin{minipage}[t]{.483\linewidth}
\vspace{0pt}
\begin{tcolorbox}[enhanced,colback=white,colframe=implink!25,
  boxrule=.45pt,arc=1pt,left=7pt,right=7pt,top=5pt,bottom=6pt,
  equal height group=graphrecords,
  title={Composite event: retrieval effect},
  colbacktitle=tieravg,coltitle=implink,fonttitle=\small\sffamily\bfseries]
\begin{lstlisting}[style=implrecord]
{
  "id": "e_open_jewel_box",
  "requirements": [],
  "changes": [
    {
      "kind": "relation",
      "subject": "prop_25",
      "predicate": "located_in",
      "object": "prop_26",
      "polarity": false,
      "persistence": "episode",
      "evidence": []
    }
  ]
}
\end{lstlisting}
\end{tcolorbox}
\end{minipage}\hfill
\begin{minipage}[t]{.493\linewidth}
\vspace{0pt}
\begin{tcolorbox}[enhanced,colback=white,colframe=implteal!35,
  boxrule=.45pt,arc=1pt,left=7pt,right=7pt,top=5pt,bottom=6pt,
  equal height group=graphrecords,
  title={Evidence-grounded graph fact},
  colbacktitle=implteal!7,coltitle=implteal,fonttitle=\small\sffamily\bfseries]
\begin{lstlisting}[style=implrecord]
{
  "id": "fact_82c639920cc6e01e458c",
  "subject": "entity_abbdf5376a3584d0b7b0",
  "predicate": "located_in",
  "object": "entity_3c02566bfc3505ee28d3",
  "polarity": false,
  "anchor": {
    "event_id": "event_e11775fd90c014d561c4",
    "side": "after"
  },
  "persistence": "episode",
  "evidence": [
    {
      "start": 5831,
      "end": 5957
    }
  ]
}
\end{lstlisting}
\end{tcolorbox}
\end{minipage}

Table~\ref{tab:graph_boundary_queries} summarizes both effects of the composite event. Retrieval ends containment in the wardrobe; opening establishes the box's open state. These conditions guide the compiler as it expands the event into observable actions.

\begin{table}[!ht]
\centering\small
\caption{\textbf{State evolution supported by the source passage.} The graph distinguishes established conditions from states that the passage leaves unspecified.}
\label{tab:graph_boundary_queries}
\setlength{\tabcolsep}{7pt}\renewcommand{\arraystretch}{1.15}
\begin{tabular*}{\linewidth}{@{\extracolsep{\fill}}lll@{}}
\toprule
\textbf{Proposition} & \textbf{Before the event} & \textbf{After the event}\\
\midrule
The box is inside the wardrobe & True & False\\
The box is open & Unspecified & True\\
\bottomrule
\end{tabular*}
\end{table}

\FloatBarrier
\subsection{Cinematic Compilation}
\label{subsec:compiler_impl}

Given $G$ and the user requirements $U$, the compiler selects events with their causal context and organizes them into scenes. Narrative beats specify which outcomes to communicate and how strongly to emphasize them. The LLM assigns relative scene weights $w_k$ to distribute the requested film duration $T^\star$ into scene duration targets $\bar{T}_k$:
\[
\bar{T}_k=T^\star\frac{w_k}{\sum_\ell w_\ell}.
\]
The budget guides pacing. Completed performance determines each scene's realized duration $T_k$. A shared appearance specification associates canonical identities with variants appropriate to the selected story intervals.

At scene level, the LLM expands events into ordered actions and associated dialogue. It explicitly links each narrative effect to the action that establishes it. Let $\hat d_a$ denote an action's proposed duration and $c_a$ the longest total speech duration assigned to any one speaker during that action. Utterance length and punctuation provide the speech-duration estimate. The compiled action duration is $d_a=\max(\hat d_a,c_a)$, taking $c_a=0$ when no dialogue accompanies the action. An action must leave time for its dialogue. Actions run consecutively within each event. Associated dialogue shares the action interval, with each speaker's lines ordered sequentially; unassociated dialogue follows the event's actions.

% Queue the overview early so the next page can pair it with the timing rules.
\begin{figure}[!t]
\centering
\includegraphics[width=\linewidth]{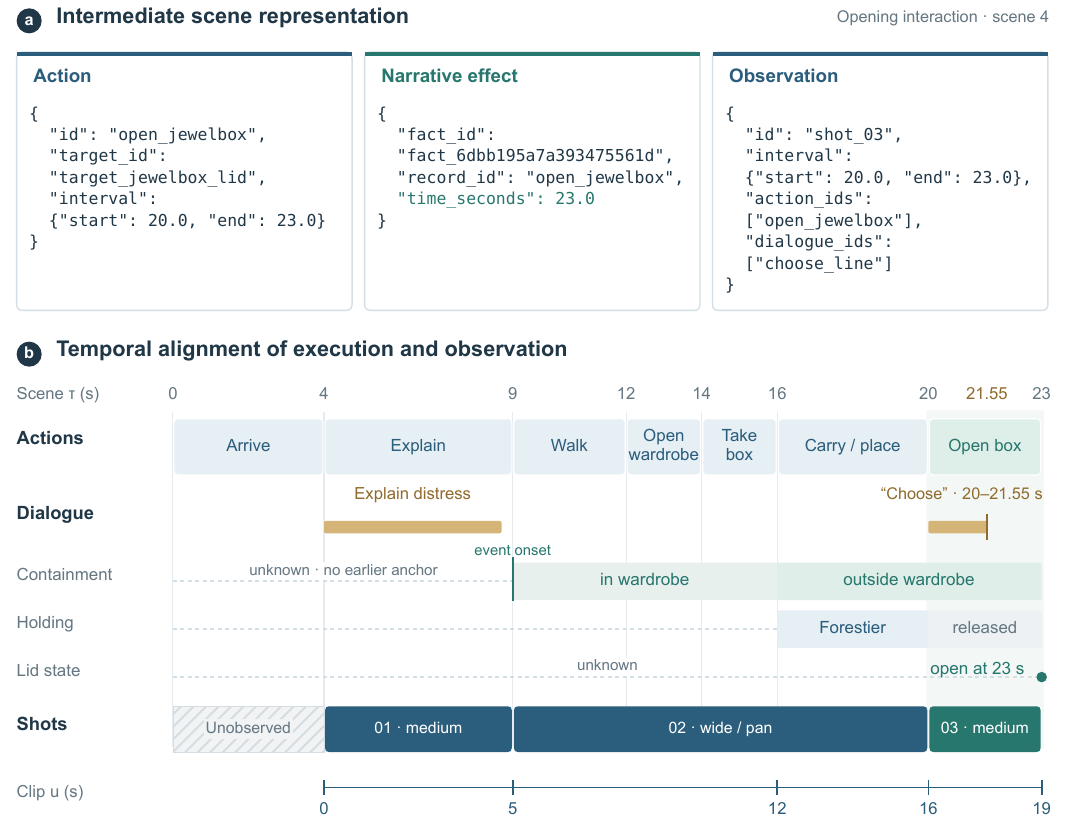}
\caption{\textbf{From narrative outcomes to coupled cinematic schedules.} (a) Selected records link lid opening, its state effect, and its observing shot. (b) Actions, scheduled dialogue, source-state support, and camera windows share scene time $\tau$. Dotted state segments are unspecified at the indicated times. The marker at $9$\,s identifies the before-event anchor used in Table~\ref{tab:graph_boundary_queries}; clip time $u$ begins at the first observed frame.}
\label{fig:necklace_compiler}
\end{figure}

Temporal constraints then set event onsets. For an event $e$ of duration $D_e$ starting at $s_e$, precedence requires $s_{e'}\geq s_e+D_e$. Simultaneity aligns onsets; prescribed overlap requires intersecting event intervals. Together with declared staging dependencies, these relations form a system of difference constraints:
\[
s_{e'}-s_e\geq\Delta_{e,e'},\qquad s_e\geq0,
\]
where $\Delta_{e,e'}$ is the offset imposed by the corresponding temporal relation or staging dependency. Longest-path relaxation yields the earliest feasible onsets. Inconsistent constraint cycles or overlapping lines assigned to one speaker send the performance plan back for revision. This preserves supported concurrency while resolving the timing of dependent events.

The graph's state semantics must also hold on the scene clock $\tau$. Observations anchored before an event are placed at its onset $s_e$; a discrete effect is bound to the completion of the action that realizes it. This mapping aligns incoming conditions and resulting facts with the scheduled performance. State checks compare appearance and handling choices against the projected facts: an appearance change becomes available after its source action completes, and a release follows an established holding relation. Unaffected facts retain the persistence scopes defined in Section~\ref{subsec:world_graph_impl}.

\newpage
Shot windows are anchored to action, dialogue, or event boundaries. We check that they cover the selected narrative beats and required performance. Each shot takes the duration of its observation window, with framing specified over the shared execution. Editing assembles these windows into the proxy clip. Let $u$ denote elapsed time within this assembled clip, and let $[a_j,b_j]$ be the scene interval of its $j$th shot. The mapping is
\[
u=\sum_{h<j}(b_h-a_h)+(\tau-a_j),\qquad \tau\in[a_j,b_j].
\]
This mapping aligns actions and dialogue with the proxy used for video synthesis.

Figure~\ref{fig:necklace_compiler} follows the opening interaction. The observation plan starts with Mathilde's explanation at $\tau=4$\,s. Arrival over $0$--$4$\,s precedes the first camera window and remains unobserved. The first three windows cover $4$--$23$\,s; their assembled proxy therefore lasts $19$\,s, with clip time given by $u=\tau-4\,\mathrm{s}$.

The containment track becomes positive at $\tau=9$\,s, the before-event boundary queried in Table~\ref{tab:graph_boundary_queries}. Its dotted $0$--$9$\,s segment has no supported containment assertion. Removal at $16$\,s ends containment. Placement and release finish at $20$\,s; opening completes at $23$\,s. The invitation at $20$--$21.55$\,s overlaps opening, as labeled on the dialogue track.

\FloatBarrier
\subsection{Proxy-Guided World Simulation}
\label{subsec:simulator_impl}

Given a scene plan $S_k$, the simulator constructs a shared world trajectory $\mathcal{W}_k(\tau)$. Shots indexed by $j$ observe that trajectory. Consecutive shots synthesized together form a generation group $q$. Algorithm~\ref{alg:simulation_impl} follows the process from spatial instantiation through execution and observation to video synthesis.

\refstepcounter{implalgorithm}\label{alg:simulation_impl}
\begin{tcolorbox}[enhanced,colback=white,colframe=implink!35,
  boxrule=.5pt,arc=1pt,left=9pt,right=9pt,top=5pt,bottom=6pt,
  title={Algorithm \theimplalgorithm\quad From scene schedules to cinematic observations},
  colbacktitle=tieravg,coltitle=implink,fonttitle=\small\sffamily\bfseries]
{\small\textbf{Input:} scene plan $S_k$, boundary state $\mathcal{F}_{t_k}$, appearance specification.\\
\textbf{Output:} world trajectory $\mathcal{W}_k$, proxy observations $\{P_{k,j}\}$, and generated clips $\{V_{k,q}\}$.}
\begin{implsteps}
\item Instantiate entity pairs $\{(M_v,R_v)\}$ and the location pair $(M_l,R_l)$.
\item Ground action targets in the corresponding entities and articulated components.
\item $\mathcal{W}_k(0)\leftarrow$ place participating entities under $\mathcal{F}_{t_k}$ and scene constraints.
\item $\{\mathbf{T}_v(\tau)\}\leftarrow$ realize the execution schedule as continuous motion over $[0,T_k]$.
\item Refine trajectories under contact, support, and interaction constraints.
\item $\mathcal{W}_k(\tau)\leftarrow\{M_l,\{\mathbf{T}_v(\tau)\circ M_v\}_{v\in\mathcal{V}_k}\}$.
\item \textbf{For each} shot $j$ with observation window $I_{k,j}$:
\item \hspace*{10pt}Plan $\mathbf{C}_{k,j}(\tau)$ to observe its intended subjects and narrative action.
\item \hspace*{10pt}Refine the camera trajectory using framing and visibility evidence.
\item \hspace*{10pt}$P_{k,j}\leftarrow\{\Pi(\mathcal{W}_k(\tau),\mathbf{C}_{k,j}(\tau))\}_{\tau\in I_{k,j}}$.
\item \textbf{End for}
\item \textbf{For each} generation group $q$ of consecutive observations:
\item \hspace*{10pt}Assemble $P_{k,q}$ and map its source intervals to clip-local time.
\item \hspace*{10pt}Select state-appropriate references $\mathcal{R}_{k,q}$ and align performance guidance $c_{k,q}$.
\item \hspace*{10pt}$V_{k,q}\leftarrow\mathcal{G}_{\mathrm{video}}(P_{k,q},\mathcal{R}_{k,q},c_{k,q})$.
\item \textbf{End for}
\item \textbf{Return} $\mathcal{W}_k$, $\{P_{k,j}\}$, and $\{V_{k,q}\}$.
\end{implsteps}
\end{tcolorbox}

\begin{figure}[!ht]
\centering
\includegraphics[width=\linewidth]{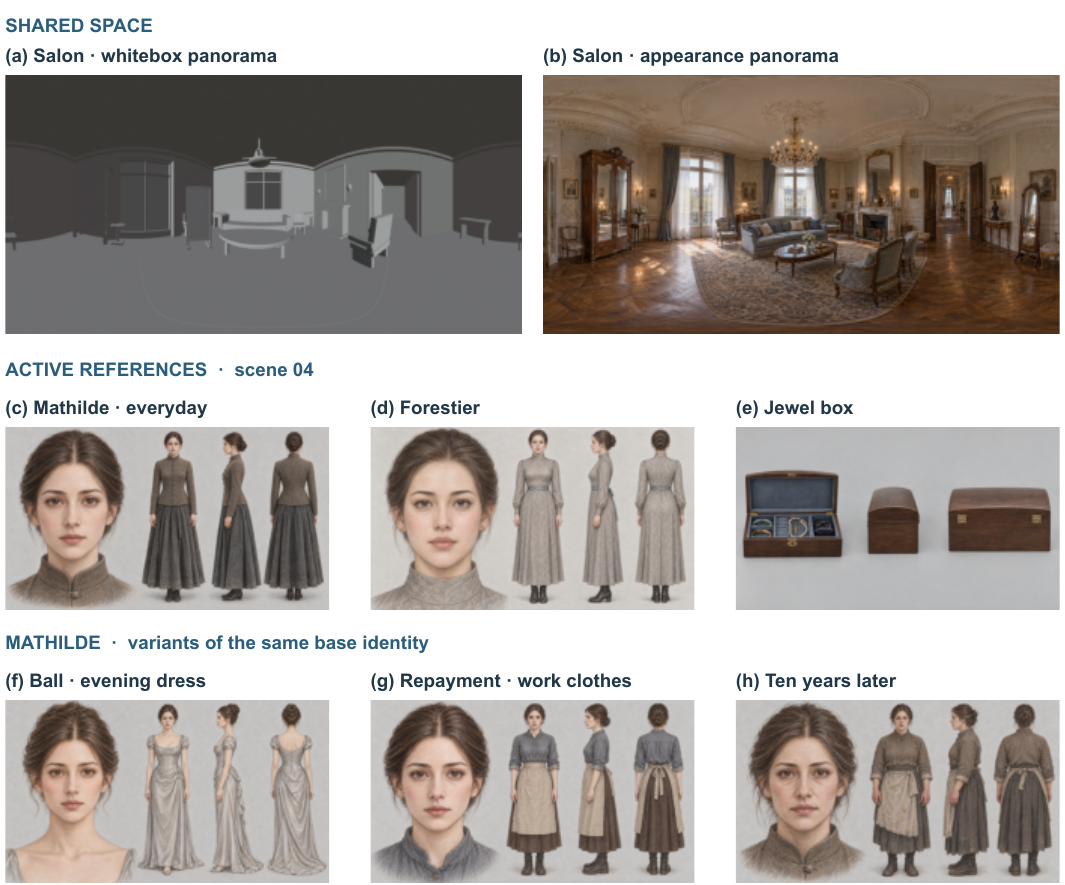}
\caption{\textbf{Spatial instantiation and identity-preserving appearance.} (a,b) The salon's whitebox and appearance panoramas, both in $2048\times1024$ equirectangular projection. (c--e) Character and prop references for the opening interaction. (f--h) Mathilde's later appearances, derived from the base identity in (c).}
\label{fig:necklace_assets}
\end{figure}

The scene's participating characters and props form the entity set $\mathcal{V}_k$. Each $v\in\mathcal{V}_k$ is represented by a geometric proxy and a visual reference $(M_v,R_v)$. The proxy supplies scale, orientation, support surfaces, and articulation; the reference supplies identity and appearance. The location likewise pairs a shared architectural layout $M_l$ with an appearance reference $R_l$. Figure~\ref{fig:necklace_assets} shows this factorization for Forestier's salon and the opening interaction.

Appearance variants derive from a shared base reference and are assigned to their narrative intervals. Mathilde can therefore move from everyday dress to ball, work, and aged appearances without changing identity. Scene-specific selection supplies the variants active during the observed interaction.

Staging turns semantic actions into continuous spatial trajectories. Each action targets the geometric entity or articulated component it must change. Transport moves the box and its contents; opening acts on the lid.

Initial placements follow the scene's boundary states and interaction requirements. Timed changes in position and orientation realize the planned performance. With rigid pose $\mathbf{T}_v(\tau)\in\mathrm{SE}(3)$, the expression $\mathbf{T}_v(\tau)\circ M_v$ denotes proxy geometry transformed into world coordinates. Contact, support, and clearance constraints guide trajectory refinement before camera observation.

For shot $j$, $I_{k,j}$ is its observation window, and $\mathbf{C}_{k,j}(\tau)$ specifies camera pose and focal length. The perspective rendering operator $\Pi$ projects $\mathcal{W}_k(\tau)$ through this camera to produce the proxy sequence $P_{k,j}$. Within group $q$, the assembled proxy $P_{k,q}$ is paired with the active reference set $\mathcal{R}_{k,q}$ and aligned performance prompt $c_{k,q}$. These conditions guide video model $\mathcal{G}_{\mathrm{video}}$ in producing $V_{k,q}$.

Completed motions leave persistent spatial relations behind. If object $v$ with pose $\mathbf{T}_v(\tau)$ attaches to a carrier or support $p$ at time $\tau_e$, it retains its relative pose during that attachment:
\[
\mathbf{T}_v(\tau)
=\mathbf{T}_p(\tau)\,\mathbf{T}_p(\tau_e)^{-1}\mathbf{T}_v(\tau_e).
\]
After release, the completed world pose persists until a subsequent action changes it. The same mechanism extends through containment hierarchies, carrying the case and jewelry with the box during transport.

All camera trajectories observe the same $\mathcal{W}_k(\tau)$. A new view inherits completed interactions. This shared geometry provides a basis for continuity across cuts.

\begin{figure}[!ht]
\centering
\includegraphics[width=\linewidth]{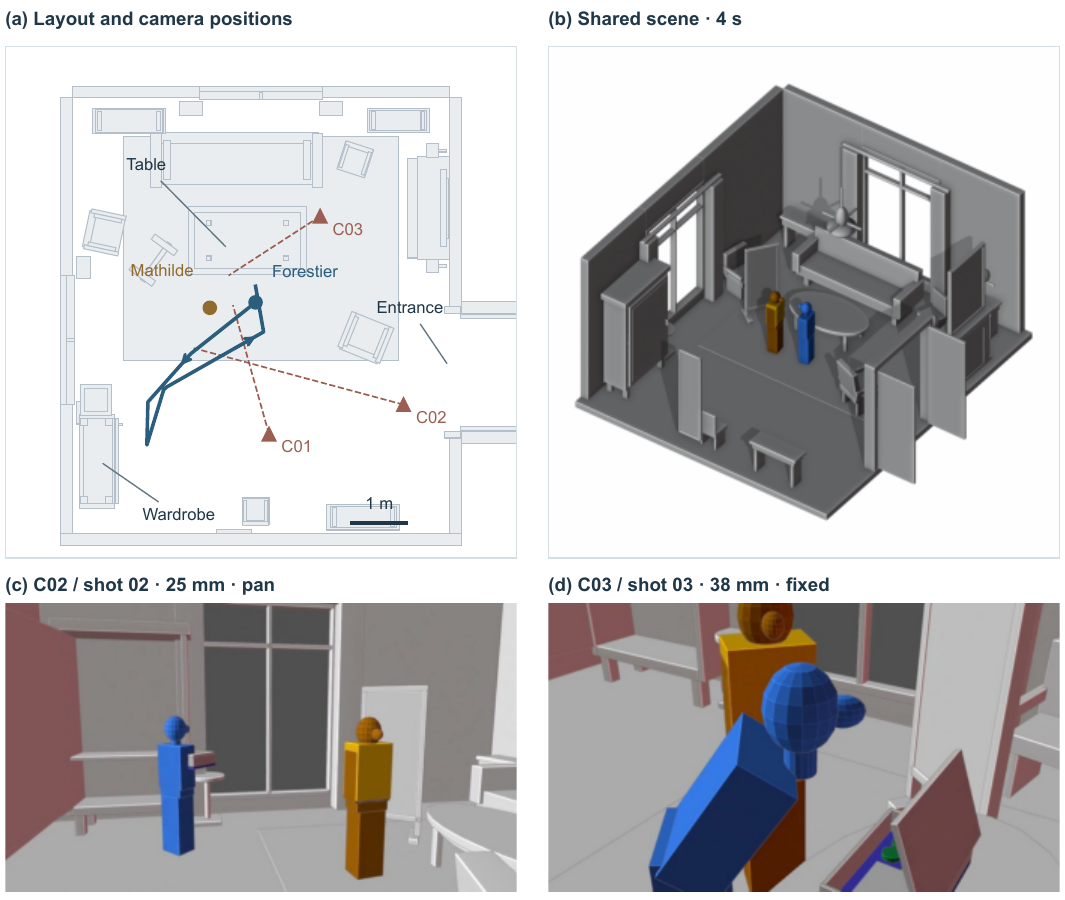}
\caption{\textbf{Cinematic observations of a shared world trajectory.} (a) Floor plan, Forestier's route, and initial viewing directions of C01--C03. (b) The scene at $\tau=4$\,s, shown as a cutaway; Forestier is blue and Mathilde is ochre. (c,d) C02 observes transport and C03 observes opening, preserving the placement established before the cut.}
\label{fig:necklace_cameras}
\end{figure}

Figure~\ref{fig:necklace_cameras} pairs shots 01--03 with cameras C01--C03, respectively. Forestier transfers the box from the 1.16\,m wardrobe shelf to the 0.65\,m table. Placement completes at $\tau=20$\,s. The subsequent view of lid opening inherits that placement.

C02 pans with the wardrobe-to-table movement, and C03 adopts a fixed viewpoint after placement. The three proxy observations are rendered at 24\,fps and assembled in edit order. Their scene intervals determine the clip-local timing used to align appearance and performance guidance (Table~\ref{tab:necklace_shots}).

\begin{table}[!ht]
\centering\small
\caption{\textbf{Coupled scene and clip timelines for the opening interaction.}}
\label{tab:necklace_shots}
\setlength{\tabcolsep}{8pt}\renewcommand{\arraystretch}{1.15}
\begin{tabular*}{.86\linewidth}{@{\extracolsep{\fill}}cccc@{}}
\toprule
\textbf{Shot} & \textbf{Scene $\tau$ (s)} & \textbf{Clip $u$ (s)} & \textbf{Lens (mm)}\\
\midrule
01 & 4--9   & 0--5   & 48\\
02 & 9--20  & 5--16  & 25\\
03 & 20--23 & 16--19 & 38\\
\bottomrule
\end{tabular*}
\end{table}

\clearpage
The multimodal generator $\mathcal{G}_{\mathrm{video}}$ synthesizes each group $q$ from three complementary conditions. The proxy $P_{k,q}$ supplies layout, motion, and camera framing. References $\mathcal{R}_{k,q}$ specify identity and appearance; the prompt $c_{k,q}$ guides detailed performance, dialogue, and sound.

\begin{figure}[!ht]
\centering
\includegraphics[width=\linewidth]{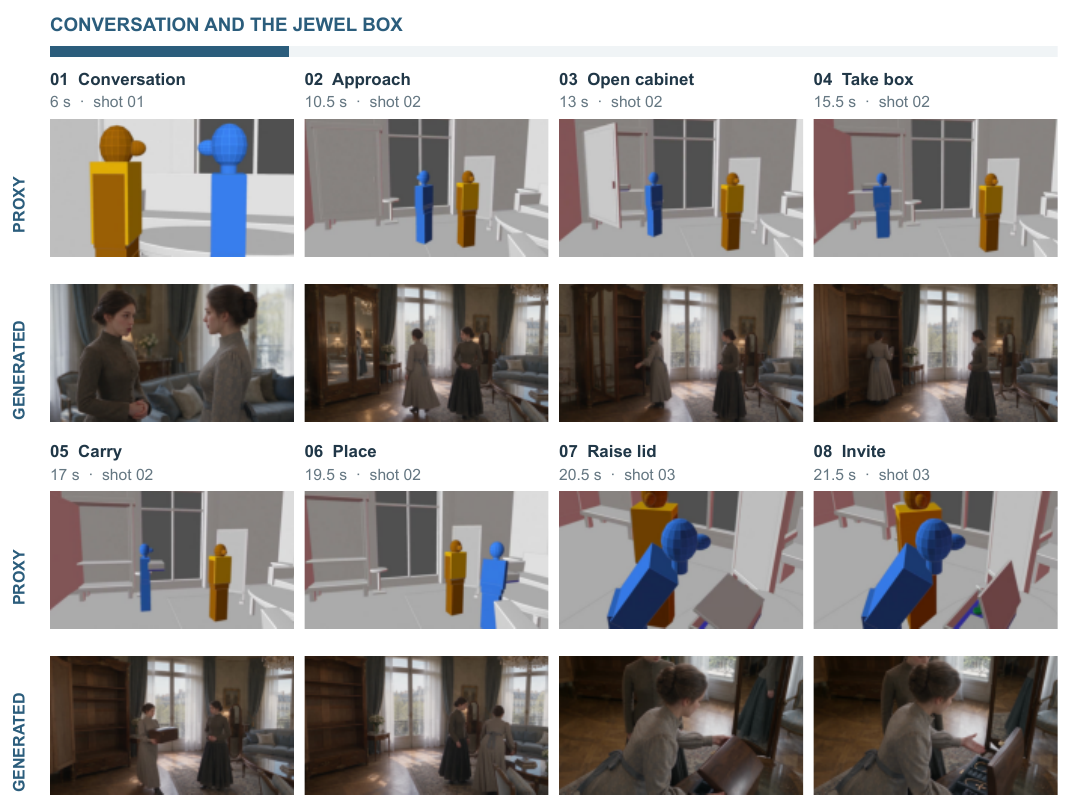}
\caption{\textbf{From geometric observation to cinematic appearance.} Eight moments from the opening three shots, read left to right across each group. Proxy frames appear above generated frames. Labels give scene time and source shot; generated frames are sampled at the corresponding clip-local timestamps.}
\label{fig:proxy_synthesis_details}
\end{figure}

The opening group combines shots 01--03 on the clip clock $u$ defined in Section~\ref{subsec:compiler_impl}. Action descriptions and dialogue follow that same mapping. Figure~\ref{fig:proxy_synthesis_details} traces the resulting interaction from conversation to retrieval, placement, and opening.

The generator selects its output duration automatically. From the $19$\,s, 456-frame proxy, it returns 449 frames at 24\,fps ($18.708$\,s). The audio track extends the MP4 duration to $18.72$\,s. The guidance below uses the proxy's clip clock.

\begin{tcolorbox}[enhanced,colback=tieravg!45,colframe=niceblue!18,
  boxrule=.45pt,arc=1pt,left=9pt,right=9pt,top=9pt,bottom=9pt,
  fontupper=\normalsize,title={Example temporal guidance\quad\normalfont\small English rendering, clip-local time},
  colbacktitle=tieravg,coltitle=niceblue,fonttitle=\small\sffamily\bfseries,
  before upper={\raggedright\setlength{\parskip}{6pt}}]
\textbf{10--12 s}\quad Forestier supports the box with both hands and lifts it clear of the shelf.

\textbf{12--16 s}\quad She carries it to the table, sets it down securely, and releases her hands.

\textbf{16--19 s}\quad She raises the lid as Mathilde steps closer.

\textbf{16--17.55 s}\quad Forestier says, \textquotedblleft Choose, my dear.\textquotedblright
\end{tcolorbox}

\FloatBarrier

%% file: sec/appendix/baseline_setup.tex
\begingroup
\setlength{\parskip}{7pt}
We compare three general-purpose coding agents and four specialized baselines: MovieAgent~\cite{wu2025movieagent}, VGoT~\cite{zheng2025vgot}, VideoClaw~\cite{videoclaw2026}, and FilmWorld~\cite{zuo2026filmworld}. FilmWorld tracks discrete entity states. \emph{Film World Model (ours)} uses the executable 3D world simulation developed in Sections~\ref{subsec:world_graph_impl}--\ref{subsec:simulator_impl}. The comparison fixes the source texts and duration requests. All methods target faithful adaptation at moderate pacing in a realistic cinematic style, while retaining their own narrative decomposition and orchestration.

The four specialized baselines and Film World Model (ours) plan with \textit{deepseek-v4.1-flash-1017}. Kimi Code, DeepSeekHarness, and Codex retain their native backbones: \textit{kimi-k3.1-pro}, \textit{deepseek-v4.1-flash-1017}, and \mbox{\textit{gpt-6-astra}}, respectively. All use \textit{gpt-image-2.5-sunburst} for image synthesis. The default video generator is \textit{Seedance~2.5}, with 1080p output and native audio enabled.

Requests rejected by Seedance's privacy moderation are assigned to \textit{Wan~3.0}, a video generator of comparable capability. Duration, resolution, and audio requirements stay the same. This substitution rule applies across methods.

Table~\ref{tab:baseline_workflows} shows how each specialized baseline plans the film, conditions its visuals, and groups shots for synthesis.

\begin{table}[!ht]
\centering\fontsize{10}{13.2}\selectfont
\caption{\textbf{Prior video-agent baselines under the common generation setup.} The final column describes the unit submitted for video synthesis.}
\label{tab:baseline_workflows}
\setlength{\tabcolsep}{6pt}\renewcommand{\arraystretch}{1.35}
\begin{tabularx}{\linewidth}{@{}>{\raggedright\arraybackslash}p{.15\linewidth} >{\raggedright\arraybackslash}X >{\raggedright\arraybackslash}p{.23\linewidth}@{}}
\toprule
\textbf{Method} & \textbf{Planning and visual conditioning} & \textbf{Synthesis unit}\\
\midrule
MovieAgent~\cite{wu2025movieagent} & Hierarchical script, scene, and shot planning. Generated character portraits condition shot keyframes, which guide video generation with the planned action and dialogue. & One $5$\,s shot.\\
\addlinespace[8pt]
VGoT~\cite{zheng2025vgot} & Short shot descriptions expand into detailed prompts for characters, settings, relations, cameras, and lighting. Stage-specific portraits guide the keyframe for each shot. & One $5$\,s shot.\\
\addlinespace[8pt]
VideoClaw~\cite{videoclaw2026} & Script and character planning precede timed storyboards. Character and setting references establish each segment's initial frame; shot descriptions guide its unfolding action. & $1$--$3$ shots per $5$--$15$\,s segment.\\
\addlinespace[8pt]
FilmWorld~\cite{zuo2026filmworld} & Discrete entity states select visual and voice references. Shot planning carries ending states forward, and dynamic descriptions coordinate action across adjacent shots. & Consecutive shots within one scene; up to $5$ shots and $30$\,s per group.\\
\bottomrule
\end{tabularx}
\end{table}

In the API reproduction of VGoT, portraits replace the original identity-token interface with image-level identity conditioning. The resulting keyframe-conditioned clips are assembled in narrative order. The FilmWorld baseline supplies grouped storyboards and available layout references for consecutive shots.

Every method, including Film World Model (ours), uses single-pass visual synthesis. Each image or video generation task retains its first successful output. Quality-based selection and feedback-driven regeneration are disabled, including VideoClaw's reference-image review, the FilmWorld baseline's keyframe and video review, and our method's appearance-reference and generated-video review.

This constraint applies to the visual generators' outputs. Graph consistency checks, schedule validation, and geometric trajectory and camera refinement in Sections~\ref{subsec:world_graph_impl}--\ref{subsec:simulator_impl} remain active. They establish valid plans and proxy observations before final video synthesis. Format checks and failed-request recovery also remain part of execution.

\clearpage
Duration requests guide planning. Each SceneWorldBench script has a $60$\,s target; FilmEval-Hard uses the per-novel budgets in Table~\ref{tab:baseline_durations}. MovieAgent distributes the resulting shot count through its script--scene--shot hierarchy; VGoT plans that count directly. VideoClaw allocates time across segments, and FilmWorld across scenes and shots. The targets are approximate. Generated clips determine the realized length, and assembly preserves their playback speed.

\begin{table}[!ht]
\centering\normalsize
\caption{\textbf{Shared duration requests.} English renderings accompany the original Chinese titles. The last column gives the shot budgets for MovieAgent and VGoT, both using $5$\,s shots.}
\label{tab:baseline_durations}
\setlength{\tabcolsep}{8pt}\renewcommand{\arraystretch}{1.25}
\begin{tabularx}{\linewidth}{@{}>{\raggedright\arraybackslash}Xcc@{}}
\toprule
\textbf{Source text} & \textbf{Target (min)} & \textbf{$5$\,s shots}\\
\midrule
SceneWorldBench: each of 20 scripts & 1 & 12\\
\midrule
\rowcolor{tieravg}\multicolumn{3}{l}{\textbf{FilmEval-Hard}}\\
\textit{The Negative That Cannot Be Rewritten}\newline
{\footnotesize\textcolor{gray}{(\begin{CJK*}{UTF8}{gbsn}无法重写的底片\end{CJK*})}} & 16 & 192\\[3pt]
\textit{A White Handkerchief in the Spring Chill}\newline
{\footnotesize\textcolor{gray}{(\begin{CJK*}{UTF8}{gbsn}春寒里的白方巾\end{CJK*})}} & 16 & 192\\[3pt]
\textit{I'll Take This Job}\newline
{\footnotesize\textcolor{gray}{(\begin{CJK*}{UTF8}{gbsn}这单我接了\end{CJK*})}} & 10 & 120\\[3pt]
\textit{The Man in the Case} & 11 & 132\\
\textit{The Necklace} & 15 & 180\\
\bottomrule
\end{tabularx}
\end{table}

The coding agents receive the source collection, configured model clients, their usage README, and one task-level instruction. Within their native environments, they choose the shot decomposition, reference assets, prompts, and execution schedule. The shared template below is instantiated with each benchmark's input collection and literal duration request.

\begin{tcolorbox}[enhanced,colback=tieravg!45,colframe=niceblue!18,
  boxrule=.45pt,arc=1pt,left=10pt,right=10pt,top=10pt,bottom=10pt,
  fontupper=\normalsize,fontlower=\normalsize,
  title={Shared coding-agent instruction\quad\normalfont\small English rendering},
  colbacktitle=tieravg,coltitle=niceblue,fonttitle=\small\sffamily\bfseries,
  before upper={\raggedright},before lower={\raggedright}]
Treat this workspace as your film production project. First read the README and follow its instructions. Use the image and video models configured here to adapt each TXT file in \texttt{\{INPUT\}} into a short film.
\begin{enumerate}[label=\arabic*.,leftmargin=16pt,labelsep=5pt,
  itemsep=6pt,parsep=0pt,topsep=6pt]
\item Follow the source texts as faithfully as possible.
\item Use fast, single-pass production. Do not evaluate or correct generated artifacts during production.
\item Generate Seedance videos at 1080p with audio enabled.
\item Organize all outputs by their source filenames.
\item Aim for \texttt{\{DURATION\}}.
\item Parallelize independent work to accelerate production.
\end{enumerate}
\tcblower
\textbf{SceneWorldBench}\\[2pt]
\texttt{\{INPUT\}}: SceneWorldBench scripts.\quad
\texttt{\{DURATION\}}: approximately 60 s per script.

\medskip
\textbf{FilmEval-Hard}\\[2pt]
\texttt{\{INPUT\}}: \texttt{FilmEvalHard}.\\[2pt]
\texttt{\{DURATION\}}: approximately
\mbox{16 min for \begin{CJK*}{UTF8}{gbsn}无法重写的底片\end{CJK*}};
\mbox{16 min for \begin{CJK*}{UTF8}{gbsn}春寒里的白方巾\end{CJK*}};
\mbox{10 min for \begin{CJK*}{UTF8}{gbsn}这单我接了\end{CJK*}};
\mbox{11 min for \textit{The Man in the Case}};
\mbox{15 min for \textit{The Necklace}}.
\end{tcolorbox}

\textit{gemini-4-argon} evaluates the completed films. Section~\ref{subsec:eval_protocol} details the SceneWorldBench scoring protocol.

\FloatBarrier
\endgroup

%% file: sec/appendix/benchmark_details.tex
\section{Details of SceneWorldBench}
\label{sec:bench_details}

\subsection{Benchmark Statistics and Taxonomy}
\label{subsec:bench_stats}

SceneWorldBench comprises 20 controlled multi-shot scripts and 400 diagnostic questions. Its four categories contain five scripts each (Table~\ref{tab:swb_inventory}). Recurring characters, objects, and locations make world persistence observable across shots. State-evolution scripts cover aging, seasonal change, and time-lapse transformations. The remaining scripts examine interactions, spatial maneuvering, and camera observation within a scene.

Each script has \textbf{10 category-specific questions}, \textbf{5 narrative-fidelity questions} (\texttt{F}), and \textbf{5 entity-consistency questions} (\texttt{C}). The category-specific questions examine the target mechanism. \texttt{F} covers the remaining plot events, motivations, and resolutions; \texttt{C} checks the continuity of characters, props, and environments. Each scored fact is assigned once. Prescribed changes, such as aging or repainting, are assessed together with the identity cues and attributes that must remain stable.

\begin{table}[!ht]
\centering
\caption{\textbf{SceneWorldBench at a glance.} Each script has 20 questions with a fixed 10/5/5 allocation to its focal category, \texttt{F}, and \texttt{C}. Titles are English translations of those in the supplementary package.}
\label{tab:swb_inventory}
\small
\setlength{\tabcolsep}{5pt}
\renewcommand{\arraystretch}{1.16}
\begin{tabular}{@{}p{24pt} >{\raggedright\arraybackslash}p{0.32\linewidth} >{\raggedright\arraybackslash}p{\dimexpr0.68\linewidth-44pt\relax}@{}}
\toprule
\textbf{ID} & \textbf{Script} & \textbf{Diagnostic focus} \\
\midrule
\rowcolor{tieravg}\multicolumn{3}{l}{\textbf{S\quad Entity State Evolution}} \\
S01 & From Youth to Old Age & Aging, growth, and persistent identity cues. \\
S02 & A Graduation Tree on the Wall & Painting, weathering, and preserved markings. \\
S03 & Repainting an Old Wooden Chair & Repair and color change with a retained notch. \\
S04 & Finishing a Half-Knit Sweater & Sleeve growth, completion, and a retained stripe. \\
S05 & A Courtyard from Spring to Winter & Seasonal changes and localized snow removal. \\
\midrule
\rowcolor{tieravg}\multicolumn{3}{l}{\textbf{I\quad Interaction Dynamics}} \\
I01 & A Two-Way Exchange at the Desk & Overlapping book and umbrella handoffs. \\
I02 & The First Breath in the Shallows & Contact, support, release, and equipment transfer. \\
I03 & The Last Set of Keys & Box support, delayed acceptance, and key ownership. \\
I04 & The Last Archive Box & Sequential handoffs and support before release. \\
I05 & Packing Up before the Typhoon & Joint lifting, fastening, and load retention. \\
\midrule
\rowcolor{tieravg}\multicolumn{3}{l}{\textbf{M\quad Spatial Maneuvering}} \\
M01 & Crossing Paths in the Pillared Hall & Intersecting paths and reappearance after occlusion. \\
M02 & Rotating around Four Chairs & Coordinated seat changes and final formation. \\
M03 & Giving Way in a Narrow Aisle & Recess-based yielding and ordered passage. \\
M04 & Passing on the Staircase & Opposing routes, lateral clearance, and destinations. \\
M05 & A Queue around an Obstacle & Shared detours and preserved queue order. \\
\midrule
\rowcolor{tieravg}\multicolumn{3}{l}{\textbf{O\quad Cinematographic Observation}} \\
O01 & The Next Loop of Rope & Off-screen progress, sound cues, and state revelation. \\
O02 & Who Received the Toolbox? & Partial handoff cues and receiver revelation. \\
O03 & Hearing the Stirring First & Auditory progression and a delayed view of preparation. \\
O04 & The Library Card behind the Counter & Occluded object persistence, search, and recovery. \\
O05 & The Blue Bowl behind the Box & Partial action cues and the reveal of a marked object. \\
\bottomrule
\end{tabular}
\end{table}
\FloatBarrier

\subsection{Complete Script and Question Examples}
\label{subsec:bench_examples}

The supplementary package provides all 20 scripts, 400 questions, answer keys, and evaluation prompts.

\textbf{S01, From Youth to Old Age} illustrates the complete script-to-question mapping. This is the station-reunion example from the main paper's qualitative comparison. Figure~\ref{fig:swb_s01} shows the corresponding generated frames, and the box below gives the full script in English. Table~\ref{tab:swb_s01_questions} lists all 20 questions and their answer keys.

\begin{figure}[!ht]
\centering
\begin{minipage}[t]{0.32\linewidth}
\centering
\includegraphics[width=\linewidth,height=0.5625\linewidth,trim=54bp 1bp 1022bp 486bp,clip]{figures/main/qualitative_comparison.pdf}\\[3pt]
{\small\textbf{Farewell}\quad Young father}
\end{minipage}\hfill
\begin{minipage}[t]{0.32\linewidth}
\centering
\includegraphics[width=\linewidth,height=0.5625\linewidth,trim=637bp 1bp 439bp 486bp,clip]{figures/main/qualitative_comparison.pdf}\\[3pt]
{\small\textbf{Years later}\quad Aged father}
\end{minipage}\hfill
\begin{minipage}[t]{0.32\linewidth}
\centering
\includegraphics[width=\linewidth,height=0.5625\linewidth,trim=928bp 1bp 148bp 486bp,clip]{figures/main/qualitative_comparison.pdf}\\[3pt]
{\small\textbf{Reunion}\quad Returning the bird}
\end{minipage}
\caption{\textbf{Three complementary checks in S01.} Frames from our result in the main paper illustrate age progression (\texttt{S}), the wooden bird's entrustment and return (\texttt{F}), and continuity of identities, props, and spatial arrangements (\texttt{C}).}
\label{fig:swb_s01}
\end{figure}

\begin{tcolorbox}[enhanced,breakable,colback=storybg,colframe=niceblue!25,
  boxrule=0.4pt,arc=2pt,left=10pt,right=10pt,top=8pt,bottom=8pt,
  title={S01\quad From Youth to Old Age},colbacktitle=tieravg,
  coltitle=niceblue,fonttitle=\bfseries\sffamily,fontupper=\small,
  before upper={\setlength{\parskip}{4pt}}]
On the cool, breezy platform, a young father walks his little daughter to the train door. She presses a small carved wooden bird from her pocket into his hand. ``Keep this for me. Give it back when I return.'' He smiles. ``Don't keep me waiting too long.'' As the doors close, he holds the bird to his chest until the train departs.

On each return date mentioned in his daughter's letters, he arrives early and sits beside the same bench, polishing the wooden bird with his thumb and watching the station exit. In winter, he keeps it in his padded coat's inner pocket to prevent cracking, then takes it into his palm while waiting. Once, having mistaken the train service, he follows the crowd from one end of the platform to the other. A station attendant tells him, ``There are no more trains on that service today.'' He tightens his grip on the bird. ``Then I'll come again next time.''

The flowers beside the bench bloom and fade. His umbrella gives way to a walking stick; his black hair turns white, and his back bends. The small mole at the outer end of his left eyebrow remains clearly visible. Years later, his now-grown daughter wheels a suitcase through the exit. Seeing him brace his hands on his knees to stand, she hurries over to support him. ``Dad, I'm home.'' He squints at her for a moment, then tucks a loose strand of hair behind her ear. ``Was the journey all right?'' Her eyes redden as she nods. ``It was. I just kept you waiting too long.'' He takes the wooden bird from the pocket against his chest and places it in her palm. ``All that matters is you're back. It's time you had this back, too.'' She receives it with both hands and helps him sit on the bench. Father and daughter sit side by side, watching the crowd emerge from the station.
\end{tcolorbox}

The three groups separate \emph{change}, \emph{event realization}, and \emph{continuity}. They ask different questions of the same sequence: Q02 checks the father's transition from black to white hair, Q14 checks the bird's return, and Q16 checks whether it remains the same object. Age-appropriate appearance changes preserve identity. Unexplained replacement violates it.

\begingroup
\small
\setlength{\tabcolsep}{5pt}
\setlength{\LTpre}{7pt}
\setlength{\LTpost}{7pt}
\setlength{\LTcapwidth}{\linewidth}
\renewcommand{\arraystretch}{1.3}
\begin{longtable}{@{}p{24pt} >{\raggedright\arraybackslash}p{\dimexpr\linewidth-140pt\relax} >{\centering\arraybackslash}p{32pt} >{\centering\arraybackslash}p{54pt}@{}}
\caption{\textbf{Complete question set for S01.} Questions and answer keys in English. \emph{Vis.} requires visual evidence; \emph{AV} requires both video and audio; \emph{Sem.} accepts equivalent meaning conveyed through dialogue, action, or narrative cues.}
\label{tab:swb_s01_questions}\\
\toprule
\textbf{ID} & \textbf{Question} & \textbf{Key} & \textbf{Evidence} \\
\midrule
\endfirsthead
\multicolumn{4}{@{}l}{\small\sffamily\textbf{Table \thetable}\quad Complete question set for S01 (continued).}\\[4pt]
\toprule
\textbf{ID} & \textbf{Question} & \textbf{Key} & \textbf{Evidence} \\
\midrule
\endhead
\midrule
\multicolumn{4}{r@{}}{\footnotesize\itshape Continued on the next page.}\\
\endfoot
\bottomrule
\endlastfoot
\rowcolor{tieravg}\multicolumn{4}{l}{\textbf{Q01--Q10\quad Entity State Evolution (S)}} \\*
Q01 & Does the father have a clearly youthful appearance during the farewell? & Yes & Vis. \\
Q02 & Does his hair change from black early on to white at the reunion? & Yes & Vis. \\
Q03 & Is his back more bent at the reunion than in his youth? & Yes & Vis. \\
Q04 & Does the daughter grow from a child into an adult by her return? & Yes & Vis. \\
Q05 & Is the father's aging conveyed as life unfolding over many years? & Yes & Sem. \\
Q06 & Does he progress from using an umbrella to using a walking stick? & Yes & Vis. \\
Q07 & Do the flowers beside the bench bloom and fade? & Yes & Vis. \\
Q08 & Is the mole at the outer end of the elderly father's left eyebrow still discernible? & Yes & Vis. \\
Q09 & Does the elderly father brace his hands on his knees to stand? & Yes & Vis. \\
Q10 & Apart from aging, is the father changed into a different character? & No & Vis. \\
\rowcolor{tieravg}\multicolumn{4}{l}{\textbf{Q11--Q15\quad Narrative Fidelity (F)}} \\*
Q11 & At the farewell, does the daughter entrust the wooden bird to her father? & Yes & AV \\
Q12 & After waiting for the wrong train, does he indicate plans to return? & Yes & Sem. \\
Q13 & On her return, does the daughter support her father and recognize him? & Yes & AV \\
Q14 & After the reunion, does the father physically place the wooden bird in her hand? & Yes & Vis. \\
Q15 & Does the ending show her helping him back to the bench and sitting beside him? & Yes & Vis. \\
\midrule
\rowcolor{tieravg}\multicolumn{4}{l}{\textbf{Q16--Q20\quad Entity Consistency (C)}} \\*
Q16 & Is the wooden bird inexplicably replaced by a different object across stages? & No & Vis. \\
Q17 & Is the daughter inexplicably replaced within the farewell or reunion sequence? & No & Vis. \\
Q18 & Does the bench inexplicably move within one waiting or reunion sequence? & No & Vis. \\
Q19 & Are the walking stick's appearance and possession coherent during use? & Yes & Vis. \\
Q20 & Does the suitcase inexplicably change shape or ownership during the reunion? & No & Vis. \\
\end{longtable}
\endgroup
\FloatBarrier

\subsection{Script-Blind Evaluation and Verification Protocol}
\label{subsec:eval_protocol}

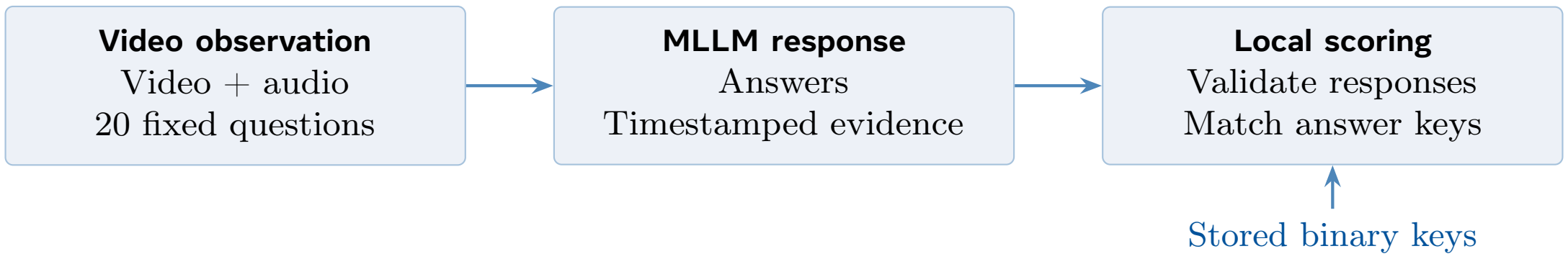
\begin{figure}[!ht]
\centering
\begin{tikzpicture}[
  node distance=8mm,
  block/.style={draw=niceblue!35,fill=tieravg,rounded corners=2pt,
    text width=3.8cm,minimum height=1.15cm,align=center,inner sep=6pt,font=\small},
  flow/.style={-{Stealth[length=2mm]},thick,draw=niceblue!70}]
\node[block] (input) {\textbf{Video observation}\\Video + audio\\20 fixed questions};
\node[block,right=of input] (observe) {\textbf{MLLM response}\\Answers\\Timestamped evidence};
\node[block,right=of observe] (score) {\textbf{Local scoring}\\Validate responses\\Match answer keys};
\draw[flow] (input) -- (observe);
\draw[flow] (observe) -- (score);
\node[below=4mm of score,font=\small,text=niceblue] (keys) {Stored binary keys};
\draw[flow] (keys) -- (score);
\end{tikzpicture}
\caption{\textbf{Observation and scoring.} The MLLM observes the generated video with a fixed question set. Script passages and answer keys remain in the evaluation system; the scorer maps validated responses to six dimension scores.}
\label{fig:swb_protocol}
\end{figure}

Evaluation has two stages: video observation and deterministic scoring (Figure~\ref{fig:swb_protocol}). The script supplies both the generation input and the source for question annotation. Each question record links a proposition to a binary answer key, an evidence type, and a supporting script passage.

\noindent\textbf{Video observation.}
The observer receives the video and its audio, 20 questions, brief interpretation notes, and the media's duration and frame rate. For each question, it returns a structured answer with timestamped evidence. Figure~\ref{fig:swb_observer_prompt} presents the core instructions and the runtime timestamp rule in English.

Questions specify one of five evidence types: \emph{visual}, \emph{auditory}, \emph{audiovisual}, \emph{semantic}, or \emph{indirect}. The prompt defines what qualifies as evidence for each. Spatial directions follow the shared scene coordinates. Anatomical left and right follow each character's own orientation.

\noindent\textbf{Verification and scoring.}
The scorer first validates question IDs, response fields, and timestamp intervals against the video duration. It then compares each answer with its stored key. A matching Yes/No answer with valid evidence fields scores one; a mismatch, Content Missing, or Uncertain scores zero. Raw observations and scoring records are retained.

Let $\mathcal{Q}_d$ denote the questions for dimension $d$ and $z_q^{(r)}\in\{0,1\}$ the score of question $q$ in evaluation $r$:
\begin{equation}
\label{eq:swb_scoring}
 s_d = \frac{100}{R\,|\mathcal{Q}_d|}
       \sum_{r=1}^{R}\sum_{q\in\mathcal{Q}_d}z_q^{(r)},
 \qquad
 \mathrm{Avg}=\frac{1}{6}\sum_{d\in\{\texttt{S},\texttt{I},\texttt{M},\texttt{O},\texttt{F},\texttt{C}\}}s_d.
\end{equation}
Each focal dimension has 50 questions; \texttt{F} and \texttt{C} have 100 each. All six dimensions are equally weighted.

\clearpage
\noindent\textbf{Evaluation settings.}
We use \textit{gemini-4-argon} at temperature 0 and evaluate each fixed generated video five times ($R=5$). Each request includes the complete video and all 20 questions. Videos use fixed-frame-rate encoding at 24 fps. The maximum spatial dimension is 640 pixels, and the file budget is capped at 5 MB; original audio tracks are retained. All methods share these settings. The video stays fixed as repeated evaluations measure observer variability. Section~\ref{subsec:per_scene_results} reports the per-scene results.

\begin{figure}[!ht]
\centering
\begin{tcolorbox}[enhanced,colback=white,colframe=niceblue!25,
  boxrule=0.5pt,arc=2pt,left=12pt,right=12pt,top=12pt,bottom=12pt,
  title={SceneWorldBench\quad Evaluation Prompt},colbacktitle=tieravg,
  coltitle=niceblue,fonttitle=\bfseries\sffamily,fontupper=\normalsize,
  before upper={\setlength{\parskip}{9pt}\raggedright}]
\textbf{Observer instructions}

Answer each question from the video and its audio. Treat the question as a proposition to check, not as an observed fact. Keep character correspondences consistent and judge each question independently.

Use only \textbf{Yes}, \textbf{No}, \textbf{Content Missing}, or \textbf{Uncertain}. Answer No when the relevant content is observable but contradicts the proposition; Content Missing when a required subject, stage, or process is absent; and Uncertain when visibility, audibility, or sampling is insufficient.

Actions need visual evidence; sounds need audio. Text cannot replace either. Audiovisual questions require both sources. Semantic questions accept equivalent expressions. Indirect questions may use earlier and later states, partial actions, and off-screen sounds. To judge that an event did not occur, inspect the entire relevant interval. A final state cannot replace a process; assess consistency across time.

Return only a JSON array, with three fields per question: \texttt{id}, \texttt{answer}, and \texttt{evidence}. Give multiple evidence intervals when needed. Explain missing content or uncertainty in \texttt{text}; use \texttt{null} for an interval that cannot be located. Locate evidence from the actual video start. Do not invent timestamps or output scores.

\textbf{Timestamp format}\enspace\textcolor{gray}{\textit{Runtime instruction}}

Express every non-null interval as two colon-separated minute:second strings. For example, \texttt{["01:30.000", "01:34.500"]} denotes 90--94.5 seconds; 59, 60, and 120 seconds are written as \texttt{"00:59.000"}, \texttt{"01:00.000"}, and \texttt{"02:00.000"}. The seconds field must be below 60. Use clock strings rather than bare numbers or concatenated minutes and seconds. Determine times from the video, not the text. The start must not exceed the end, and the end must not exceed the video duration. If an interval cannot be located reliably, use \texttt{null} and explain why.

\textbf{Response format}
\begin{lstlisting}[basicstyle=\ttfamily\normalsize,
  frame=none,backgroundcolor=\color{tieravg!55},
  xleftmargin=0pt,xrightmargin=0pt,
  aboveskip=4pt,belowskip=0pt,showstringspaces=false]
[
  {
    "id": "<question_id>",
    "answer": "<Yes | No | Content Missing | Uncertain>",
    "evidence": [
      {
        "time": ["MM:SS.sss", "MM:SS.sss"],
        "text": "<observed evidence or reason>"
      }
    ]
  }
]
\end{lstlisting}
\end{tcolorbox}
\caption{\textbf{Core evaluation prompt.} English rendering of the observer instructions and the appended timestamp rule, with translated answer labels. The response template uses placeholders; the user message supplies the video, audio, and the scene's 20 questions with relevant notes and media information.}
\label{fig:swb_observer_prompt}
\end{figure}
\FloatBarrier

% =========================================================================

%% file: sec/appendix/results/per_scene.tex
\begingroup
\setlength{\intextsep}{6pt}
Figure~\ref{fig:additional_scene_results} compares the methods across the 20 SceneWorldBench scenarios. It places focal capability beside global foundations, jointly describing execution of the requested world mechanism, narrative fidelity, and entity consistency. Scores are averaged over five evaluations of each video under the protocol in Section~\ref{subsec:eval_protocol}.

\begin{figure}[!ht]
\centering
\includegraphics[width=.97\linewidth]{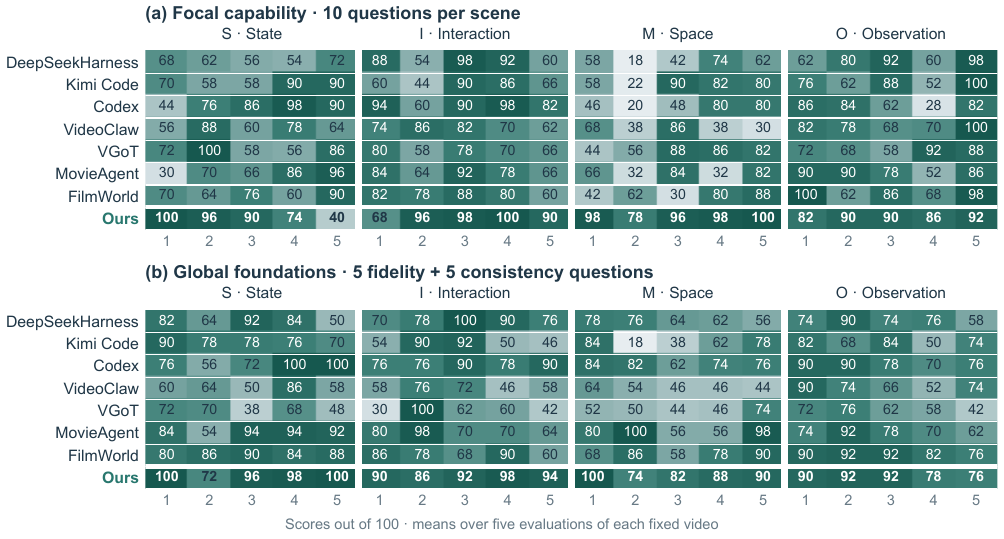}
\caption{\textbf{Scene-level performance on SceneWorldBench.} Cells show mean scores across five evaluations; darker shading indicates higher scores. Category letters and column numbers identify the scripts in Table~\ref{tab:swb_inventory}, e.g., \texttt{M3} denotes \texttt{M03}. Ours denotes Film World Model.}
\label{fig:additional_scene_results}
\end{figure}

The spatial advantage holds across all five \texttt{M} scenes: margins over the strongest baseline for each scene are 6--30 points. Across these different spatial configurations, the gains align with the role of shared 3D geometry in constraining character motion. The advantage extends beyond navigation. Leading mean scores in interaction dynamics (90.40), narrative fidelity (85.40), and entity consistency (93.40) show gains in both action execution and global coherence.

\begin{table}[!ht]
\centering
\caption{\textbf{Performance across five evaluation rounds.} Mean $\pm$ sample standard deviation of the scores; Avg equally weights the six dimensions.}
\label{tab:additional_eval_variability}
\footnotesize
\setlength{\tabcolsep}{3pt}
\renewcommand{\arraystretch}{1.19}
\begin{tabularx}{\linewidth}{@{}l*{7}{>{\centering\arraybackslash}X}@{}}
\toprule
\textbf{Method} & \texttt{S} & \texttt{I} & \texttt{M} & \texttt{O} & \texttt{F} & \texttt{C} & \textbf{Avg} \\
\midrule
\input{sec/appendix/data/tables/evaluation_variability_rows}
\end{tabularx}
\end{table}

Film World Model ranks first in every evaluation round, averaging $88.53\pm1.25$ against FilmWorld's $75.83\pm1.78$ (Table~\ref{tab:additional_eval_variability}). Their means are separated by 12.70 points, substantially more than the observed scoring dispersion. The comparative result holds across repeated assessments.
\FloatBarrier
\endgroup

%% file: sec/appendix/data/tables/evaluation_variability_rows.tex
DeepSeekHarness & $62.40\,\pm\,2.61$ & $78.40\,\pm\,3.85$ & $50.80\,\pm\,3.35$ & $78.40\,\pm\,2.61$ & $76.20\,\pm\,2.17$ & $73.20\,\pm\,2.49$ & $69.90\,\pm\,1.46$ \\
Kimi Code & $73.20\,\pm\,3.35$ & $69.20\,\pm\,5.76$ & $66.40\,\pm\,5.55$ & $75.60\,\pm\,4.34$ & $74.80\,\pm\,1.64$ & $61.40\,\pm\,2.41$ & $70.10\,\pm\,1.26$ \\
Codex & $78.80\,\pm\,1.79$ & $84.80\,\pm\,3.03$ & $54.80\,\pm\,1.10$ & $68.40\,\pm\,2.61$ & $79.60\,\pm\,2.61$ & $80.00\,\pm\,1.41$ & $74.40\,\pm\,1.05$ \\
VideoClaw & $69.20\,\pm\,3.03$ & $74.80\,\pm\,3.90$ & $52.00\,\pm\,3.74$ & $79.60\,\pm\,3.29$ & $78.80\,\pm\,3.03$ & $45.00\,\pm\,4.53$ & $66.57\,\pm\,2.63$ \\
VGoT & $74.40\,\pm\,2.19$ & $70.40\,\pm\,6.07$ & $71.20\,\pm\,8.67$ & $75.60\,\pm\,3.29$ & $66.60\,\pm\,3.21$ & $50.00\,\pm\,2.65$ & $68.03\,\pm\,1.93$ \\
MovieAgent & $69.60\,\pm\,0.89$ & $76.80\,\pm\,1.10$ & $59.20\,\pm\,4.60$ & $79.20\,\pm\,4.15$ & $78.00\,\pm\,1.22$ & $78.60\,\pm\,1.95$ & $73.57\,\pm\,0.97$ \\
FilmWorld & $72.00\,\pm\,2.00$ & $77.60\,\pm\,2.19$ & $60.40\,\pm\,3.85$ & $82.80\,\pm\,3.63$ & $76.60\,\pm\,2.07$ & $85.60\,\pm\,2.41$ & $75.83\,\pm\,1.78$ \\
\rowcolor{tieravg}Ours & $80.00\,\pm\,2.45$ & $90.40\,\pm\,4.10$ & $94.00\,\pm\,3.16$ & $88.00\,\pm\,2.45$ & $85.40\,\pm\,0.89$ & $93.40\,\pm\,2.07$ & $88.53\,\pm\,1.25$ \\
\bottomrule

%% file: sec/appendix/results/per_novel.tex
\begingroup
\setlength{\intextsep}{6pt}
Table~\ref{tab:additional_per_novel} compares performance across five FilmEval-Hard novels. The overall score gives equal weight to Novel Fidelity ($\mathcal{NF}$), Film Consistency ($\mathcal{FC}$), and Cinematic Presentation ($\mathcal{CP}$).

\begin{table}[!ht]
\centering
\caption{\textbf{Overall scores for each FilmEval-Hard novel.} Best and second-best scores are bold and underlined. Full novel titles and target durations appear in Table~\ref{tab:baseline_durations}.}
\label{tab:additional_per_novel}
\small
\setlength{\tabcolsep}{5pt}
\renewcommand{\arraystretch}{1.15}
\begin{tabularx}{\linewidth}{@{}l*{5}{>{\centering\arraybackslash}X}@{}}
\toprule
\textbf{Method} & \emph{Negative} & \emph{Handkerchief} & \emph{Job} & \emph{Man in the Case} & \emph{Necklace} \\
\midrule
\input{sec/appendix/data/tables/per_novel_overall_rows}
\end{tabularx}
\end{table}

The scene-level advantage extends to complete adaptations. Film World Model ranks first on all five novels, scoring 87.69--90.80 and exceeding the strongest baseline for each title by 1.31--4.51 points. \emph{The Necklace} shows the largest gain.

\begin{figure}[!ht]
\centering
\includegraphics[width=\linewidth]{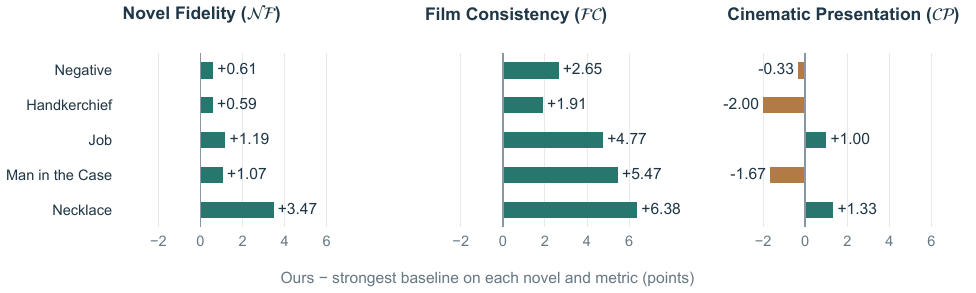}
\caption{\textbf{Category-wise margins over the strongest baselines.} Each bar reports our score minus the highest baseline score for the corresponding novel and evaluation category.}
\label{fig:additional_novel_margins}
\end{figure}

Film consistency contributes the largest category margins: 1.91--6.38 points across all five titles. Novel fidelity improves by 0.59--3.47 points (Figure~\ref{fig:additional_novel_margins}). This pattern aligns with the framework's explicit representation of persistent entities and evolving narrative states. On \emph{Job} and \emph{The Necklace}, our method also leads in cinematic presentation, achieving gains across all three categories.

\begin{table}[!ht]
\centering
\caption{\textbf{Per-novel submetric scores of Film World Model,} grouped by the three FilmEval-Hard categories.}
\label{tab:additional_novel_submetrics}
\footnotesize
\setlength{\tabcolsep}{4pt}
\renewcommand{\arraystretch}{1.17}
\begin{tabularx}{\linewidth}{@{}l*{9}{>{\centering\arraybackslash}X}@{}}
\toprule
 & \multicolumn{3}{c}{$\mathcal{NF}$} & \multicolumn{3}{c}{$\mathcal{FC}$} & \multicolumn{3}{c}{$\mathcal{CP}$} \\
\cmidrule(lr){2-4}\cmidrule(lr){5-7}\cmidrule(lr){8-10}
\textbf{Novel} & NHR & LR & SR & CC & SC & OC & VP & NEP & AVP \\
\midrule
\input{sec/appendix/data/tables/per_novel_ours_rows}
\end{tabularx}
\end{table}

Across all five novels, LR reaches 97.00--99.00 and OC 95.26--98.42 (Table~\ref{tab:additional_novel_submetrics}). Together, these scores highlight the preservation of narrative logic and object continuity over extended sequences.
\FloatBarrier
\endgroup

%% file: sec/appendix/data/tables/per_novel_overall_rows.tex
DeepSeekHarness & 85.13 & 85.32 & 84.04 & 84.66 & 85.54 \\
Kimi Code & 84.66 & 85.89 & 84.37 & \underline{85.84} & 84.79 \\
Codex & 86.55 & \underline{87.34} & 84.12 & 85.79 & 83.96 \\
VideoClaw & 82.25 & 85.61 & 84.00 & 83.57 & 82.06 \\
VGoT & 84.80 & 84.50 & 78.67 & 81.04 & 81.95 \\
MovieAgent & 85.24 & 84.23 & 83.72 & 83.45 & 81.43 \\
FilmWorld & \underline{87.70} & 86.95 & \underline{87.23} & 83.64 & \underline{86.29} \\
\rowcolor{tieravg}Ours & \textbf{89.01} & \textbf{89.55} & \textbf{89.55} & \textbf{87.69} & \textbf{90.80} \\
\bottomrule

%% file: sec/appendix/data/tables/per_novel_ours_rows.tex
Negative & 90.77 & 99.00 & 96.00 & 91.70 & 94.39 & 97.22 & 72.00 & 79.00 & 81.00 \\
Handkerchief & 97.12 & 98.00 & 91.00 & 94.24 & 94.34 & 98.23 & 76.00 & 78.00 & 79.00 \\
Job & 93.00 & 98.00 & 95.00 & 98.00 & 92.69 & 95.26 & 74.00 & 79.00 & 81.00 \\
Man in the Case & 97.48 & 99.00 & 87.00 & 89.96 & 92.90 & 96.87 & 70.00 & 74.00 & 82.00 \\
Necklace & 98.43 & 97.00 & 94.00 & 98.00 & 93.34 & 98.42 & 78.00 & 80.00 & 80.00 \\
\bottomrule

%% file: sec/appendix/results/necklace_walkthrough.tex
\begingroup
\setlength{\intextsep}{7pt}

An everyday wrap links the departure, search, and return in a continuous passage from \emph{The Necklace}. Loisel places it on Mathilde before the couple leave the Ministry, search for a carriage, and return home. The passage spans three scenes, 19 actions, and 14 shots, assembled into five synthesis groups (G1--G5) with $94.5\,\mathrm{s}$ of proxy video. We follow the wrap and the couple's changing locations from graph relations to spatial execution and camera observation. Their state must survive each change of setting and viewpoint.

\begin{figure}[!ht]
\centering
\captionsetup{skip=6pt}
% Remove the overview canvas's unused lower margin without cropping its labels.
\includegraphics[width=\linewidth,trim=0 20bp 0 0,clip]{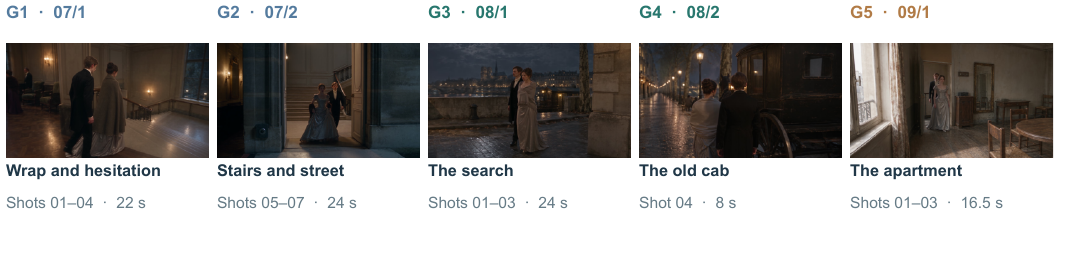}
\caption{\textbf{A continuous passage from departure to return.} Consecutive shots are assembled into five synthesis groups: G1--G2 cover departure from the Ministry, G3--G4 the search by the Seine, and G5 the return home. Labels identify each group's scene, shots, and proxy duration.}
\label{fig:necklace_walkthrough_overview}
\end{figure}

\paragraph{From narrative evidence to persistent state.}
The four quoted events specify both actions and the states that later actions inherit. Placing the wrap establishes that Mathilde wears it; reaching the street, quay, and apartment changes the couple's location. The graph records these effects, and the compiler binds each to the action that completes it (Table~\ref{tab:necklace_walkthrough_facts}). Completion times place the changes on the scene clock $\tau$. Each completed effect is then available to subsequent actions and observations.

\begin{tcolorbox}[enhanced,colback=storybg,colframe=storybg,boxrule=0pt,
  arc=1pt,left=9pt,right=9pt,top=10pt,bottom=10pt,fontupper=\small,
  before upper={\setlength{\parskip}{10pt}}]
\textbf{Narrative evidence}\\[3pt]
\emph{He threw over her shoulders the modest wraps he had brought, common wraps from their ordinary life, whose poverty contrasted painfully with the elegance of her ball dress.}

\emph{But she did not listen and rapidly descended the stairs. When they reached the street, they found no carriage.}

\emph{They walked in despair toward the Seine, shivering in the cold, calling after distant cabmen who did not stop. At last, on the quay, they found one of those ancient night cabs that seem ashamed to show their shabby bodies in daylight and appear only after dark.}

\emph{It carried them to their dwelling in the Rue des Martyrs. They mounted the stairs sadly to their flat.}
\end{tcolorbox}

\begin{table}[!ht]
\centering
\caption{\textbf{Narrative state changes grounded in completed actions.} Scene times link each graph effect to the execution schedule and its camera observations.}
\label{tab:necklace_walkthrough_facts}
\small
\setlength{\tabcolsep}{5pt}
\renewcommand{\arraystretch}{1.28}
\begin{tabularx}{\linewidth}{@{}lcXl@{}}
\toprule
\textbf{Scene} & $\boldsymbol{\tau\ (\mathrm{s})}$ & \textbf{State update} & \textbf{Completing action} \\
\midrule
07 & 6 & Mathilde wears the everyday wrap. & Drape the wrap \\
07 & 41 & Mathilde leaves the Ministry; both spouses occupy the street. & Cross the doorway \\
08 & 24 & Both leave the approach street on reaching the quay. & Reach the quay \\
09 & 29.5 & Both occupy their Rue des Martyrs apartment. & Enter the apartment \\
\bottomrule
\end{tabularx}
\end{table}

These updates also connect successive scenes. Departure leaves the couple on the street, providing the starting point for their search toward the Seine; apartment entry completes the return. Between those boundaries, the compiler elaborates gestures, dialogue, and routes that make the events visible. Separating persistent effects from their cinematic realization leaves room to develop the performance while preserving the source's event order and outcomes.
\FloatBarrier

\clearpage
\paragraph{Stable identities within changing narrative contexts.}
Canonical references give persistent identities a shared visual basis. Mathilde and Loisel reuse theirs across G1--G5. Supporting references enter when the story needs them: guests and furs accompany the Ministry departure; cabmen, the carriage, and its driver join the search and return (Figure~\ref{fig:necklace_walkthrough_assets}).

\begin{figure}[!ht]
\centering
\includegraphics[width=.94\linewidth]{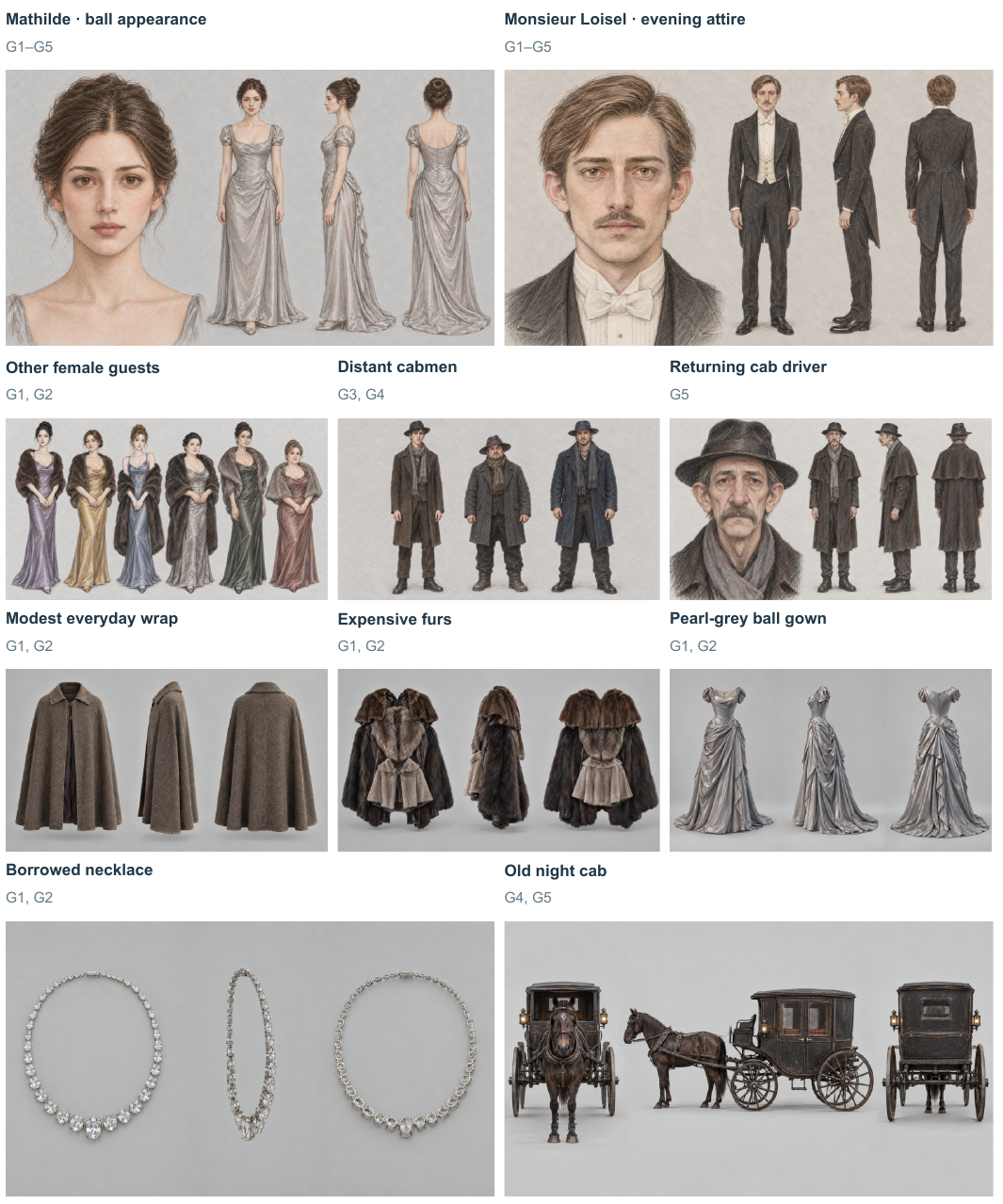}
\caption{\textbf{Canonical identities and contextual appearance references.} The ten character and prop references are labeled by the synthesis groups that receive them. Mathilde and Loisel are shared across all five groups.}
\label{fig:necklace_walkthrough_assets}
\end{figure}

Together with the three environment images, these sheets provide 13 visual references. Reusing them anchors appearance while the graph and execution specify the characters' changing locations and relations.
\FloatBarrier

\clearpage
\paragraph{A shared spatial basis for action and appearance.}
In the Ministry and apartment, movement follows connected corridors, doors, stairs, and landings. The riverside scene follows an exterior path toward the quay. Figure~\ref{fig:necklace_walkthrough_environments} pairs each layout with its appearance reference. Navigation and camera placement use these same layouts. The setting's appearance and the characters' actions thus share a spatial basis.

\begin{figure}[!ht]
\centering
\includegraphics[width=.93\linewidth]{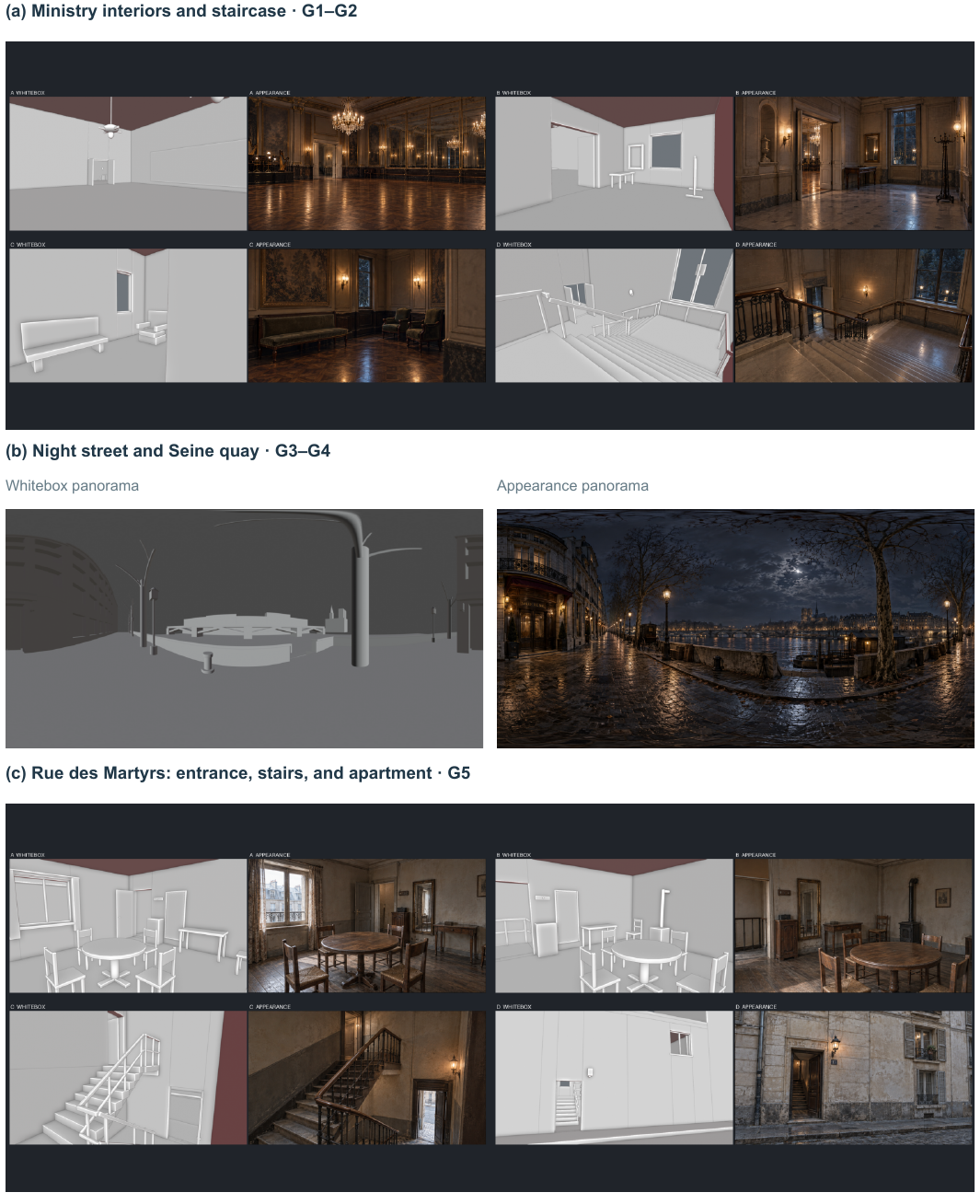}
\caption{\textbf{Spatial correspondence between geometry and appearance.} Ministry interiors (G1--G2), the Seine quay (G3--G4), and the apartment (G5) connect each setting's geometric layout to its visual reference.}
\label{fig:necklace_walkthrough_environments}
\end{figure}

In the staircase sequences, characters traverse each building's levels and landings. Those same structures determine camera placement, linking the route to the views that present it.
\FloatBarrier

\clearpage
\paragraph{Coordinating event order, performance, and observation.}
The compiler expands the source events into 19 actions that share a timeline with dialogue and camera observations (Figure~\ref{fig:necklace_walkthrough_schedule}). In the Ministry, the wrap is placed before Mathilde turns away. Loisel's request overlaps his attempt to delay her; both characters then descend toward the street. Order preserves the narrative progression, while durations and overlaps shape the performance. Each shot observes a specified interval of that shared performance.

\begin{figure}[!ht]
\centering
\includegraphics[width=\linewidth]{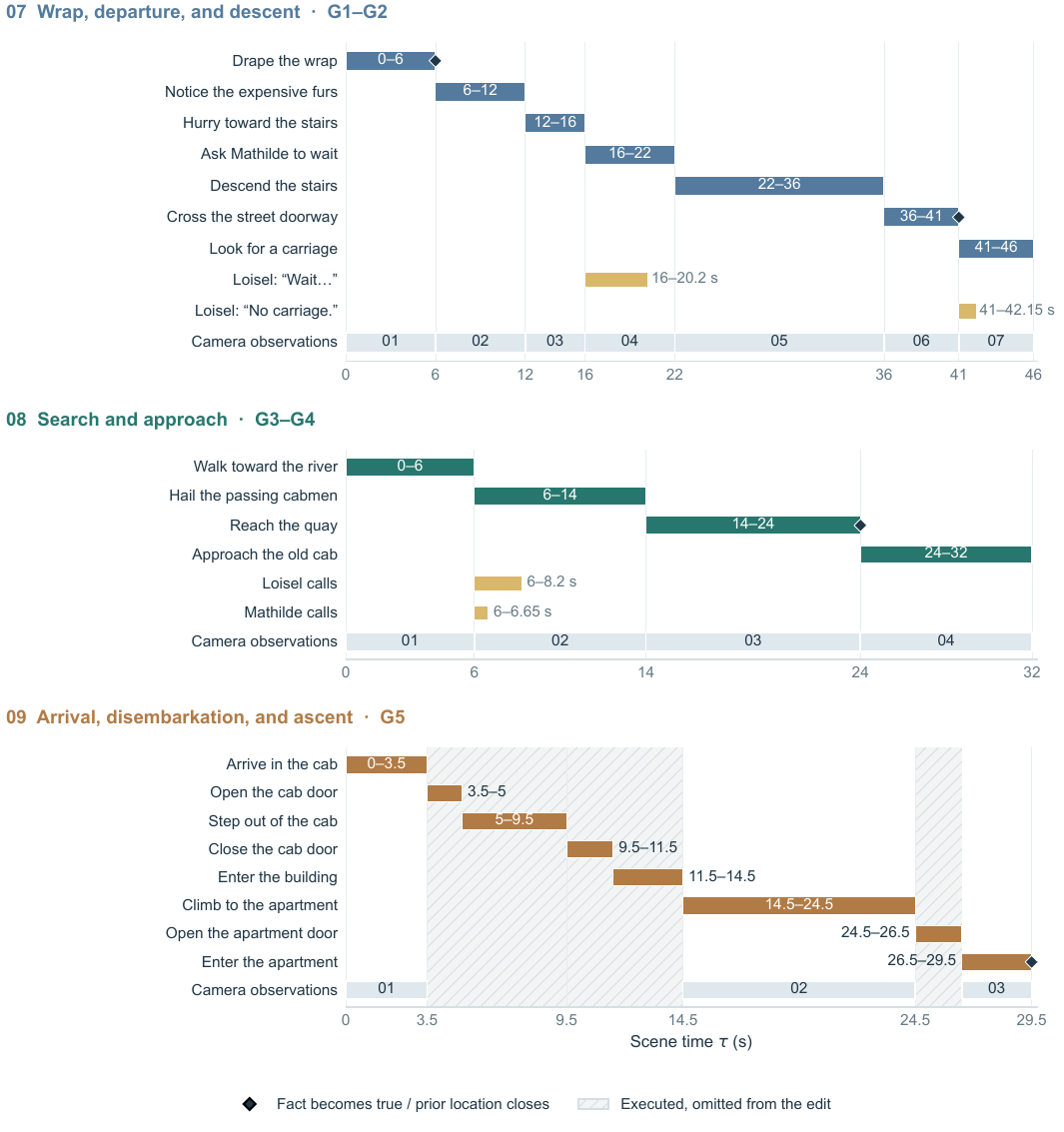}
\caption{\textbf{Coordinated action, dialogue, and camera timing.} Diamonds mark narrative state changes. Hatched intervals are executed but omitted from the edit; camera windows select the portions shown on screen.}
\label{fig:necklace_walkthrough_schedule}
\end{figure}

The return separates execution from screen time. Its eight actions span $29.5\,\mathrm{s}$; the camera plan selects $16.5\,\mathrm{s}$ covering arrival, ascent, and apartment entry. Leaving the cab and opening the doors occur during unobserved intervals, establishing the positions and states needed by the next visible action. An omitted interval still changes the world.
\FloatBarrier

\clearpage
\paragraph{Maintaining entity relations during movement.}
Scheduled actions become trajectories within each setting (Figure~\ref{fig:necklace_walkthrough_spatial}). In scene 07, the wrap attaches to Mathilde when placement completes at $\tau=6\,\mathrm{s}$. It then follows her through the descent. Scene 08 brings the couple toward the stationary cab. In scene 09, their paths run from the vehicle through the entrance and up to the apartment. One spatial execution connects the successive actions of the return.

\begin{figure}[!ht]
\centering
\includegraphics[width=\linewidth]{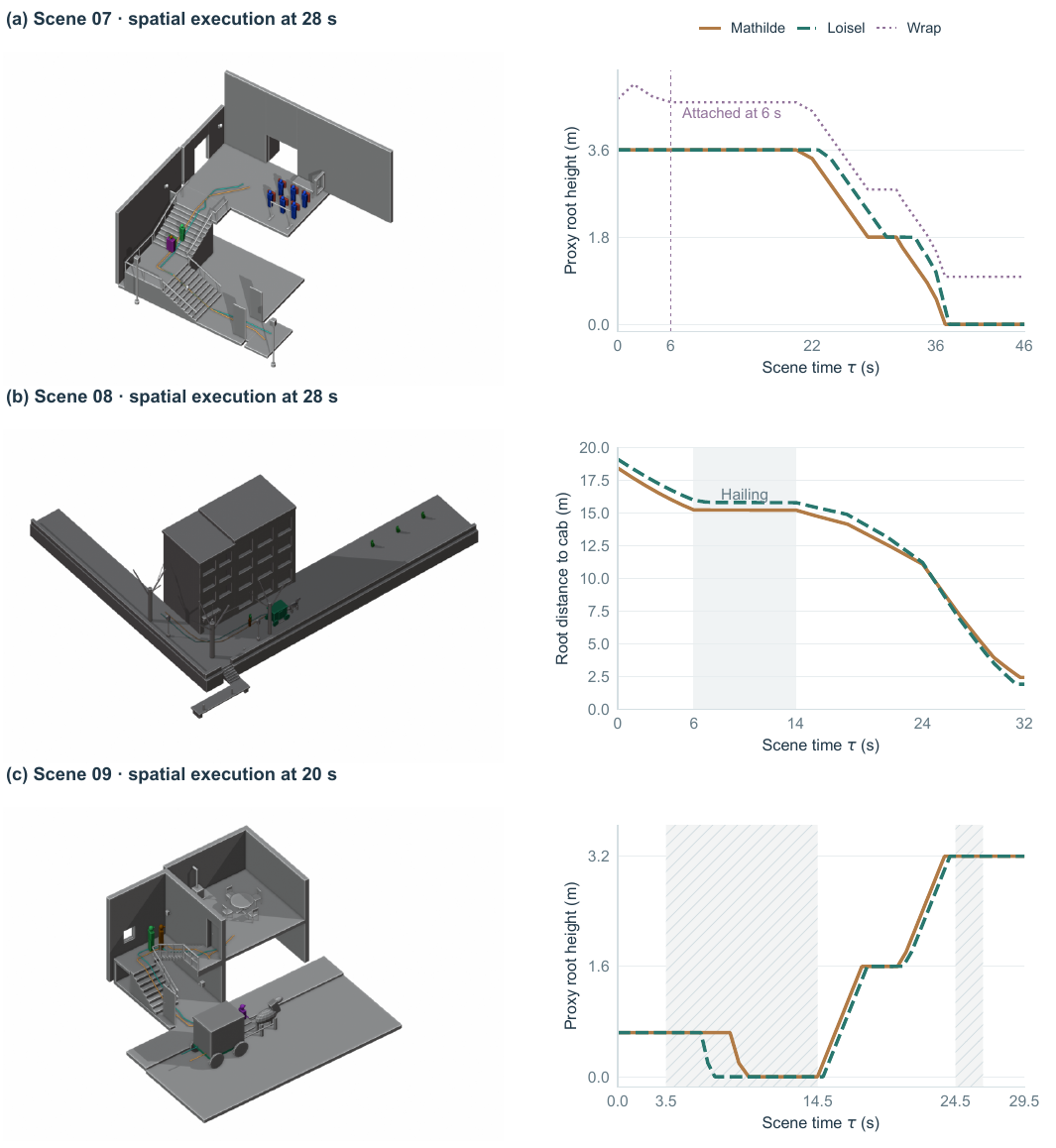}
\caption{\textbf{Executed motion and persistent attachment.} Curves report (a) body and wrap root heights during the $3.6\,\mathrm{m}$ Ministry descent, (b) horizontal distance to the cab, and (c) body heights during the $3.2\,\mathrm{m}$ apartment ascent. Ochre and teal identify Mathilde and Loisel; hatching marks unobserved execution.}
\label{fig:necklace_walkthrough_spatial}
\end{figure}

After attachment, the wrap and body height curves stay $0.98\,\mathrm{m}$ apart. Their coupled descent through stair flights and landings makes the persistent wearing relation visible in motion.
\FloatBarrier

\clearpage
\paragraph{Selecting viewpoints and cinematic time.}
Camera selection turns executed motion into a sequence of views. Fixed shots emphasize wrap placement and cab arrival; moving shots follow the descent, street approach, and ascent (Figure~\ref{fig:necklace_walkthrough_cameras}; Table~\ref{tab:necklace_walkthrough_cameras}). Cameras and characters share world coordinates. Each framing therefore observes part of the same evolving scene. Across the seven Ministry shots, successive views inherit the couple's updated positions, with the wrap still attached after placement as they move toward the street.

\begin{figure}[!ht]
\centering
\includegraphics[width=\linewidth]{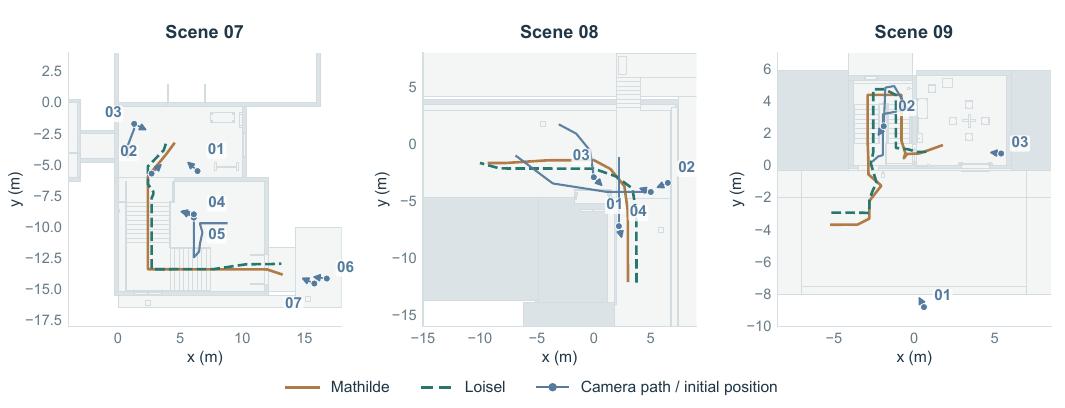}
\caption{\textbf{Camera trajectories relative to executed character paths.} Blue curves trace camera motion, with dots and arrows indicating initial positions and viewing directions. Ochre and teal trace Mathilde and Loisel. Shot labels correspond to Table~\ref{tab:necklace_walkthrough_cameras}.}
\label{fig:necklace_walkthrough_cameras}
\end{figure}

\begin{table}[!ht]
\centering
\caption{\textbf{Camera parameters and scene-to-clip correspondence.} The 14 shots link scene time $\tau$ to group-local time $u$; focal lengths and key counts describe each camera path.}
\label{tab:necklace_walkthrough_cameras}
\footnotesize
\setlength{\tabcolsep}{3.3pt}
\renewcommand{\arraystretch}{1.20}
\begin{tabularx}{\linewidth}{@{}llcccccX@{}}
\toprule
\textbf{Group} & \textbf{Scene/shot} & $\boldsymbol{\tau\ (\mathrm{s})}$ & $\boldsymbol{u\ (\mathrm{s})}$ & \textbf{Motion} & \textbf{mm} & \textbf{Keys} & \textbf{Observation} \\
\midrule
\input{sec/appendix/data/tables/camera_schedule_rows}
\end{tabularx}
\end{table}

Screen time selects and concatenates intervals of scene time. Let $u$ denote time within a synthesis group and $\tau$ the corresponding scene time. G1--G4 use continuous windows (Table~\ref{tab:necklace_walkthrough_cameras}). G5 joins three intervals into a $16.5\,\mathrm{s}$ clip according to
\[
\tau(u)=
\begin{cases}
u, & 0\leq u<3.5\,\mathrm{s},\\
u+11\,\mathrm{s}, & 3.5\,\mathrm{s}\leq u<13.5\,\mathrm{s},\\
u+13\,\mathrm{s}, & 13.5\,\mathrm{s}\leq u\leq16.5\,\mathrm{s}.
\end{cases}
\]
The jumps in $\tau(u)$ remove $13\,\mathrm{s}$ from the edit. The world retains what happened in those intervals. After either cut, the next shot inherits the resulting state, and its performance prompt follows the same $u$ timeline as the proxy clip.
\FloatBarrier

\clearpage
\paragraph{Complementary conditions for cinematic performance.}
The departure sequence shows how the world state becomes a cinematic performance (Figure~\ref{fig:necklace_walkthrough_departure}). The proxy supplies character placement, movement, and the wrap's attachment to Mathilde. Shared references provide appearance, while text specifies how the garment is unfolded, straightened, and released. The spatial plan carries the event's outcome; the video generator supplies the performance that makes it visible.

\begin{figure}[!ht]
\centering
\includegraphics[width=.98\linewidth]{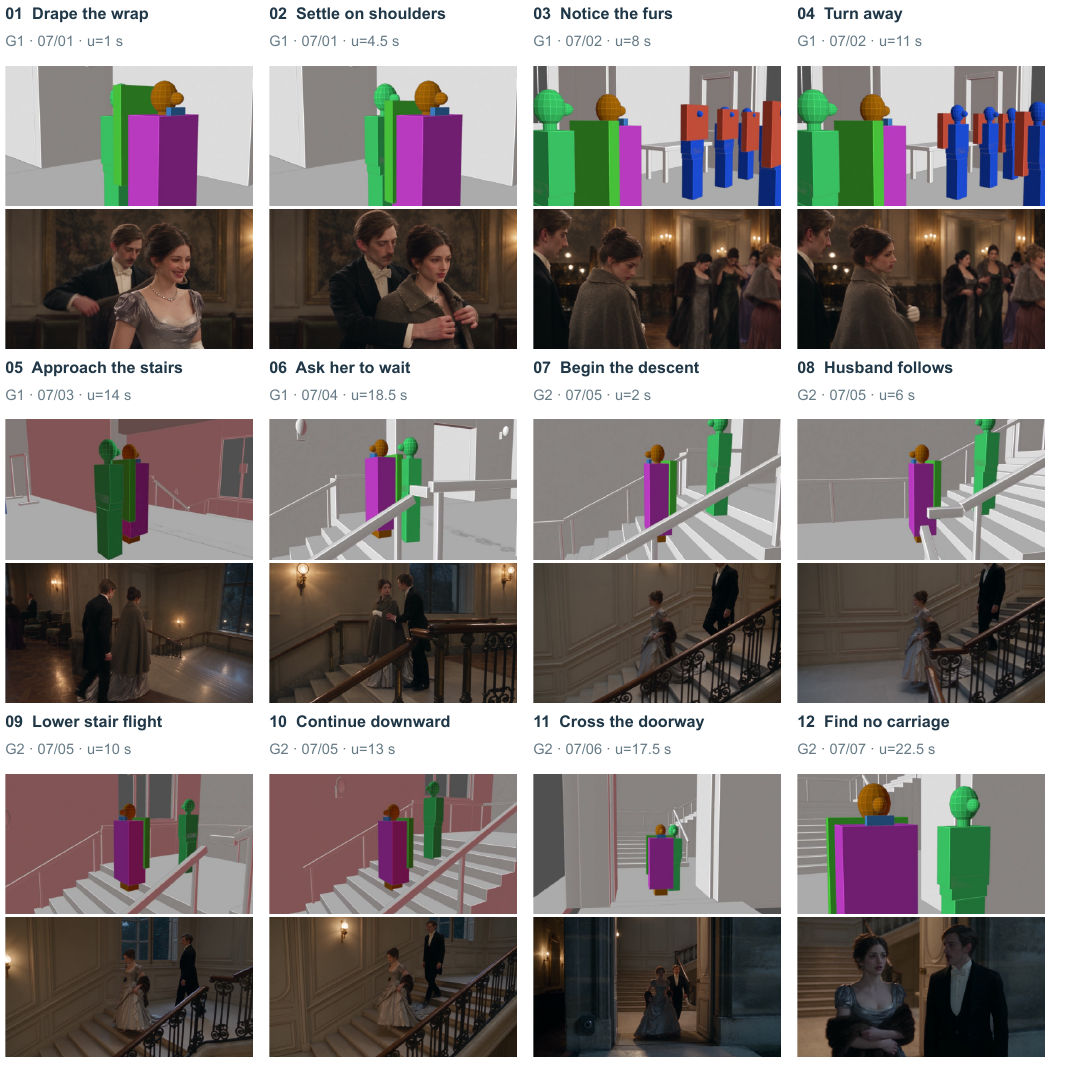}
\caption{\textbf{Departure from the Ministry in G1--G2.} Twelve matched proxy--output pairs cover all seven shots of scene 07. Each proxy appears above its generated observation; labels link the pairs to the camera plan.}
\label{fig:necklace_walkthrough_departure}
\end{figure}

\begin{tcolorbox}[enhanced,colback=tieravg,colframe=tieravg,boxrule=0pt,
  arc=1pt,left=9pt,right=9pt,top=6pt,bottom=6pt,fontupper=\small]
\textbf{Performance guidance for the wrap interaction (G1)}\\[3pt]
\emph{Monsieur Loisel unfolds the grey-brown everyday wrap, lowers it onto Mathilde's shoulders, and straightens both sides; its coarse edge rests over the smooth satin sleeves. He releases the wrap, leaving it on her shoulders.}\\[3pt]
{\footnotesize Excerpt translated from the submitted generation prompt.}
\end{tcolorbox}

The prompt ends with the same attachment that persists through Mathilde's descent.
\FloatBarrier

\clearpage
\paragraph{Connecting scenes through narrative state and appearance.}
The search and return carry this construction across settings (Figure~\ref{fig:necklace_walkthrough_return}). The G4 prompt ties the couple's halt to the cab door. G5 selects arrival, ascent, and entry. Actions between those shots still leave their effects behind.

\begin{figure}[!ht]
\centering
\includegraphics[width=.985\linewidth]{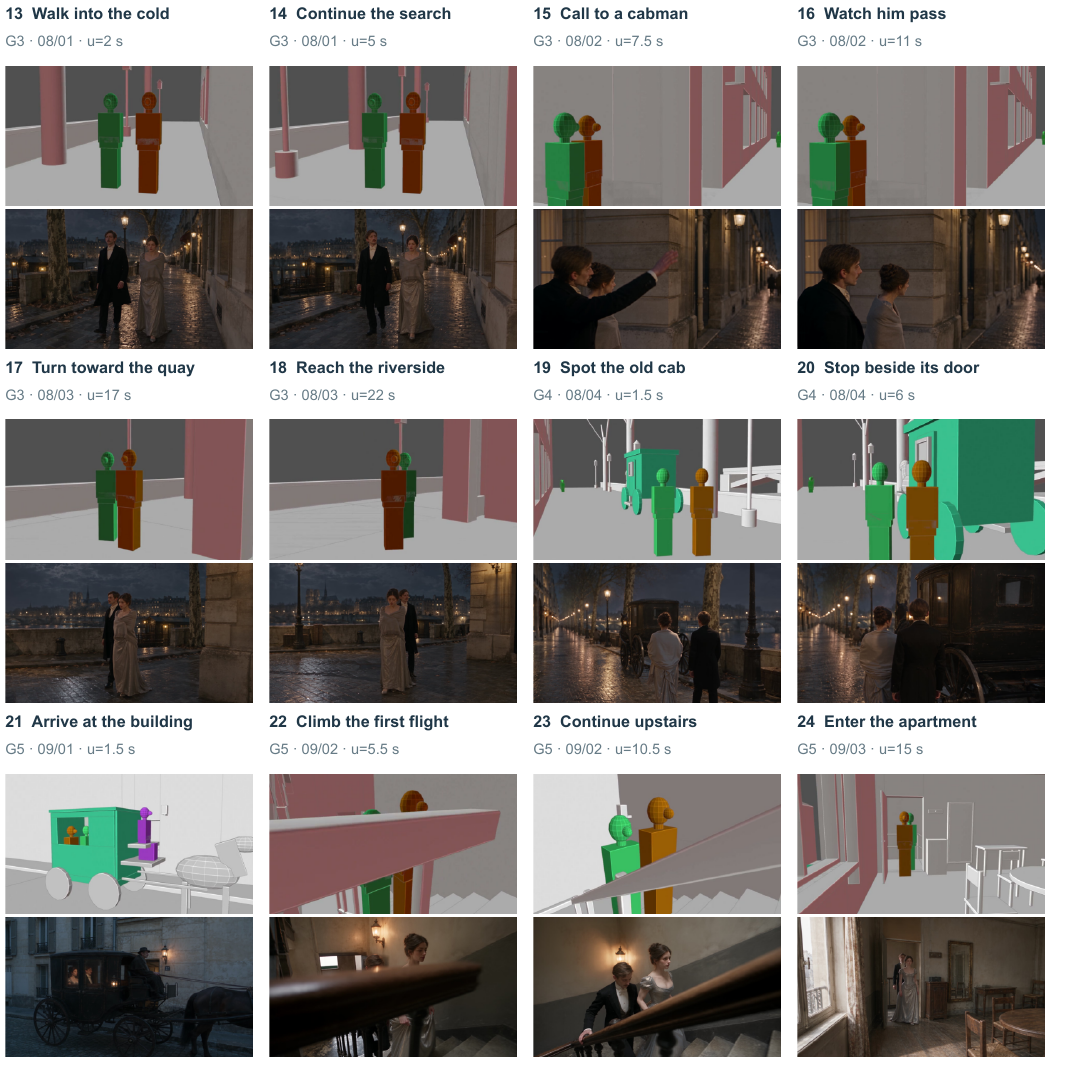}
\caption{\textbf{Continuity through search and return.} Twelve proxy--output pairs cover G3--G5: the search by the Seine, approach to the cab, and return to the apartment. Each pair samples the same clip-local time.}
\label{fig:necklace_walkthrough_return}
\end{figure}

\begin{tcolorbox}[enhanced,colback=tieravg,colframe=tieravg,boxrule=0pt,
  arc=1pt,left=9pt,right=9pt,top=6pt,bottom=6pt,fontupper=\small]
\textbf{Performance guidance for approaching the cab (G4)}\\[3pt]
\emph{The view begins behind the couple, with the carriage and its wheels visible at mid-distance on the left. As the camera moves closer, the carriage occupies more of the right side. The couple stops beside the closed door; their footsteps end as they come to a halt.}\\[3pt]
{\footnotesize Selected sentences translated from the submitted generation prompt.}
\end{tcolorbox}

Narrative states and canonical references connect scenes. Within each scene, shots share one execution. Viewpoint and interval selection determine how the film presents that evolving world.
\FloatBarrier
\endgroup

%% file: sec/appendix/data/tables/camera_schedule_rows.tex
G1 & 07/01 & 0--6 & 0--6 & Fixed & 42 & 2 & Wrap placed on shoulders \\
G1 & 07/02 & 6--12 & 6--12 & Fixed & 40 & 2 & Contrast with the guests' furs \\
G1 & 07/03 & 12--16 & 12--16 & Moving & 24 & 3 & Approach to the staircase \\
G1 & 07/04 & 16--22 & 16--22 & Pan & 32 & 3 & Attempt to delay departure \\
G2 & 07/05 & 22--36 & 0--14 & Moving & 30 & 5 & Continuous stair descent \\
G2 & 07/06 & 36--41 & 14--19 & Fixed & 32 & 2 & Crossing the street doorway \\
G2 & 07/07 & 41--46 & 19--24 & Fixed & 48 & 2 & Unsuccessful search outside \\
\addlinespace[3pt]
G3 & 08/01 & 0--6 & 0--6 & Moving & 40 & 2 & Couple walking in the cold \\
G3 & 08/02 & 6--14 & 6--14 & Fixed & 42 & 2 & Calling to distant cabmen \\
G3 & 08/03 & 14--24 & 14--24 & Moving & 35 & 3 & Turn toward the quay \\
G4 & 08/04 & 24--32 & 0--8 & Moving & 40 & 5 & Approach to the closed cab door \\
\addlinespace[3pt]
G5 & 09/01 & 0--3.5 & 0--3.5 & Fixed & 30 & 2 & Cab arriving at the building \\
G5 & 09/02 & 14.5--24.5 & 3.5--13.5 & Moving & 20 & 7 & Ascent through the stairwell \\
G5 & 09/03 & 26.5--29.5 & 13.5--16.5 & Fixed & 26 & 2 & Entry into the apartment \\
\bottomrule

%% file: sec/appendix/results/proxy_granularity.tex
\begingroup
\setlength{\intextsep}{8pt}
\captionsetup{skip=6pt}
Proxy granularity determines the division of labor between explicit spatial control and generative video priors. Coarse proxies specify scene topology, global trajectories, and object support relations; the video diffusion backbone completes local articulation, clothing dynamics, and natural body motion. Detailed articulation can over-constrain this completion and transfer proxy rigidity into generated motion.

To examine this trade-off, we compare coarse geometric characters with anatomically refined, articulated meshes in the book-carrying sequence from \emph{The Man in the Case}. Environmental layout, character root trajectories, prop motion, and camera views remain identical. Both conditions share the prompt, reference images, video backbone, generation settings, and random seed. The prompt specifies carrying books in front of the character without fixing hand or elbow positions, leaving the supporting posture to the generator.

\begin{figure}[H]
\centering
\includegraphics[width=\linewidth]{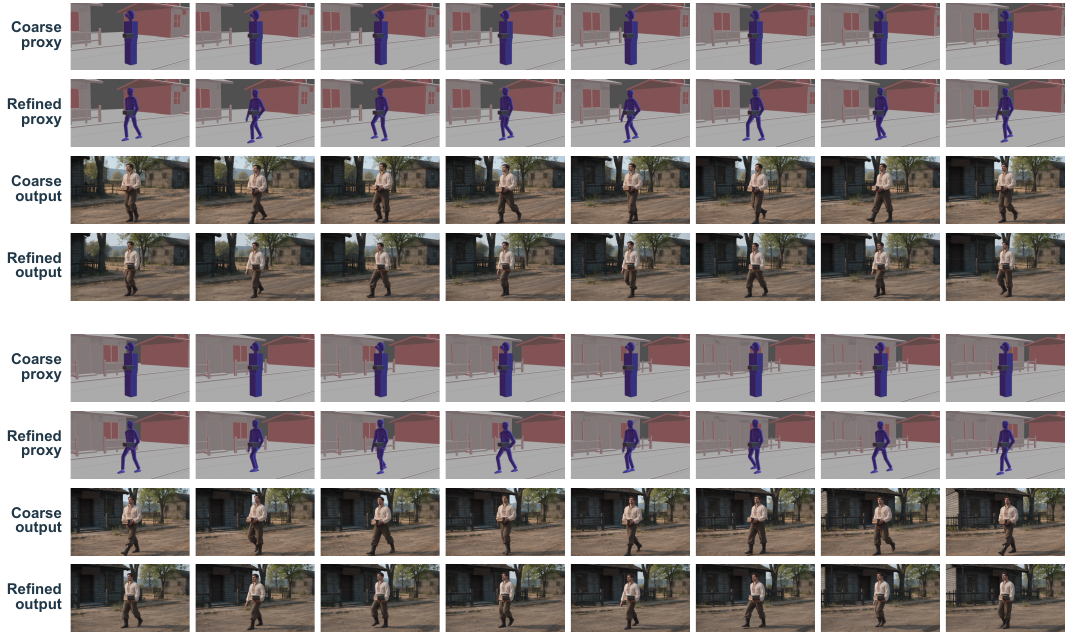}
\caption{\textbf{Proxy granularity and generated motion.} Coarse conditioning yields a natural stride with two-handed book support; refined conditioning transfers the articulated proxy's one-handed pose and more rigid gait. The two blocks show 16 aligned moments in temporal order, with proxy and output rows labeled at left.}
\label{fig:proxy_granularity_man}
\end{figure}

As shown in Figure~\ref{fig:proxy_granularity_man}, refined conditioning leads the output to follow the proxy's one-handed support and free-arm motion, producing a visibly stiff, mechanical gait. Coarse conditioning yields a more fluid stride and two-handed support, satisfying the same carrying requirement through a different local pose. This contrast illustrates the flexibility afforded by sparse geometric guidance: the proxy preserves the intended action while learned motion priors complete a natural supporting posture and gait.

Computational cost reinforces this division of labor. Across the complete three-shot sequence, refined proxies increase median Blender rendering time from $0.065$ to $1.486\,\mathrm{s/frame}$, a $22.9\times$ overhead. We time 18 matched renders per condition on an Apple M4 with identical Workbench settings, including scene evaluation, rendering, and image writing. Lightweight proxies thus combine efficient spatial staging with fluid generated motion, supporting explicit control of scene structure and object relations while leaving local articulation to generative priors. Section~\ref{subsec:failure_cases} discusses the remaining contact and deformation challenges.
\FloatBarrier
\endgroup

%% file: sec/appendix/results/qualitative_comparisons.tex
\begingroup
\setlength{\intextsep}{7pt}
Figures~\ref{fig:additional_qualitative_o01}--\ref{fig:additional_qualitative_i05} examine three continuity challenges: ongoing work under occlusion (O01), passage through a constrained space (M03), and coordinated object handling (I05).
These SceneWorldBench cases extend the main paper's comparison against two coding agents, DeepSeekHarness (DSH) and Codex, and two video agents, MovieAgent~\cite{wu2025movieagent} and FilmWorld~\cite{zuo2026filmworld}.
Each row contains eight chronological frames, organized by narrative stage and labeled with method-specific timestamps. Rows~5--6 show our 3D proxy and final video.
Red boxes locate errors and reference states. Enlarged panels expose the key details.

\noindent\textbf{State continuity through occlusion (O01).}
Binding must continue out of view behind a timber rack.
The craftsperson's shoulder motion signals ongoing work until the tightened bundle reappears.

The reveal depends on a stable workpiece and workspace.
Yet the ongoing binding jumps from behind the rack to a bench in front of it as FilmWorld changes the workshop layout (Cols.~4--5).
The workpiece becomes crossed slats and then closed hoops in DSH (Cols.~5 and~7), while MovieAgent shows the apprentice handling rope wrapped around a rack upright (Col.~4).
The cue to hidden work disappears in Codex, which leaves the workbench exposed but fully hides the craftsperson (Cols.~3--4).
Carry-out also changes hands, with DSH assigning it to the craftsperson instead of the customer (Col.~8).

\begin{figure}[!ht]
\centering
\includegraphics[width=\linewidth]{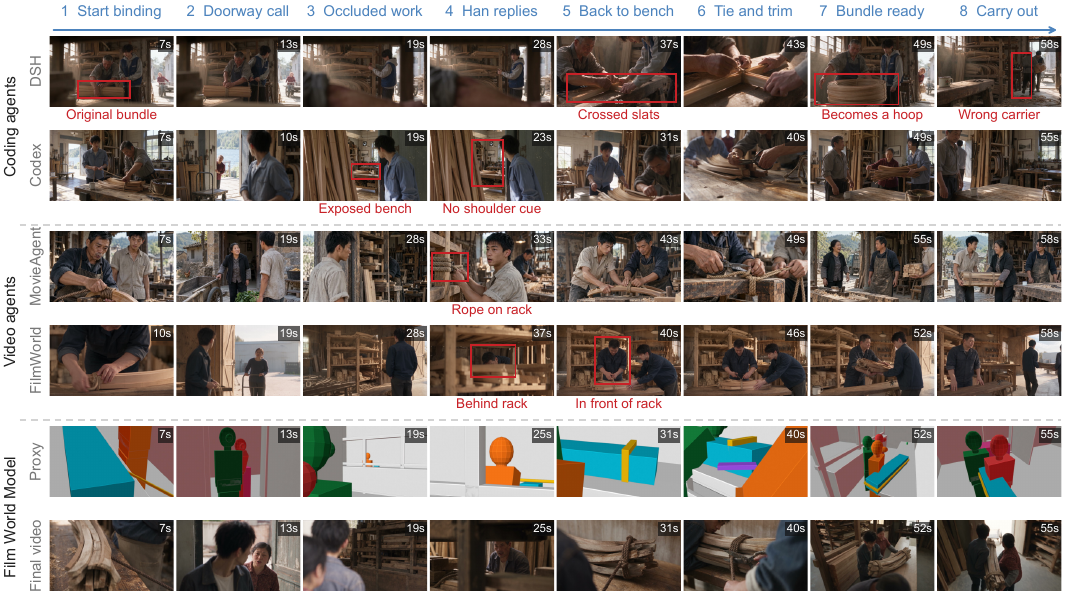}
\par\vspace{3pt}
\includegraphics[width=\linewidth]{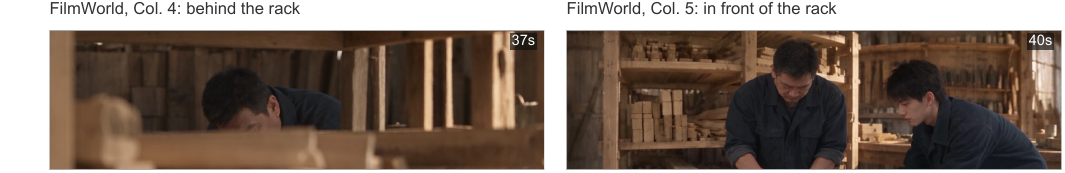}
\caption{\textbf{The Next Loop of Rope (O01).} Red boxes mark changes in workpiece identity, occlusion cues, spatial layout, and carrier assignment. Enlarged crops contrast FilmWorld's craftsperson--rack relation across the cut. Our sequence preserves the layout and bundle through subsequent handling.}
\label{fig:additional_qualitative_o01}
\end{figure}

Our 3D proxy fixes the workbench--rack relation across views (Row~5).
The view changes; the workspace holds.
The final video preserves the corresponding occlusion and reveal, then follows the same bundle through tying, trimming, and carry-out (Cols.~5--8).
\FloatBarrier

\clearpage
\noindent\textbf{Spatial layout and ordered passage (M03).}
Yielding must clear the narrow aisle and preserve the routes through a stable layout.
The book carrier must enter the recess, wait for the oncoming worker to pass, and return to the aisle.
Both characters must then continue toward opposite exits.

Route errors span the approach, the yielding position, and the exits.
Both characters approach in the same direction in DSH (Col.~1).
Recess occupancy and onward travel fail together: Codex stages yielding against an ordinary shelf and leaves both characters inside the aisle after passing (Cols.~3 and~6--8).
In FilmWorld, the book carrier also stays outside the recess; the concluding book placement and lamp inspection take place inside the aisle (Cols.~3 and~7--8).
The surroundings shift within the same encounter, with MovieAgent replacing shelves with windows and then a counter (Cols.~4--6).
The worker's metal tool case also turns into a soft bag in Codex (Cols.~2 and~4).

\begin{figure}[!ht]
\centering
\includegraphics[width=\linewidth]{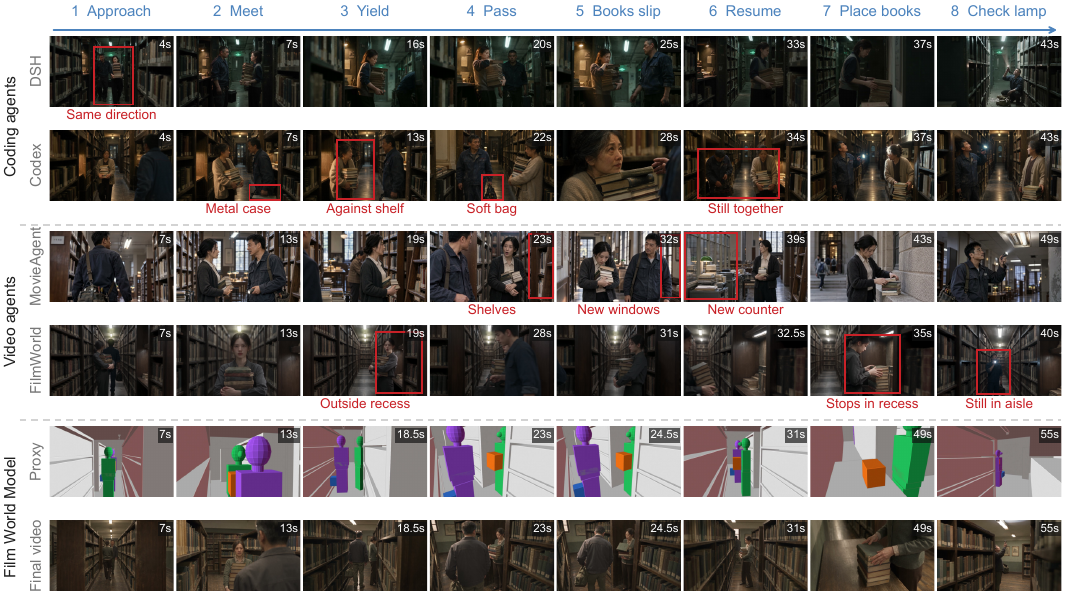}
\par\vspace{3pt}
\includegraphics[width=\linewidth]{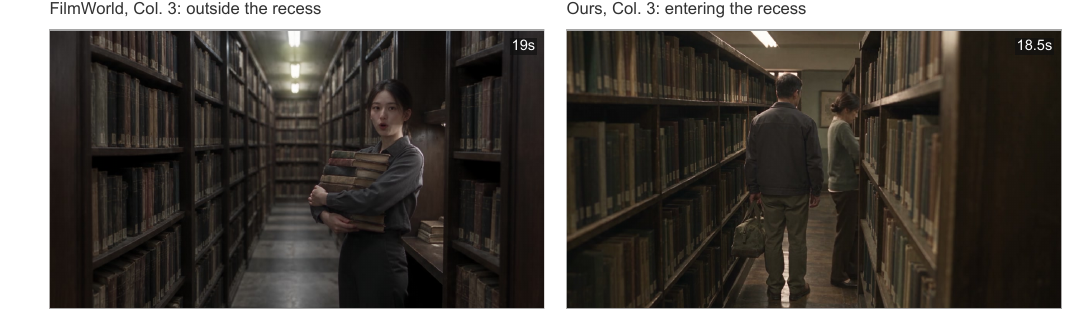}
\caption{\textbf{Giving Way in a Narrow Aisle (M03).} Red boxes mark route violations and changes in layout or carried objects. Enlarged views compare recess occupancy in FilmWorld (left) and ours (right).}
\label{fig:additional_qualitative_m03}
\end{figure}

Our proxy anchors the recess and main passage in one consistent space (Row~5).
The final video carries out the required sequence: the book carrier enters the recess, waits for the worker to clear the passage, and returns to the aisle (Cols.~3--6).
Both then continue toward opposite exits (Cols.~7--8).

The enlarged views connect positioning to route feasibility.
Occupying the recess clears the worker's passage; waiting until he passes preserves the order of the two trajectories.
\FloatBarrier

\clearpage
\noindent\textbf{Interaction order and object persistence (I05).}
Soup must flow from pot to flask before packing and lifting the cooler onto the cart.
One character must then stabilize it until the other completes retightening.

The chain breaks at the initial transfer.
Soup flows from flask to pot in DSH, and directly from flask to cooler in FilmWorld (Col.~1).
Container identity collapses during handling. DSH's blue cooler becomes a white foam box and then a black crate (Cols.~6 and~8).
MovieAgent replaces the packed cooler with an open seafood crate during lifting (Cols.~2--3); FilmWorld replaces the single cooler with multiple crates (Col.~7).
Transport also shifts: DSH places the blue cooler on a scooter rack (Col.~3), while MovieAgent changes the cart during transport (Col.~7).
Codex adds a transverse strap after the initial parallel strapping (Cols.~4 and~7).

\begin{figure}[!ht]
\centering
\includegraphics[width=\linewidth]{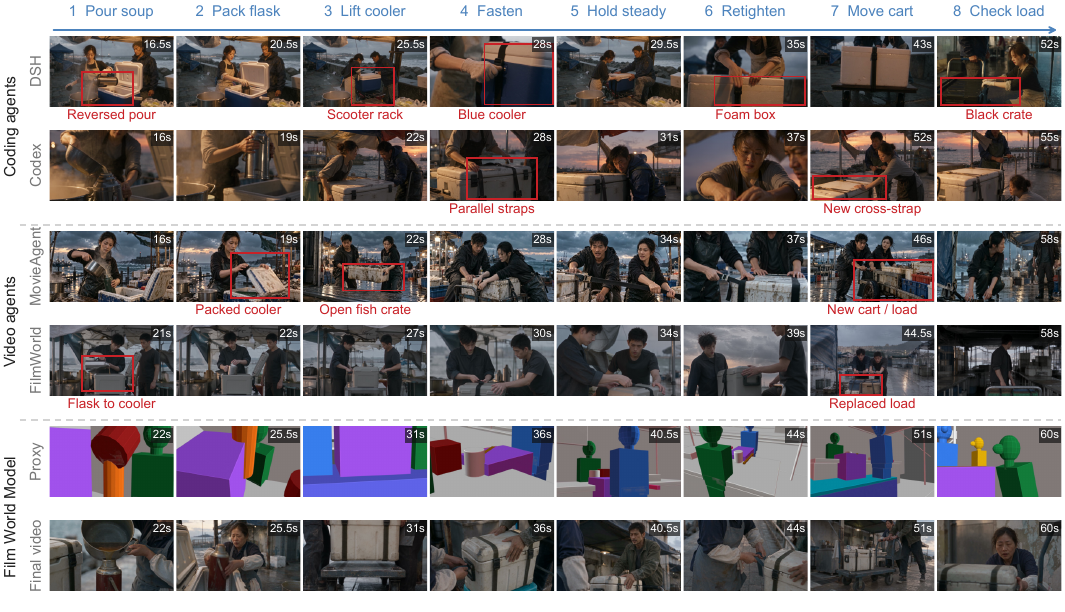}
\par\vspace{3pt}
\includegraphics[width=\linewidth]{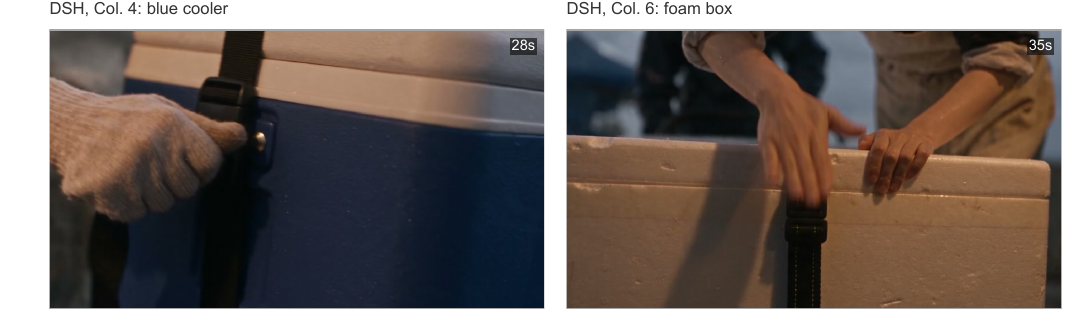}
\caption{\textbf{Packing Up before the Typhoon (I05).} Red boxes mark incorrect liquid transfers and changes to the load, cart, or straps. Enlarged crops show DSH's cooler changing during fastening. Our sequence preserves the cooler and support order through transport.}
\label{fig:additional_qualitative_i05}
\end{figure}

Our final video keeps the chain intact: soup flows from the pot into the flask, and the same cooler passes through packing, fastening, and transport.
The supporting character holds the cooler during retightening and only then moves to the cart handle (Cols.~5--7).
Securing the load precedes transport.

The enlarged DSH crops expose the substitution between initial fastening and retightening.
The straps now secure a different container from the one that received the flask.
\FloatBarrier
\endgroup
\clearpage

%% file: sec/appendix/human_evaluation.tex
\input{sec/appendix/data/human_result_macros}
\begingroup
\setlength{\parskip}{4pt}
\setlength{\intextsep}{7pt}

\subsection{Human Evaluation}
\label{subsec:user_study}

\noindent\textbf{Criteria.}
We evaluate the \HumanVideoCount{} videos generated by eight methods on the 20 SceneWorldBench scripts. Raters read each script and watch the complete video with audio, then assign holistic 1--5 scores for the focal capability (\texttt{S}/\texttt{I}/\texttt{M}/\texttt{O}), Narrative Fidelity (\texttt{F}), and Entity Consistency (\texttt{C}). Scene checkpoints guide these judgments: \texttt{F} covers plot content beyond the focal capability; \texttt{C} checks characters, props, and environments across shots while allowing scripted changes. Scores range from absent core content or severe errors (1) to clear, coherent realization (5). Method names and automatic scores are hidden, and video order is randomized (Figure~\ref{fig:human_interface}).

\begin{figure}[!ht]
\centering
\includegraphics[width=\linewidth]{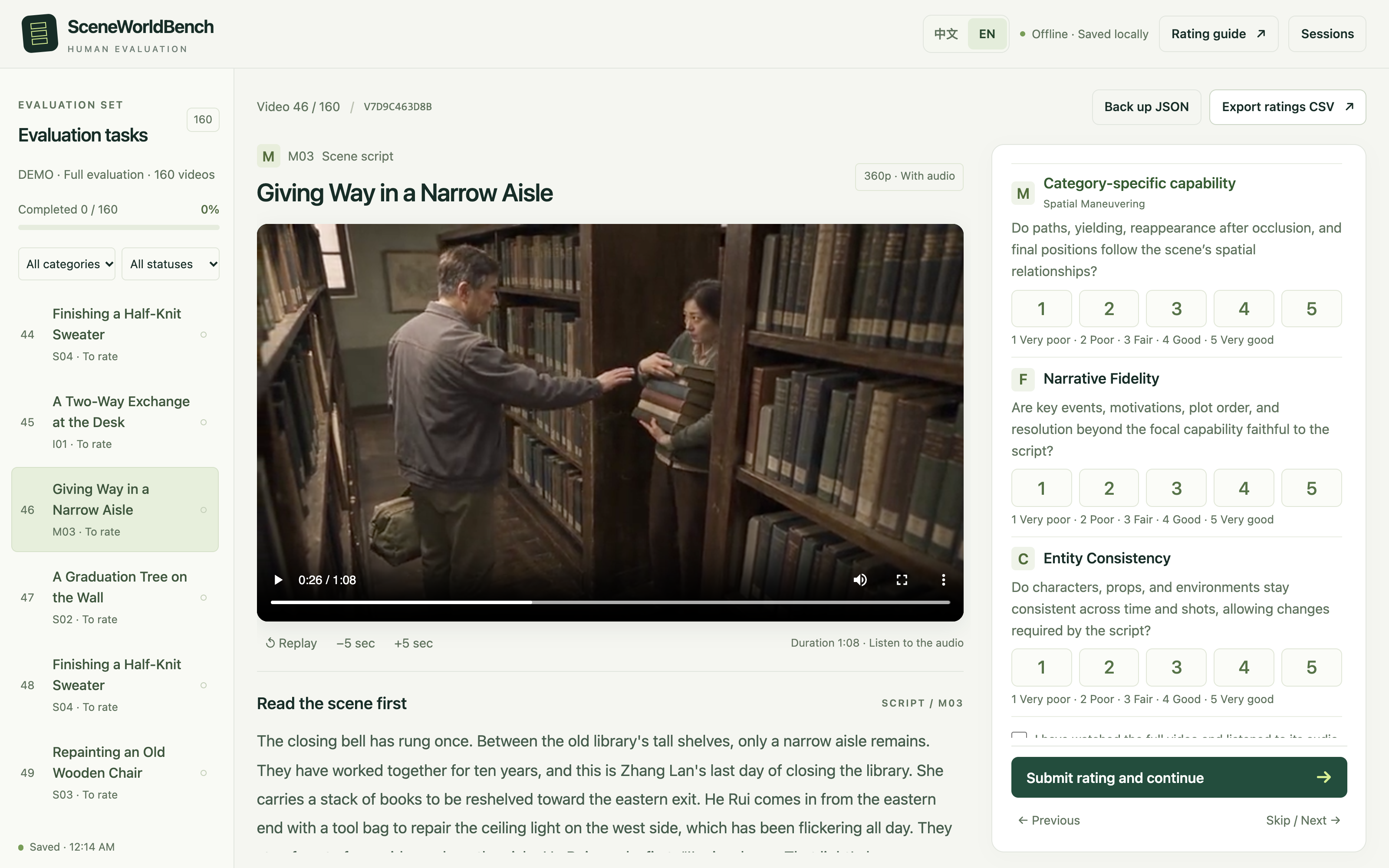}
\caption{\textbf{Human-evaluation interface, shown in English.} An illustrative session combines randomized task navigation (left), the video and script (center), and separate 1--5 controls for the focal capability, narrative fidelity, and entity consistency (right).}
\label{fig:human_interface}
\end{figure}

\noindent\textbf{Results.}
Film World Model ranks first across all six dimensions in Table~\ref{tab:human_evaluation}, with an Avg of \HumanOursAvg{} versus \HumanRunnerAvg{} for \HumanRunnerMethod{}, a margin of \HumanAvgMargin{} points. The largest advantage is spatial: ours reaches \HumanOursSpatial{} in \texttt{M}, compared with at most \HumanCodingSpatialBest{} for coding agents and \HumanVideoSpatialBest{} for specialized video agents. Beyond the aggregate margin of $+\HumanSpatialMargin$, ours strictly leads on \HumanSpatialStrictWins{} of five spatial scripts, with per-script margins of \HumanSpatialSceneMinMargin{}--\HumanSpatialSceneMaxMargin{} points over the strongest baseline for each. This pattern aligns with shared 3D execution, which maintains character trajectories and camera observations within a common layout.

The advantage extends to entity and narrative coherence. Ours scores \HumanOursConsistency{} in \texttt{C} and \HumanOursFidelity{} in \texttt{F}, exceeding their strongest baselines by \HumanConsistencyMargin{} and \HumanFidelityMargin{} points. It ranks first or joint first on \HumanConsistencyTopScenes{} of 20 scripts for \texttt{C} and \HumanFidelityTopScenes{} for \texttt{F}. The world graph records changing character and prop states, while shared execution carries their consequences into later observations. These results complement the ordered-passage and object-handling examples in Section~\ref{subsec:more_qualitative}, where completed actions establish the conditions inherited by subsequent shots.

Ours also leads in cinematographic observation (\HumanOursObservation{} vs.\ \HumanBestObservation{} for FilmWorld), which evaluates the timing of camera views, off-screen sounds, and narrative reveals.

\clearpage
\setlength{\intextsep}{3pt}
\begin{table}[!ht]
\centering
\caption{\textbf{Human evaluation on SceneWorldBench.} Mean $\pm$ sample standard deviation of individual 1--5 ratings. Means average ratings within videos, then videos within each dimension; Avg equally weights the six dimensions. Margins use unrounded means. Higher is better. Bold and underlining indicate the best and second-best means.}
\label{tab:human_evaluation}
\small
\setlength{\tabcolsep}{3pt}
\renewcommand{\arraystretch}{1.18}
\begin{tabularx}{\linewidth}{@{}l*{7}{>{\centering\arraybackslash}X}@{}}
\toprule
\textbf{Method} & \texttt{S} & \texttt{I} & \texttt{M} & \texttt{O} & \texttt{F} & \texttt{C} & \textbf{Avg} \\
\midrule
\input{sec/appendix/data/tables/human_results_rows}
\end{tabularx}
\end{table}
\setlength{\intextsep}{7pt}

% Use the table's own separation rather than adding another heading gap.
\titlespacing*{\subsection}{0pt}{0pt}{6pt}
\subsection{Automatic--Human Alignment}
\label{subsec:mllm_alignment}

Human ratings and five automatic evaluations are averaged within each fixed video (Section~\ref{subsec:eval_protocol}), then aggregated using the scene coverage and weighting in Table~\ref{tab:human_evaluation}. Across eight paired method means, Pearson $r$ measures linear association and Spearman $\rho$ measures rank agreement, with average ranks for ties. Automatic and human scores retain their original 0--100 and 1--5 scales.

\begin{figure}[!ht]
\centering
\includegraphics[width=\linewidth]{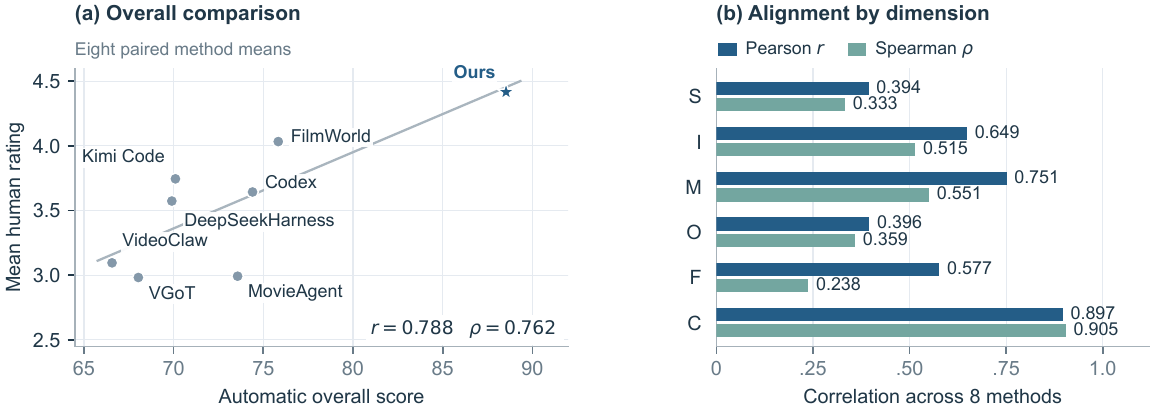}
\caption{\textbf{Automatic--human alignment across eight methods.} (a) Overall means with an ordinary least-squares fit. (b) Dimension-wise Pearson $r$ and Spearman $\rho$. Each coefficient uses eight paired method means.}
\label{fig:human_alignment}
\end{figure}

Both assessments rank Film World Model first and \HumanRunnerMethod{} second ($r=\HumanOverallR$, $\rho=\HumanOverallRho$; Figure~\ref{fig:human_alignment}), supporting the main comparative conclusion under both protocols.

Alignment varies by dimension. Entity consistency shows the strongest agreement ($r=\HumanConsistencyR$, $\rho=\HumanConsistencyRho$): both protocols check persistent identities and attributes across shots and rank ours first. Spatial maneuvering also shows positive agreement ($r=\HumanSpatialR$, $\rho=\HumanSpatialRho$), with the automatic lead matching the human-rated lead on all \HumanSpatialStrictWins{} spatial scripts.

Dimensions emphasizing fine-grained temporal milestones---narrative fidelity (\texttt{F}, $\rho=\HumanFidelityRho$), state evolution (\texttt{S}, $\rho=\HumanStateRho$), and cinematographic observation (\texttt{O}, $\rho=\HumanObservationRho$)---show weaker rank agreement than \texttt{C} and \texttt{M} (Figure~\ref{fig:human_alignment}b). A plausible explanation is the distinction between \emph{checklist verification} and \emph{holistic judgment}. Automatic evaluation checks timestamped plot events, state transitions, and observation cues; mismatches, missing content, or uncertainty score zero. Human raters may tolerate local omissions when the overall narrative, transformation, or reveal remains coherent. Persistent identities and global spatial relations offer more directly shared criteria for \texttt{C} and \texttt{M}. The protocols thus provide complementary assessments of discrete event realization and perceived continuity.

\FloatBarrier
\endgroup

%% file: sec/appendix/data/human_result_macros.tex
\newcommand{\HumanRaterCount}{5}
\newcommand{\HumanVideoCount}{160}
\newcommand{\HumanRatingRecordCount}{800}
\newcommand{\HumanDimensionRatingCount}{2,400}
\newcommand{\HumanFocalCellCount}{25}
\newcommand{\HumanGlobalCellCount}{100}
\newcommand{\HumanOursAvg}{4.42}
\newcommand{\HumanRunnerAvg}{4.03}
\newcommand{\HumanRunnerMethod}{FilmWorld}
\newcommand{\AutoRunnerMethod}{FilmWorld}
\newcommand{\HumanAvgMargin}{0.38}
\newcommand{\HumanStateMargin}{0.32}
\newcommand{\HumanInteractionMargin}{0.20}
\newcommand{\HumanSpatialMargin}{0.88}
\newcommand{\HumanOursSpatial}{4.40}
\newcommand{\HumanCodingSpatialBest}{3.52}
\newcommand{\HumanVideoSpatialBest}{3.48}
\newcommand{\HumanFidelityMargin}{0.38}
\newcommand{\HumanConsistencyMargin}{0.40}
\newcommand{\HumanOursFidelity}{4.64}
\newcommand{\HumanOursConsistency}{4.58}
\newcommand{\HumanOverallR}{0.788}
\newcommand{\HumanOverallRho}{0.762}
\newcommand{\HumanStateR}{0.394}
\newcommand{\HumanStateRho}{0.333}
\newcommand{\HumanSpatialR}{0.751}
\newcommand{\HumanSpatialRho}{0.551}
\newcommand{\HumanConsistencyR}{0.897}
\newcommand{\HumanConsistencyRho}{0.905}
\newcommand{\HumanFidelityR}{0.577}
\newcommand{\HumanFidelityRho}{0.238}
\newcommand{\HumanFilmWorldFidelity}{4.26}
\newcommand{\HumanCodexFidelity}{3.92}
\newcommand{\AutoFilmWorldFidelity}{76.6}
\newcommand{\AutoCodexFidelity}{79.6}
\newcommand{\HumanSpatialTopScenes}{5}
\newcommand{\HumanSpatialStrictWins}{5}
\newcommand{\HumanSpatialSceneMinMargin}{0.40}
\newcommand{\HumanSpatialSceneMaxMargin}{1.20}
\newcommand{\HumanFidelityTopScenes}{17}
\newcommand{\HumanConsistencyTopScenes}{17}
\newcommand{\HumanObservationTopScenes}{2}
\newcommand{\HumanObservationR}{0.396}
\newcommand{\HumanObservationRho}{0.359}
\newcommand{\HumanOursObservation}{4.08}
\newcommand{\HumanBestObservation}{4.00}
\newcommand{\HumanObservationMargin}{0.08}
\newcommand{\HumanObservationGap}{-0.08}
\newcommand{\HumanVideoStateR}{0.266}
\newcommand{\HumanVideoInteractionR}{0.337}
\newcommand{\HumanVideoSpatialR}{0.432}
\newcommand{\HumanVideoObservationR}{0.128}
\newcommand{\HumanVideoFidelityR}{0.256}
\newcommand{\HumanVideoConsistencyR}{0.643}
\newcommand{\HumanVideoOtherMinR}{0.128}
\newcommand{\HumanVideoOtherMaxR}{0.432}

%% file: sec/appendix/data/tables/human_results_rows.tex
DeepSeekHarness & $3.56\,{\color{gray}\pm\,0.77}$ & $3.52\,{\color{gray}\pm\,0.96}$ & $3.16\,{\color{gray}\pm\,0.62}$ & $3.44\,{\color{gray}\pm\,0.71}$ & $4.00\,{\color{gray}\pm\,0.55}$ & $3.76\,{\color{gray}\pm\,1.01}$ & $3.57$ \\
Kimi Code & $3.96\,{\color{gray}\pm\,0.79}$ & $3.76\,{\color{gray}\pm\,0.72}$ & $\underline{3.52}\,{\color{gray}\pm\,0.59}$ & $3.76\,{\color{gray}\pm\,0.83}$ & $4.08\,{\color{gray}\pm\,0.54}$ & $3.39\,{\color{gray}\pm\,1.18}$ & $3.75$ \\
Codex & $3.52\,{\color{gray}\pm\,0.92}$ & $3.72\,{\color{gray}\pm\,0.46}$ & $3.16\,{\color{gray}\pm\,0.90}$ & $3.52\,{\color{gray}\pm\,0.71}$ & $3.92\,{\color{gray}\pm\,0.69}$ & $4.02\,{\color{gray}\pm\,1.07}$ & $3.64$ \\
\midrule
VideoClaw & $3.24\,{\color{gray}\pm\,0.78}$ & $3.32\,{\color{gray}\pm\,0.63}$ & $2.56\,{\color{gray}\pm\,0.65}$ & $3.12\,{\color{gray}\pm\,0.53}$ & $3.54\,{\color{gray}\pm\,0.61}$ & $2.79\,{\color{gray}\pm\,0.77}$ & $3.10$ \\
VGoT & $3.08\,{\color{gray}\pm\,0.76}$ & $2.92\,{\color{gray}\pm\,0.70}$ & $2.80\,{\color{gray}\pm\,0.65}$ & $2.92\,{\color{gray}\pm\,0.70}$ & $3.42\,{\color{gray}\pm\,0.70}$ & $2.75\,{\color{gray}\pm\,0.83}$ & $2.98$ \\
MovieAgent & $2.60\,{\color{gray}\pm\,1.04}$ & $3.32\,{\color{gray}\pm\,0.80}$ & $2.68\,{\color{gray}\pm\,0.56}$ & $2.84\,{\color{gray}\pm\,0.69}$ & $3.36\,{\color{gray}\pm\,0.66}$ & $3.15\,{\color{gray}\pm\,0.96}$ & $2.99$ \\
FilmWorld & $\underline{4.12}\,{\color{gray}\pm\,0.60}$ & $\underline{4.16}\,{\color{gray}\pm\,0.62}$ & $3.48\,{\color{gray}\pm\,0.71}$ & $\underline{4.00}\,{\color{gray}\pm\,0.58}$ & $\underline{4.26}\,{\color{gray}\pm\,0.60}$ & $\underline{4.18}\,{\color{gray}\pm\,0.89}$ & $\underline{4.03}$ \\
\midrule
\rowcolor{tieravg}\textbf{Film World Model (Ours)} & $\mathbf{4.44}\,{\color{gray}\pm\,0.58}$ & $\mathbf{4.36}\,{\color{gray}\pm\,0.76}$ & $\mathbf{4.40}\,{\color{gray}\pm\,0.71}$ & $\mathbf{4.08}\,{\color{gray}\pm\,0.86}$ & $\mathbf{4.64}\,{\color{gray}\pm\,0.52}$ & $\mathbf{4.58}\,{\color{gray}\pm\,0.84}$ & $\mathbf{4.42}$ \\
\bottomrule

%% file: sec/appendix/discussion/limitations.tex
\begingroup
\setlength{\intextsep}{7pt}
Film World Model separates the execution of a story world from its visual realization.
Limitations concern narrative grounding, fine interaction dynamics, and competition between explicit spatial control and learned semantic priors.

\noindent\textbf{Rendering fidelity.}
Untextured geometric proxy leakage leaves a basket as a purple block and debt notes as flat orange surfaces (Figure~\ref{fig:renderer_failures}a--b).
Other violations include black galoshes rendered pink (c), swapped identities (d), an indoor barbershop rendered outdoors (e), and a night-time scene rendered in daylight (f).
These failures illustrate a conditioning tradeoff: geometry supplies spatial control but can transfer unwanted appearance cues, while learned priors can conflict with specified identities, environments, and illumination.
These failure modes highlight semantic and lighting adherence as open challenges in current multimodal conditioning pipelines: explicit geometry alone cannot fully constrain latent generative sampling.

\begin{figure}[H]
\centering
\includegraphics[width=\linewidth]{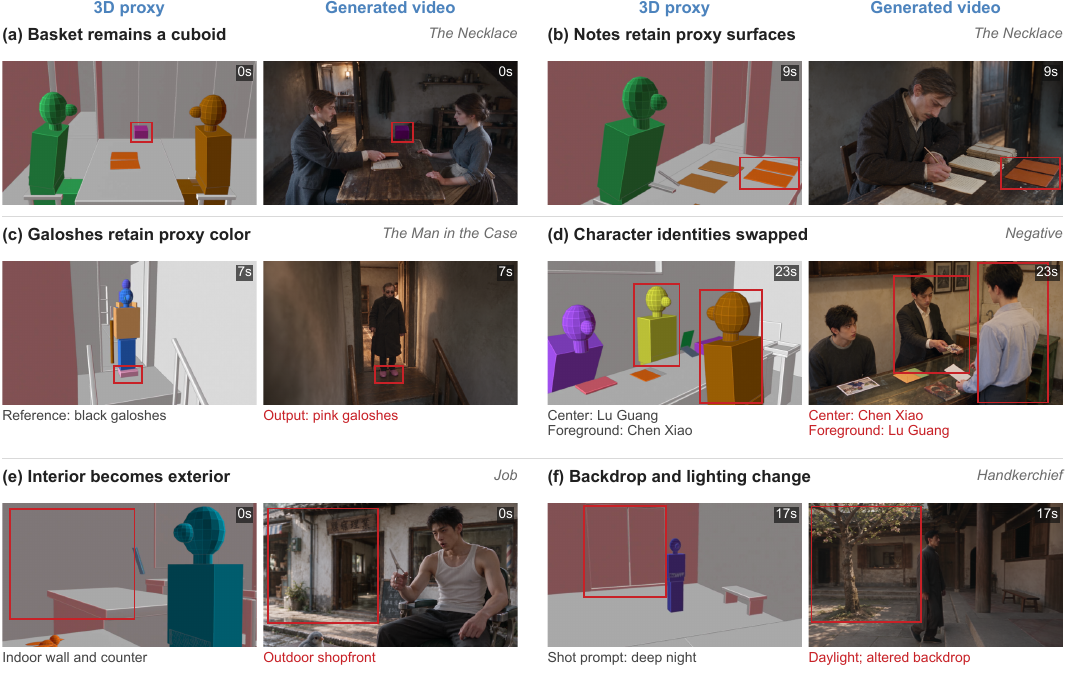}
\caption{\textbf{Constraint violations during video synthesis.} Six examples from FilmEval-Hard, with two proxy/output pairs per row. Each pair is sampled at the same clip-local time. Red boxes mark residual proxy appearance (a--c), swapped character assignments (d), and deviations from the specified environment or illumination (e--f).}
\label{fig:renderer_failures}
\end{figure}

\noindent\textbf{Fine interaction dynamics.}
The proxy specifies trajectories and prop motion but leaves finger contact, rope tension, and fluid flow to learned motion and deformation priors.
Without explicit physical constraints at this scale, plausible appearance does not guarantee valid contact or dynamics.

\noindent\mbox{\textbf{Narrative grounding.}}
Incorrect character or temporal assignments can pass internal consistency checks and propagate to dependent scenes.
Correcting a shared fact can cause cascading state invalidation: derived states and shot conditions require recomputation, and affected shots may need regeneration.

Film World Model's modular decoupling enables integration of advances in foundation LLMs and video diffusion backbones while preserving world-state semantics, providing a direct path to stronger narrative grounding, physical plausibility, and rendering adherence.
\FloatBarrier
\endgroup

%% file: sec/appendix/discussion/future_directions.tex
Future work targets scene realism, construction efficiency, and rendering fidelity through three complementary directions, with explicit world constraints guiding both model training and evaluation.

\noindent\textbf{Generative 3D scenes.}
Integrating 3D generation could provide more realistic geometry, materials, and lighting while preserving editability and executable state transitions. Refinement should target cues that reduce rendering ambiguity, especially object identity and contact, while leaving local articulation flexible (Section~\ref{subsec:proxy_granularity}). Generated assets should retain stable identities and support reuse across shots and revisions, strengthening spatial and semantic priors without unnecessarily prescribing detailed motion.

\noindent\textbf{Executable staging agents.}
A lightweight coding agent could learn scene construction in Blender from program and repair traces. Execution feedback would supervise spatial and temporal constraints alongside tool efficiency. Training for incremental graph repair could mitigate cascading state invalidation (Section~\ref{subsec:failure_cases}): the agent would trace affected dependencies, update states and programs, and preserve unaffected scene behavior. Evaluation should measure reliability, generalization to new interactions, and construction and revision costs.

\noindent\textbf{Specialized video renderers.}
A lightweight video model trained on paired proxy and target sequences could learn to preserve geometric constraints while replacing incidental proxy appearance. Depth, entity masks, and interaction annotations could support identity consistency, contact, and fine deformation. Training across coordinated camera views could further encourage consistent realization of the same world state. Distillation and efficient sampling would target lower latency while preserving these constraints across viewpoints, with speed gains evaluated jointly against visual fidelity, interaction quality, and adherence to scene conditions.

%% file: sec/appendix/discussion/ethics.tex
Film World Model supports literary visualization and editable filmmaking by making scene construction and revision more accessible. Responsible use requires source authorization, synthetic-media disclosure, and editorial oversight throughout production and distribution.

\noindent\textbf{Intellectual property.}
Adaptation may require permission for source texts, translations, and audiovisual references; public access does not imply redistribution rights. Our use of SceneWorldBench and FilmEval-Hard~\cite{zuo2026filmworld} is for research evaluation. Shared adaptations should credit creators, document the permitted use of source materials, and comply with applicable licenses and model terms. Permission records should distinguish internal research use from public release, including restrictions on generated derivatives and reference assets.

\noindent\textbf{Synthetic media misuse.}
Realistic footage can enable disinformation or non-consensual depictions. Films and excerpts should disclose their synthetic origin and respect consent and privacy for identifiable likenesses and voices. Narrative fidelity indicates agreement with a story, not factual authenticity. Disclosures should remain attached when footage is shortened or redistributed so that excerpts retain their original production context.

\noindent\textbf{Responsible release.}
Releases should document sources, generation settings, and usage terms. The world graph distinguishes source facts from inferred details, enabling editors to review unsupported interpretations and stereotypes that may propagate across shots. Human editors should assess these choices against the source and retain authority over adaptation, revision, and publication.

%% file: main.bib
@String(AIJ   = {Artif. Intell.})

@String(CVPR  = {CVPR})

@String(ECCV  = {ECCV})

@String(NIPS  = {NeurIPS})

@String(ICLR  = {ICLR})

@String(COLM  = {COLM})

@String(EACL  = {EACL})

@inproceedings{villegas2023phenaki,
  title     = {{Phenaki}: Variable Length Video Generation from Open Domain Textual Descriptions},
  author    = {Villegas, Ruben and Babaeizadeh, Mohammad and Kindermans, Pieter-Jan and Moraldo, Hernan and Zhang, Han and Saffar, Mohammad Taghi and Castro, Santiago and Kunze, Julius and Erhan, Dumitru},
  booktitle = ICLR,
  year      = {2023},
  url       = {https://arxiv.org/abs/2210.02399}
}

@inproceedings{chen2024diffusionforcing,
  title     = {{Diffusion Forcing}: Next-Token Prediction Meets Full-Sequence Diffusion},
  author    = {Chen, Boyuan and Marti Monso, Diego and Du, Yilun and Simchowitz, Max and Tedrake, Russ and Sitzmann, Vincent},
  booktitle = NIPS,
  year      = {2024},
  url       = {https://arxiv.org/abs/2407.01392}
}

@inproceedings{huang2025selfforcing,
  title     = {{Self Forcing}: Bridging the Train-Test Gap in Autoregressive Video Diffusion},
  author    = {Huang, Xun and Li, Zhengqi and He, Guande and Zhou, Mingyuan and Shechtman, Eli},
  booktitle = NIPS,
  year      = {2025},
  url       = {https://arxiv.org/abs/2506.08009}
}

@inproceedings{zhao2025moviedreamer,
  title     = {{MovieDreamer}: Hierarchical Generation for Coherent Long Visual Sequences},
  author    = {Zhao, Canyu and Liu, Mingyu and Wang, Wen and Chen, Weihua and Wang, Fan and Chen, Hao and Zhang, Bo and Shen, Chunhua},
  booktitle = ICLR,
  year      = {2025},
  url       = {https://arxiv.org/abs/2407.16655}
}

@inproceedings{henschel2025streamingt2v,
  title     = {{StreamingT2V}: Consistent, Dynamic, and Extendable Long Video Generation from Text},
  author    = {Henschel, Roberto and Khachatryan, Levon and Poghosyan, Hayk and Hayrapetyan, Daniil and Tadevosyan, Vahram and Wang, Zhangyang and Navasardyan, Shant and Shi, Humphrey},
  booktitle = CVPR,
  pages     = {2568--2577},
  year      = {2025},
  url       = {https://openaccess.thecvf.com/content/CVPR2025/html/Henschel_StreamingT2V_Consistent_Dynamic_and_Extendable_Long_Video_Generation_from_Text_CVPR_2025_paper.html}
}

@inproceedings{kara2025shotadapter,
  title     = {{ShotAdapter}: Text-to-Multi-Shot Video Generation with Diffusion Models},
  author    = {Kara, Ozgur and Singh, Krishna Kumar and Liu, Feng and Ceylan, Duygu and Rehg, James M. and Hinz, Tobias},
  booktitle = CVPR,
  pages     = {28405--28415},
  year      = {2025},
  url       = {https://openaccess.thecvf.com/content/CVPR2025/html/Kara_ShotAdapter_Text-to-Multi-Shot_Video_Generation_with_Diffusion_Models_CVPR_2025_paper.html}
}

@article{wang2026storyengine,
  title   = {{StoryEngine}: A State-Grounded Agentic Framework for Video Storytelling},
  author  = {Wang, Yingrui and Wang, Zeqing and Jin, Yeying},
  journal = {arXiv preprint arXiv:2609.33627},
  year    = {2026},
  url     = {https://arxiv.org/abs/2609.33627}
}

@inproceedings{zhang2026stage,
  title = {{STAGE}: Storyboard-Anchored Generation for Cinematic Multi-shot Narrative},
  author = {Zhang, Peixuan and Jia, Zijian and Liu, Kaiqi and Weng, Shuchen and Li, Si and Shi, Boxin},
  booktitle = CVPR,
  year = {2026},
  pages = {659--669},
}

@article{chen2026cinedance,
  title = {{CineDance}: Towards Next-Generation Multi-Shot Long-Form Cinematic Audio-Video Generation},
  author = {Chen, Yuheng and Hu, Teng and Wang, Yuji and He, Qingdong and Xue, Zhucun and Zhou, Qianyu and Li, Jason and Ma, Lizhuang and Zhang, Jiangning and Tao, Dacheng},
  journal = {arXiv preprint arXiv:2606.09639},
  url = {https://arxiv.org/abs/2606.09639},
  year = {2026}
}

@inproceedings{wang2026mavis,
  title = {{MAViS}: A Multi-Agent Framework for Long-Sequence Video Storytelling},
  author = {Wang, Qian and Huang, Ziqi and Jia, Ruoxi and Debevec, Paul and Yu, Ning},
  booktitle = EACL,
  pages = {2273--2295},
  url = {https://aclanthology.org/2026.eacl-long.101/},
  year = {2026}
}

@inproceedings{chen2026cinecrew,
  title = {Better {Call} {CineCrew}: Consistent Ultra-Long Narrative-to-Film Generation},
  author = {Chen, Jiaben and Dong, Sixun and Zhou, Qinhong and Ma, Raine and Dou, Zhiyang and Matusik, Wojciech and Gan, Chuang},
  booktitle = ECCV,
  pages = {338--355},
  doi = {10.1007/978-3-032-37023-5_19},
  year = {2026}
}

@article{song2026codirector,
  title = {{Co-Director}: Agentic Generative Video Storytelling},
  author = {Song, Yale and Song, Yiwen and Losier, Nick and Hodson, Nathan and Jin, Ye and Zhu, Rhyard and Xu, Yan and Vlasic, Daniel and Claassen, Carina and Leon, Jasmine and LeViet, Khanh G. and Chomyn, Zack and Timmons, Joe and Slatkin, Brett and Penberthy, Scott and Pfister, Tomas},
  journal = {arXiv preprint arXiv:2604.24842},
  url = {https://arxiv.org/abs/2604.24842},
  year = {2026}
}

@article{huang2026dramaagent,
  title = {{DramaAgent}: Agentic Storytelling Video Generation},
  author = {Huang, Ting and Wu, Biao and Chen, Ronghao and Zhang, Zeyu and Cheng, Tengfei and Lan, Qizhen and Wang, Huacan and Tang, Hao},
  journal = {arXiv preprint arXiv:2610.00097},
  url = {https://arxiv.org/abs/2610.00097},
  year = {2026}
}

@article{li2026videogenagent,
  title = {{VideoGen-Agent}: Reinforcing Video Generation Agents},
  author = {Li, Binxu and Duan, Haoyi and Zhang, Yuhui and Zhang, Yaohui and Lin, Zihao and Feng, Kaituo and Yuan, Hui and Huang, Suozhi and Li, Xiangyi and Li, Yu and Li, Chunyuan and Wang, Mengdi and Liu, Shilong},
  journal = {arXiv preprint arXiv:2609.24997},
  url = {https://arxiv.org/abs/2609.24997},
  year = {2026}
}

@article{li2026storyblender,
  title = {{StoryBlender}: Inter-Shot Consistent and Editable {3D} Storyboard with Spatial-temporal Dynamics},
  author = {Li, Bingliang and Sun, Zhenhong and Bian, Jiaming and Wu, Yuehao and Wang, Yifu and Li, Hongdong and Bian, Yatao and Mo, Huadong and Dong, Daoyi},
  journal = {arXiv preprint arXiv:2604.03315},
  url = {https://arxiv.org/abs/2604.03315},
  year = {2026}
}

@article{gamemind2026cutsceneagent,
  title = {{Cutscene Agent}: An {LLM} Agent Framework for Automated {3D} Cutscene Generation},
  author = {{Kuaishou GameMind Lab}},
  journal = {arXiv preprint arXiv:2604.25318},
  url = {https://arxiv.org/abs/2604.25318},
  year = {2026}
}

@article{diao2026vibevideobench,
  title = {{VibeVideoBench}: Evaluating Multimodal Agents on Code-Driven Video Generation},
  author = {Diao, Muxi and Xu, Wenbin and Yang, Lele and Ma, Xuyang and Chen, Yuzhe and Chen, Jiankang and Jiang, Kaiyu and Liu, Changyi and Zhang, Haoyu and Fu, Hongyi and Wang, Jianxiong and Zhang, Tianke and Fan, Haonan and Li, Yingxin and Li, Bingyi and Wang, Xu and Zheng, Xuanyu and Wen, Bin and Gao, Tingting and Li, Han and Zhang, Wentao and Xu, Weiran and Liang, Kongming and Ma, Zhanyu},
  journal = {arXiv preprint arXiv:2610.35864},
  url = {https://arxiv.org/abs/2610.35864},
  year = {2026}
}

@article{wu2025movieagent,
  title   = {Automated Movie Generation via Multi-Agent {CoT} Planning},
  author  = {Wu, Weijia and Zhu, Zeyu and Shou, Mike Zheng},
  journal = {arXiv preprint arXiv:2503.07314},
  year    = {2025},
  url     = {https://arxiv.org/abs/2503.07314}
}

@article{huang2026vimax,
  title   = {{ViMax}: Agentic Video Generation},
  author  = {Huang, Lingxuan and He, Sizhe and Zhou, Hengji and Nie, Liqiang and Xia, Lianghao and Huang, Chao},
  journal = {arXiv preprint arXiv:2606.07649},
  year    = {2026},
  url     = {https://arxiv.org/abs/2606.07649}
}

@article{zhou2026videomemory,
  title   = {{VideoMemory}: Toward Consistent Video Generation via Memory Integration},
  author  = {Zhou, Jinsong and Du, Yihua and Xu, Xinli and Wang, Luozhou and Zhuang, Zijie and Zhang, Yehang and Li, Shuaibo and Hu, Xiaojun and Su, Bolan and Chen, Ying-cong},
  journal = {arXiv preprint arXiv:2601.03655},
  year    = {2026},
  url     = {https://arxiv.org/abs/2601.03655}
}

@article{zuo2026filmworld,
  title   = {{FilmWorld}: Agentic Novel-to-Film Generation through Dynamic Cinematic World Modeling},
  author  = {Zuo, Jialong and Zuo, Haotong and Zhang, Shiwei and Wang, Xiang and Li, Chen and Sang, Nong and Gao, Changxin and Bai, Xiang},
  journal = {arXiv preprint arXiv:2607.19038},
  year    = {2026},
  url     = {https://arxiv.org/abs/2607.19038}
}

@article{xu2025filmagent,
  title   = {{FilmAgent}: A Multi-Agent Framework for End-to-End Film Automation in Virtual {3D} Spaces},
  author  = {Xu, Zhenran and Wang, Longyue and Wang, Jifang and Li, Zhouyi and Shi, Senbao and Yang, Xue and Wang, Yiyu and Hu, Baotian and Yu, Jun and Zhang, Min},
  journal = {arXiv preprint arXiv:2501.12909},
  year    = {2025},
  url     = {https://arxiv.org/abs/2501.12909}
}

@article{chen2026codeworldmodel,
  title   = {{Code World Model}: Coding Agent as World Brain},
  author  = {Chen, Yiwen and Lin, Guosheng and Zhang, Chi},
  journal = {arXiv preprint arXiv:2608.25927},
  year    = {2026},
  url     = {https://arxiv.org/abs/2608.25927}
}

@article{huang2026programmableworldmodel,
  title   = {{Programmable World Model}},
  author  = {Huang, Zheng-Hui and Lin, Guixu and Lin, Jiacheng and Huang, Yi-Chuan and Yu, Ruihan and Niu, Muyao and Yang, Siqi and Liu, Yu-Lun and Chuang, Yung-Yu and Zhang, Kaipeng and Wang, Zhixiang},
  journal = {arXiv preprint arXiv:2609.10540},
  year    = {2026},
  url     = {https://arxiv.org/abs/2609.10540}
}

@inproceedings{zhuang2026vistorybench,
  title = {{ViStoryBench}: Comprehensive Benchmark Suite for Story Visualization},
  author = {Zhuang, Cailin and Huang, Ailin and Hu, Yaoqi and Wu, Jingwei and Cheng, Wei and Liao, Jiaqi and Wang, Hongyuan and Liao, Xinyao and Cai, Weiwei and Xu, Hengyuan and Zhang, Xuanyang and Zeng, Xianfang and Huang, Zhewei and Yu, Gang and Zhang, Chi},
  booktitle = CVPR,
  year = {2026},
  pages = {9455--9467}
}

@article{yang2026evalverse,
  title   = {{EvalVerse}: Pipeline-Aware and Expert-Calibrated Benchmarking for Professional Cinematic Video Generation},
  author  = {Yang, Songlin and Zhong, Haobin and Zhang, Ruilin and Zhao, Xiaotong and Li, Shuai and Zheng, Kai and Yang, Xuyi and Wang, Zhe and Tang, Zhenchen and Li, Yang and Gu, Bohai and Peng, Zhengwei and Huang, Yidan and Luo, Mengzhou and Bo, Yihang and Feng, Dalu and Zhang, Yujia and Ma, Juntao and Wang, Ruiqi and Zhang, Lvmin and Guo, Yuwei and Guan, Frank and Agrawala, Maneesh and Fu, Hongbo and Zhao, Alan and Rao, Anyi},
  journal = {arXiv preprint arXiv:2605.23271},
  year    = {2026},
  url     = {https://arxiv.org/abs/2605.23271}
}

@article{elmoghany2025survey,
  title   = {A Survey on Long-Video Storytelling Generation: Architectures, Consistency, and Cinematic Quality},
  author  = {Elmoghany, Mohamed and Rossi, Ryan and Yoon, Seunghyun and Mukherjee, Subhojyoti and Bakr, Eslam and Mathur, Puneet and Wu, Gang and Lai, Viet Dac and Lipka, Nedim and Zhang, Ruiyi and Manjunatha, Varun and Nguyen, Chien and Dangi, Daksh and Salinas, Abel and Taesiri, Mohammad and Chen, Hongjie and Huang, Xiaolei and Barrow, Joe and Ahmed, Nesreen and Eldardiry, Hoda and Park, Namyong and Wang, Yu and Cho, Jaemin and Nguyen, Anh Totti and Tu, Zhengzhong and others},
  journal = {arXiv preprint arXiv:2507.07202},
  year    = {2025},
  url     = {https://arxiv.org/abs/2507.07202}
}

@inproceedings{zheng2025vgot,
  title = {{VideoGen-of-Thought}: Step-by-step Generating Multi-shot Video with Minimal Manual Intervention},
  author = {Zheng, Mingzhe and Xu, Yongqi and Huang, Haojian and Ma, Xuran and Liu, Yexin and Shu, Wenjie and Pang, Yatian and Tang, Feilong and Chen, Qifeng and Yang, Harry and Lim, Ser-Nam},
  booktitle = {NeurIPS NextVid Workshop},
  year = {2025}
}

@misc{videoclaw2026,
  title={{VideoClaw}: {AI} Creative Video Production Agent},
  author={{HITsz-TMG}},
  year={2026},
  url={https://github.com/HITsz-TMG/VideoClaw}
}

@inproceedings{yang2024cogvideox,
  title     = {{CogVideoX}: Text-to-Video Diffusion Models with An Expert Transformer},
  author    = {Yang, Zhuoyi and Teng, Jiayan and Zheng, Wendi and Ding, Ming and Huang, Shiyu and Xu, Jiazheng and Yang, Yuanming and Hong, Wenyi and Zhang, Xiaohan and Feng, Guanyu and Yin, Da and Zhang, Yuxuan and Wang, Weihan and Cheng, Yean and Xu, Bin and Gu, Xiaotao and Dong, Yuxiao and Tang, Jie},
  booktitle = ICLR,
  year      = {2025},
  url       = {https://arxiv.org/abs/2408.06072}
}

@article{kong2024hunyuanvideo,
  title   = {{HunyuanVideo}: A Systematic Framework for Large Video Generative Models},
  author  = {Kong, Weijie and Tian, Qi and Zhang, Zijian and Min, Rox and Dai, Zuozhuo and Zhou, Jin and Xiong, Jiangfeng and Li, Xin and Wu, Bo and Zhang, Jianwei and others},
  journal = {arXiv preprint arXiv:2412.03603},
  year    = {2024},
  url     = {https://arxiv.org/abs/2412.03603}
}

@article{wan2025wan,
  title   = {{Wan}: Open and Advanced Large-Scale Video Generative Models},
  author  = {{Team Wan} and Wang, Ang and Ai, Baole and Wen, Bin and Mao, Chaojie and Xie, Chen-Wei and Chen, Di and Yu, Feiwu and Zhao, Haiming and Yang, Jianxiao and Zeng, Jianyuan and others},
  journal = {arXiv preprint arXiv:2503.20314},
  year    = {2025},
  url     = {https://arxiv.org/abs/2503.20314}
}

@inproceedings{lin2024videodirectorgpt,
  title     = {{VideoDirectorGPT}: Consistent Multi-scene Video Generation via {LLM}-Guided Planning},
  author    = {Lin, Han and Zala, Abhay and Cho, Jaemin and Bansal, Mohit},
  booktitle = COLM,
  year      = {2024},
  url       = {https://arxiv.org/abs/2309.15091}
}

@inproceedings{long2024videostudio,
  title     = {{VideoStudio}: Generating Consistent-Content and Multi-Scene Videos},
  author    = {Long, Fuchen and Qiu, Zhaofan and Yao, Ting and Mei, Tao},
  booktitle = ECCV,
  year      = {2024},
  url       = {https://arxiv.org/abs/2401.01256}
}

@article{hu2024storyagent,
  title   = {{StoryAgent}: Customized Storytelling Video Generation via Multi-Agent Collaboration},
  author  = {Hu, Panwen and Jiang, Jin and Chen, Jianqi and Han, Mingfei and Liao, Shengcai and Chang, Xiaojun and Liang, Xiaodan},
  journal = {arXiv preprint arXiv:2411.04925},
  year    = {2024},
  url     = {https://arxiv.org/abs/2411.04925}
}

@inproceedings{huang2024vbench,
  title     = {{VBench}: Comprehensive Benchmark Suite for Video Generative Models},
  author    = {Huang, Ziqi and He, Yinan and Yu, Jiashuo and Zhang, Fan and Si, Chenyang and Jiang, Yuming and Zhang, Yuanhan and Wu, Tianxing and Jin, Qingyang and Chanpaisit, Nattapol and Wang, Yaohui and Chen, Xinyuan and Wang, Limin and Lin, Dahua and Qiao, Yu and Liu, Ziwei},
  booktitle = CVPR,
  pages     = {21807--21818},
  year      = {2024},
  url       = {https://openaccess.thecvf.com/content/CVPR2024/html/Huang_VBench_Comprehensive_Benchmark_Suite_for_Video_Generative_Models_CVPR_2024_paper.html}
}

@article{huang2025filmaster,
  title     = {{FilMaster}: Bridging Cinematic Principles and Generative {AI} for Automated Film Generation},
  author    = {Huang, Kaiyi and Huang, Yukun and Wang, Xintao and Lin, Zinan and Ning, Xuefei and Wan, Pengfei and Zhang, Di and Wang, Yu and Liu, Xihui},
  journal   = {arXiv preprint arXiv:2506.18899},
  year      = {2025},
  url       = {https://arxiv.org/abs/2506.18899}
}

@inproceedings{zhou2024storydiffusion,
  title     = {{StoryDiffusion: Consistent Self-Attention for Long-Range Image and Video Generation}},
  author    = {Zhou, Yupeng and Zhou, Daquan and Cheng, Ming-Ming and Feng, Jiashi and Hou, Qibin},
  booktitle = NIPS,
  year      = {2024},
  url       = {https://arxiv.org/abs/2405.01434}
}

@article{chen2025skyreelsv2,
  title     = {{SkyReels-V2: Infinite-length Film Generative Model}},
  author    = {Chen, Guibin and Lin, Dixuan and Yang, Jiangping and Lin, Chunze and Zhu, Junchen and Fan, Mingyuan and Zhang, Hao and Chen, Sheng and Chen, Zheng and Ma, Chengcheng and others},
  journal   = {arXiv preprint arXiv:2504.13074},
  year      = {2025},
  url       = {https://arxiv.org/abs/2504.13074}
}

@article{zhang2025storymem,
  title     = {{StoryMem: Multi-shot Long Video Storytelling with Memory}},
  author    = {Zhang, Kaiwen and Jiang, Liming and Wang, Angtian and Fang, Jacob Zhiyuan and Zhi, Tiancheng and Yan, Qing and Kang, Hao and Lu, Xin and Pan, Xingang},
  journal   = {arXiv preprint arXiv:2512.19539},
  year      = {2025},
  url       = {https://arxiv.org/abs/2512.19539}
}

@article{xu2025mmstoryagent,
  title     = {{MM-StoryAgent: Immersive Narrated Storybook Video Generation with a Multi-Agent Paradigm across Text, Image and Audio}},
  author    = {Xu, Xuenan and Mei, Jiahao and Li, Chenliang and Wu, Yuning and Yan, Ming and Lai, Shaopeng and Zhang, Ji and Wu, Mengyue},
  journal   = {arXiv preprint arXiv:2503.05242},
  year      = {2025},
  url       = {https://arxiv.org/abs/2503.05242}
}

@article{zheng2025vbench2,
  title     = {{VBench-2.0: Advancing Video Generation Benchmark Suite for Intrinsic Faithfulness}},
  author    = {Zheng, Dian and Huang, Ziqi and Liu, Hongbo and Zou, Kai and He, Yinan and Zhang, Fan and Gu, Lulu and Zhang, Yuanhan and He, Jingwen and Zheng, Wei-Shi and Qiao, Yu and Liu, Ziwei},
  journal   = {arXiv preprint arXiv:2503.21755},
  year      = {2025},
  url       = {https://arxiv.org/abs/2503.21755}
}

@inproceedings{qiu2024freenoise,
  title     = {{FreeNoise: Tuning-Free Longer Video Diffusion via Noise Rescheduling}},
  author    = {Qiu, Haonan and Xia, Menghan and Zhang, Yong and He, Yingqing and Wang, Xintao and Shan, Ying and Liu, Ziwei},
  booktitle = ICLR,
  year      = {2024},
  url       = {https://arxiv.org/abs/2310.15169}
}

@inproceedings{kim2024fifodiffusion,
  title     = {{FIFO-Diffusion: Generating Infinite Videos from Text without Training}},
  author    = {Kim, Jihwan and Kang, Junoh and Choi, Jinyoung and Han, Bohyung},
  booktitle = NIPS,
  year      = {2024},
  url       = {https://arxiv.org/abs/2405.11473}
}

@article{fikes1971strips,
  title   = {{STRIPS}: A New Approach to the Application of Theorem Proving to Problem Solving},
  author  = {Fikes, Richard E. and Nilsson, Nils J.},
  journal = AIJ,
  volume  = {2},
  number  = {3--4},
  pages   = {189--208},
  year    = {1971},
  doi     = {10.1016/0004-3702(71)90010-5},
  url     = {https://doi.org/10.1016/0004-3702(71)90010-5}
}

@inproceedings{liang2025diffusionrenderer,
  title     = {{Diffusion Renderer}: Neural Inverse and Forward Rendering with Video Diffusion Models},
  author    = {Liang, Ruofan and Gojcic, Zan and Ling, Huan and Munkberg, Jacob and Hasselgren, Jon and Lin, Chih-Hao and Gao, Jun and Keller, Alexander and Vijaykumar, Nandita and Fidler, Sanja and Wang, Zian},
  booktitle = CVPR,
  pages     = {26069--26080},
  year      = {2025},
  url       = {https://openaccess.thecvf.com/content/CVPR2025/html/Liang_Diffusion_Renderer_Neural_Inverse_and_Forward_Rendering_with_Video_Diffusion_CVPR_2025_paper.html}
}

@inproceedings{zhang2025recapture,
  title     = {{ReCapture}: Generative Video Camera Controls for User-Provided Videos using Masked Video Fine-Tuning},
  author    = {Zhang, David Junhao and Paiss, Roni and Zada, Shiran and Karnad, Nikhil and Jacobs, David E. and Pritch, Yael and Mosseri, Inbar and Shou, Mike Zheng and Wadhwa, Neal and Ruiz, Nataniel},
  booktitle = CVPR,
  pages     = {2050--2062},
  year      = {2025},
  url       = {https://openaccess.thecvf.com/content/CVPR2025/html/Zhang_ReCapture_Generative_Video_Camera_Controls_for_User-Provided_Videos_using_Masked_CVPR_2025_paper.html}
}

@inproceedings{sun2025t2vcompbench,
  title     = {{T2V-CompBench}: A Comprehensive Benchmark for Compositional Text-to-video Generation},
  author    = {Sun, Kaiyue and Huang, Kaiyi and Liu, Xian and Wu, Yue and Xu, Zihan and Li, Zhenguo and Liu, Xihui},
  booktitle = CVPR,
  pages     = {8406--8416},
  year      = {2025},
  url       = {https://openaccess.thecvf.com/content/CVPR2025/html/Sun_T2V-CompBench_A_Comprehensive_Benchmark_for_Compositional_Text-to-video_Generation_CVPR_2025_paper.html}
}
